%% file: arxiv.tex
\documentclass{article}
\usepackage{iclr2027_conference,times}

\usepackage{hyperref}
\usepackage{url}

 \usepackage{tikz}
\usepackage{pgfplots}
\pgfplotsset{compat=1.18}
\usetikzlibrary{arrows.meta,positioning,calc}

\usepackage[utf8]{inputenc}
\usepackage[T1]{fontenc}
\usepackage{hyperref}
\usepackage{url}
\usepackage{booktabs}
\usepackage{amsmath,amsthm,amssymb,amsfonts}
\usepackage{nicefrac}
\usepackage{microtype}
\usepackage[table]{xcolor}
\usepackage{enumitem}
\usepackage{mathtools}
\usepackage{algorithm}
\usepackage{algorithmic}
\usepackage{tikz}
\usetikzlibrary{arrows.meta, positioning, calc}
\usepackage{wrapfig}
\usepackage{graphicx}
\usepackage{pgfplots} 
\usepackage{array}
\usepackage{multirow}
\input{tables/table_colors.tex}

\newcommand{\CMMIB}{\texttt{CM-MIB}}
\newcommand{\EMMIB}{\texttt{EM-MIB}}
\newcommand{\EMMIBP}{\texttt{EM-MIB+}}

\pgfplotsset{compat=1.18}

\newtheorem{theorem}{Theorem}[section]
\newtheorem{lemma}[theorem]{Lemma}
\newtheorem{proposition}[theorem]{Proposition}
\newtheorem{corollary}[theorem]{Corollary}
\newtheorem{definition}[theorem]{Definition}
\newtheorem{assumption}{Assumption}
\newtheorem{remark}[theorem]{Remark}

\newcommand{\R}{\mathbb{R}}
\newcommand{\calO}{\mathcal{O}}
\newcommand{\tildeO}{\Tilde{\mathcal{O}}}
\newcommand{\E}{\mathbb{E}}

\newcommand{\FCM}{\mathcal{F}^{r}_{\mathrm{CM}}}
\newcommand{\FEM}{\mathcal{F}^{r}_{\mathrm{EM}}}

\newcommand{\Pn}{P_n}
\newcommand{\PZ}{P_Z}
\newcommand{\hatf}{\hat{f}_{\mathrm{EM}}}

\newcommand{\norm}[1]{\|#1\|}

\newcommand{\bz}{\mathbf{z}}
\newcommand{\ba}{\mathbf{a}}
\newcommand{\bb}{\mathbf{b}}
\newcommand{\bone}{\mathbf{1}}
\newcommand{\bzero}{\mathbf{0}}
\newcommand{\bu}{\mathbf{u}}

\newcommand{\tfa}{\tilde{f}^{\mathrm{approx}}}

\newcommand{\Cov}{\mathrm{Cov}}

\newcommand{\op}{\mathrm{op}}

\DeclareMathOperator*{\argmax}{arg\,max}
\DeclareMathOperator*{\argmin}{arg\,min}

\title{Optimal and Dimension Free Regret For\\ Multi-Index Bandits}

\author{%
\begin{minipage}[t]{\dimexpr\textwidth-2\tabcolsep\relax}
\centering
\normalfont
\textbf{Devdan Dey}$^{1}$\hfill
\textbf{Ved Danait}$^{2}$\hfill
\textbf{Sujoy Bhore}$^{3,\dagger}$\hfill
\textbf{Avishek Ghosh}$^{4,\dagger}$\\[8pt]
Department of Computer Science \& Engineering\\
Indian Institute of Technology Bombay, Mumbai, India\\[3pt]
$^{1}$\texttt{23d0365@iitb.ac.in}\qquad
$^{2}$\texttt{veddanait@cse.iitb.ac.in}\\
$^{3}$\texttt{sujoy@cse.iitb.ac.in}\qquad
$^{4}$\texttt{avishek\_ghosh@iitb.ac.in}
\end{minipage}%
}

\iclrfinalcopy
\begin{document}

\maketitle
\lhead{Accepted at ICLR 2027}
\begingroup
\renewcommand{\thefootnote}{\fnsymbol{footnote}}
\footnotetext[2]{Joint supervision, listed alphabetically.}
\endgroup

\begin{abstract}
We introduce online learning in the \emph{multi-index bandit} setting, a semiparametric generalization of $d$-dimensional contextual bandits in which the expected reward depends on the context through multiple ($r$ satisfying $r \ll d$) unknown latent projections, composed with an unknown multivariate reward function. Moving from a single index to multiple latent directions captures richer dependencies, but it also introduces fundamental statistical challenges: the learner must simultaneously recover a latent subspace and learn an unknown multivariate reward function. In this work, we focus on monotone reward functions and develop algorithms with provably sublinear regret.

We first consider the class of coordinate-wise monotone functions. We propose \emph{Coordinate-wise Monotone Multi-Index Bandits} (\texttt{CM-MIB}), a variant of the successive elimination algorithm that suitably discretizes the underlying function class, and establish a regret upper bound of $\widetilde{\mathcal{O}}\big(T^{\frac{r+1}{r+2}}\big)$. We further prove a minimax lower bound of $\widetilde{\Omega}\big(T^{\frac{r+1}{r+2}}\big),$ showing that this rate is tight up to logarithmic factors. Notably, the regret becomes nearly linear as $r$ grows, which shows that coordinate-wise monotonicity alone is too weak a structure in high effective dimensions. To address this limitation, we impose a stronger condition on the reward function, namely \emph{entire monotonicity}. Under this assumption, we propose and analyze \emph{Entirely Monotone Multi-Index Bandits} (\texttt{EM-MIB}), which achieves a regret of $\widetilde{\mathcal{O}}(T^{3/4})$, where the exponent of $T$ is independent of $r$ and $d$. Moreover, by using an epoch based scheme along with inverse-gap-weighting scheme, we improve the regret to $\widetilde{\mathcal{O}}(T^{2/3})$.  Our analysis employs chaining arguments based on bracketing entropy to show that the entirely monotone least squares estimator attains the near-optimal rate under random design. We further establish a minimax lower bound of $\widetilde{\Omega}(T^{2/3})$, showing that this result cannot be improved. To the best of our knowledge, this work provides the first regret guarantees for multi-index bandits and precisely characterize the trade-offs between structural assumptions and statistical efficiency.
\end{abstract}

\input{iclr2027/introduction}

\section{Conclusion and Future Work}
We propose the setup of multi-index bandits and for special case of monotone functions, obtain regret bounds. The bounds are corroborated by matching minimax lower bounds. One immediate step is to remove the assumption of monotonicity and obtain results for general reward functions. Moreover, we want to study special structures of multi-index functions (like sums of single-index functions) in the bandit setting.
{
Another open question is whether jointly fitting the
projection and the reward functions can attain the same
regret bounds without known anchors.
Our regression analysis fixes the projected coordinates.
Allowing the projection to vary requires a prediction
bound over the joint class and an optimization procedure
beyond the fixed-coordinate convex program of
Appendix~\ref{sec:app_computation_em}.
}

\section*{Acknowledgments}
Sujoy Bhore would like to acknowledge the funding of 
ANRF ARG-MATRICS, Grant 002465, and from Amazon and IBM. 
Avishek Ghosh would like to acknowledge the funding of Amazon (RD/0123-AMAZO09-005, RD/0125-AMAZO09-001), Citadel Securities Quantitative (DO/2025-CTDL002-003) and Optiver India Securities (DO/2026-OPTI002-001).

\subsection*{AI use statement}

In this work, we used generative AI tools to assist with the implementation
of experimental code and  plotting results in Section \ref{appen:exp}. The research questions, theoretical models and
conceptual framework, mathematical claims and proofs, hypotheses, experimental
design, choice of experiments, and interpretation of the results were developed
by the authors without generative AI assistance. Generative AI was not used to
generate synthetic datasets, design or provide feedback on the research
methodology or experiments, support qualitative or thematic data analysis, or
clean and reformat datasets. Translation and analysis of qualitative research
material are not applicable to this work.

Additionally, we used generative AI tools for
editing and paraphrasing manuscript text to improve readability. The choice
of quantities to plot, experimental comparisons, and scientific conclusions
drawn from the experiments were determined by the authors.

All AI-assisted code was manually reviewed, verified, and executed by one of
the authors, who also checked the resulting numerical outputs and figures. All
AI-assisted text was reviewed by the authors. We take responsibility for the
final content of this work, including all text, code, results, and artifacts
produced with the aid of generative AI.

\bibliography{ref}
\bibliographystyle{iclr2027_conference}

\appendix

\input{iclr2027/assumptions_appendix}
\input{coordinatewise_monotone_revised}

\input{em_improved}
\input{iclr2027/experiments_appendix_updated}

\end{document}

%% file: tables/table_colors.tex
\definecolor{headercell}{HTML}{DCE6F1}
\definecolor{bestcell}{HTML}{DDF2DD}
\definecolor{secondcell}{HTML}{FFF0BF}
\definecolor{accentcell}{HTML}{E8E2F4}

%% file: iclr2027/introduction.tex
\section{Introduction}
\label{sec:introduction}

Sequential decision-making with structured reward models is a central theme in online learning and bandits. In the contextual bandit setting, a learner has $K$ actions (a.k.a.\ arms). At each round $t\in [T]$, it selects an action based on observed contextual side information. The goal is to maximize cumulative reward, or equivalently, to minimize regret against the best policy in hindsight. Contextual bandits with linear payoffs are well studied; see, e.g.,~\cite{chu-contextual,yadkori,li2010contextual}. This work inspired nonlinear extensions through generalized linear bandits (GLBs). GLBs build on generalized linear models (GLMs), where the reward depends on the context through a known reward (or link) function. These models show that underlying structure makes sequential learning both statistically and computationally efficient; see, e.g.,~\cite{filippi-glm,li2017provably,zhang2025generalized}.

These models capture many real scenarios. However, even slight misspecification can cause catastrophic performance degradation~\cite{ghosh2017misspecified,bogunovic2021misspecified}. This has driven interest, in statistics and theoretical machine learning, in richer semiparametric reward models. A prominent example is the \emph{single-index model}. Here, the expected reward is an unknown nonlinear function of a single latent projection of the context. Such models are a fundamental paradigm in semiparametric statistics. They have recently regained attention in learning theory~\cite{brillinger1983generalized, lee2024neural,damian2022neural,braun2025learning,kovavcevic2026full}. Unlike GLMs, they do not assume a known reward function. This gives much greater modeling flexibility while keeping a simple latent structure. Recent work brings this idea to bandits as \emph{single-index bandits}, i.e., GLBs with unknown reward functions~\cite{kang2025single,arya2026kernel,ma2025nonparametric}. These works prove sublinear regret for both monotone and general reward functions.

Still, single-index models can be restrictive. In many decision-making problems, rewards depend on several latent factors, not one hidden direction. Examples include recommendation systems, adaptive experimentation, and representation-driven decision making. There, outcomes may arise from interactions among several hidden attributes. A single projection cannot capture this. This motivates \emph{multi-index models}, where rewards depend on multiple latent projections. They are well studied in statistics and gaining attention in theoretical machine learning~\cite{friedman1981projection,li1989regression,li1991sliced,li1992principal}. But moving to multiple indices is much harder~\cite{braun2025learning,bietti2023learning,mousavihosseini2024learning,abbe2023sgd}. One must learn a latent subspace and an unknown multivariate reward function at the same time. This raises a natural question:
\begin{quote}
    \emph{Can one design and analyze online learning algorithms with provably sublinear regret for multi-index bandits?}
\end{quote}
In this paper, we answer the above question in affirmative  under shape restrictions on the unknown reward functions, focusing on multivariate monotonicity. The learner observes a context $X_t\in\R^d$, while the
reward may depend on $X_t$ only through a few linear projections.  This leads to
the multi-index model
$Y_t=g_{a_t}(LX_t)+\xi_t$, where $L\in\R^{r\times d}$ with $r\ll d$ and the
arm-specific functions $g_a:\R^r\to\R$ are unknown.  We call $d$ the
\emph{ambient dimension} and $r$ the \emph{effective dimension}. Thus the
learner must simultaneously recover the relevant low-dimensional coordinates
and learn an unknown multivariate reward function.

Even if the correct $r$-dimensional coordinates were given, learning the
multivariate reward functions remains difficult.  We therefore ask how much
can be gained from a simple shape restriction such as monotonicity.  Unlike
the one-dimensional case, however, there are several distinct notions of
monotonicity when $r\ge2$.  We focus on two nested classes.

The first is \emph{coordinate-wise monotonicity
(CM)}: increasing one coordinate while keeping the others fixed cannot decrease
the reward \cite{han2019isotonic}.  For a differentiable function this means $\partial_i g\ge0$ for
every $i\in[r]$.  The second is \emph{entire monotonicity (EM)} \cite{fangetal}.  Besides the
first-order conditions, it requires every mixed increment across distinct
coordinates to be nonnegative.  For a smooth function, this means
$\partial_S g\ge0$ for every nonempty $S\subseteq[r]$, where each coordinate in
$S$ is differentiated once.  Thus in two dimensions an entirely monotone
function satisfies $\partial_1g,\partial_2g,\partial_{12}g\ge0$.  When $r=1$,
the two classes coincide.

There is a second difficulty that is specific to the unknown multi-index
representation. Classical techniques like Sliced inverse regression based subspace estimation
\cite{li1991sliced,fornasier2012learning,djolonga13high}
identifies the relevant row space, but a shape restriction depends on the basis
used inside that subspace.  For example, $g(z_1,z_2)=z_1+z_2$ is nondecreasing
in both coordinates.  After the reflection $(z_1,z_2)\mapsto(-z_1,z_2)$ the
same surface is written as $-z_1+z_2$, which is decreasing in its first
coordinate.  Hence recovering the subspace up to rotation is not enough. Our algorithms therefore use a specified monotone orientation: known anchor coordinates fix the basis, while the remaining ambient featues are learned. We do not solve orientation learning from an arbitrary monotone representation.

\subsection{Our contributions}
\textbf{Coordinate-wise monotone rewards.}  We introduce the learning algorithm \texttt{CM-MIB}.  The
reward functions are unknown over a continuous $r$-dimensional space, so the
learner cannot run a separate bandit at every context.  We therefore partition
the effective space into cells and run one elimination bandit per cell.  This
creates an approximation error because the reward may vary within a cell.
Coordinate-wise monotonicity gives  the control needed here: the
variation inside one cell can be large, but the sum of the variations over all
cells is small. \texttt{CM-MIB} achieves
$\tildeO[(KT)^{(r+1)/(r+2)}]$ regret, which is tight in the exponent of $T$.  

\textbf{Matching lower bound.}
We obtain a minimax lower bound showing that the exponent on the horizon $T$, i.e., $(r+1)/(r+2)$ is
unavoidable even with known coordinates (basis).  So the growth of the exponent with $r$ comes from learning the rewards, not from estimating the subspace.

\textbf{Entirely monotone rewards.}  The stronger shape constraint makes the
reward functions statistically easier to learn.  With $n$ samples, we prove an
$\tildeO(n^{-2/3})$ squared prediction error for entirely monotone regression
under random design.  The polynomial exponent does not depend on $r$. The key observation is that an entirely monotone function can be represented
as a bounded multiple of a multivariate distribution function.  We combine this representation with bracketing-entropy bounds and a
least-squares argument to obtain the prediction rate. 
\cite{fangetal} derive statistical rates for entirely monotone regression under a fixed design. Our problem, however, involves stochastic contexts, so we need to extend their formulation to the random-design setting.  
{
Our analysis studies least-squares estimation of the
unknown reward function of each arm, using the estimated
projected contexts as inputs. It bounds the prediction
error when the projection is estimated and the
least-squares problem is solved approximately
(Lemma~\ref{lem:misspecified_lse}).
For bounded responses and exact least squares, the same
offline polynomial estimation rate follows from
\citet{bibaut2019fast}.
}
A simple explore-then-commit use of this estimator,
\texttt{EM-MIB}, gives $\tildeO(KT^{3/4})$ regret.

We then use an epoch-based inverse-gap-weighting scheme,
\texttt{EM-MIB+}, which repeatedly updates the reward
estimates and uses them to choose arms.
{
Because these choices depend on the context, an arm can
receive more observations from some context regions than
others. We therefore control prediction error under the
context distributions produced by arm selection
(Proposition~\ref{prop:em_oracle_free}).
}
The resulting algorithm achieves $\tildeO(KT^{2/3})$
regret, matching the minimax lower bound in the exponent
of $T$.

\textbf{Matching lower bound.} We  prove an $\Omega(K^{1/3}T^{2/3})$
minimax lower bound that holds even when the projection $L$ is known.  Hence the
horizon exponent $2/3$ is minimax with known $L$.  With an
unknown $L$, the same holds on any class that contains the lower-bound
instances and has a uniform subspace-estimation guarantee.  In both cases the exponent does not grow with $r$.

\textbf{Simulations.}
We complement the theory with a broad empirical study on synthetic and
{real-context semi-synthetic benchmarks} (Appendix~\ref{appen:exp}).  The experiments recover
the predicted dimension dependence of \texttt{CM-MIB} and show substantial
gains over unstructured baselines.  Interestingly, on several ordinary
entirely monotone instances, the simpler explore--then--commit
\texttt{EM-MIB} has lower finite-horizon regret than \texttt{EM-MIB+},
despite its worse worst-case horizon exponent.  {
On a separate $K=10$ fixed-margin instance, \texttt{EM-MIB+} has lower regret, with an observed tail log--log slope close to $2/3$.
}  The experiments
also illustrate the effect of EM misspecification, chart estimation, the
number of arms, and real context distributions.
{
We also compare with Ma--Cai on a scalar instance where the optimal arm changes with the context and measure computational cost at larger effective dimensions.
}

\section{Problem formulation and preliminaries}
\label{sec:model}

There are $K$ arms, indexed by $[K]=\{1,\ldots,K\}$.  At round $t$ the
learner observes $X_t\in\R^d$, chooses $a_t\in[K]$, and observes
\begin{equation}
\label{eq:model-main}
Y_t=g_{a_t}(LX_t)+\xi_t,
\qquad
R_T=\sum_{t=1}^T\left\{\max_{a\in[K]}g_a(LX_t)-g_{a_t}(LX_t)\right\}.
\end{equation}
Here $L\in\mathbb R^{r\times d}$ is common to all arms and $r\ll d$.
Both $L$ and the functions $g_a:\mathbb R^r\to\mathbb R$ are unknown.
Throughout, the contexts are i.i.d.\ and bounded, $\|X_t\|\le C_X$ almost surely, for a fixed constant $C_X$;
the rewards are bounded by $G_{\max}$; the projected design has a bounded
density on a compact support; and the noise has a common mean-zero,
conditionally $\sigma$-sub-Gaussian distribution.  The formal statements are
given in Assumptions~\ref{ass:features}--\ref{ass:noise} of
Appendix~\ref{app:assumptions}.  Lipschitz continuity is used only when an
estimated projection changes the point at which $g_a$ is evaluated.

\textbf{Coordinate-wise monotonicity.}
For $\ba,\bb\in[0,1]^r$, write $\ba\preceq\bb$ when $a_j\le b_j$ for every
$j\in[r]$.  A function $g:[0,1]^r\to\R$ is coordinate-wise monotone if
$g(\ba)\le g(\bb)$ whenever $\ba\preceq\bb$.  We write
$\FCM(G_{\max})$ for the measurable coordinate-wise nondecreasing functions on
$[0,1]^r$ with values in $[0,G_{\max}]$.

\textbf{Entire monotonicity.}
For a nonempty $S\subseteq[r]$ and $\ba,\bb\in[0,1]^r$ with $a_j<b_j$ for
$j\in S$, define the mixed finite difference
\begin{equation}
\label{eq:mixed-main}
\Delta_S(f;\ba,\bb)
:=\sum_{\bu\in\{0,1\}^S}
(-1)^{|S|-\sum_{j\in S}u_j} f(\bz(\bu)),
\end{equation}
{
Here $a_j=b_j$ for $j\notin S$.
For $j\in S$, set $\bz(\bu)_j=b_j$ when $u_j=1$
and $\bz(\bu)_j=a_j$ when $u_j=0$;
for $j\notin S$, set $\bz(\bu)_j=a_j=b_j$.
}
A function $f:[0,1]^r\to\R$ is entirely monotone if
$\Delta_S(f;\ba,\bb)\ge0$ for every such $S,\ba,\bb$; the class is denoted by
$\FEM$.  For $r=2$, the only new condition beyond coordinate-wise monotonicity
is $f(b_1,b_2)-f(b_1,a_2)-f(a_1,b_2)+f(a_1,a_2)\ge0$.

\textbf{Canonical coordinates and charts.}
The row space of $L$ has many matrix representations, while both CM and EM
depend on the choice of coordinates inside that row space.  We therefore fix
a canonical representation.  After a fixed, known permutation of the ambient
coordinates, take an orthonormal row basis
$L_{\rm raw}=[\,V\mid U\,]$, where $V\in\R^{r\times r}$ is invertible.
We assume
$\|V^{-1}\|_{\op}\le\kappa_0$, where $\kappa_0$ is a fixed bound controlling
the conditioning of this coordinate system.  
We define $L=V^{-1}L_{\rm raw}=[\,I_r\mid W\,]$
and call it the \emph{canonical chart}.
The learner knows which $r$ ambient coordinates form
the identity block, while $W$ remains unknown.
{
We assume that the reward functions are monotone
in these coordinates.
This structure arises when some observed variables
provide separate thresholds for a multivariate outcome.
Consider paired accelerated failure-time regression
\cite{komarek2006bayesian}, where two event times satisfy
$\log T_j=b_j^\top q+\varepsilon_j$, $j=1,2$.
Here $q$ contains observed covariates, the coefficients
$b_1,b_2$ are unknown, and the errors have joint
distribution function $F$.
The probability that both events occur by deadlines
$t_1,t_2$ is
$\Pr(T_1\le t_1,T_2\le t_2\mid q)
=
F(\log t_1-b_1^\top q,\log t_2-b_2^\top q).$
For the context $X=(\log t_1,\log t_2,q^\top)^\top$,
the two indices therefore have coefficient matrix
$L=[\,I_2\mid W\,]$, with rows of $W$ equal to
$-b_1^\top$ and $-b_2^\top$.
Each log-deadline enters only its own index with
coefficient one, giving the known anchors.
The unknown function $F$ is entirely monotone because
its rectangular increments are probabilities.
}

Let $Z=LX\in\R^r$.  Its support is contained in an axis-aligned box
$\mathcal B$, and we let
$S:\mathcal B\to[0,1]^r$ be the increasing coordinate-wise affine rescaling.
Since both CM and EM are preserved by such a rescaling, we formulate the
shape constraints on $[0,1]^r$.  When there is no ambiguity, we continue to
write $g_a$ for the corresponding rescaled reward function.
When $L$ is unknown, we first estimate an orthonormal row basis
$\widehat L_{\rm raw}$ and apply the same normalization to obtain
$\widehat L=[\,I_r\mid\widehat W\,]$, provided its leading block is
sufficiently well conditioned.  We refer to this normalization as the
\emph{canonical lock}.  For a fixed radius $\rho^*>0$, any chart
$[\,I_r\mid W'\,]$ satisfying $\|W'-W\|_F\le\rho^*$ is called a
\emph{nearby chart}.

We require two uniform conditions over such nearby charts.  First, their
projected supports lie in a common rectangle on which every $g_a$ is bounded
by $G_{\max}$ and satisfies the assumed shape constraint.  Second, after
coordinate-wise rescaling to $[0,1]^r$, the projected context has density
bounded above by $M_0'$.  The precise statements are
Assumptions~\ref{ass:monotone_chart} and~\ref{ass:density_chart} in
Appendix~\ref{sec:coordwise_monotone}.

\textbf{Notation.}
We use $\widetilde O(\cdot)$ to suppress logarithmic factors in the horizon
and fixed problem-dependent constants.  Dependence on $K$ is displayed
explicitly; dependence on $r,d$ and other fixed model parameters may appear
in the suppressed factors unless stated otherwise.

\section{Coordinate-wise Monotone Multi-Index Bandits}
\label{sec:cm}

We begin with the function class $\FCM$.  We propose a learning  algorithm that bins the scaled
projected context and runs successive elimination inside each cell.  

\subsection{Algorithm \texttt{CM-MIB}}
\label{subsec:cm-alg-main}

The pseudo code is given in Algorithm~\ref{alg:cm-main}. Fix a grid size $m$ and cell width $h=1/m$, and partition $[0,1]^r$ into $m^r$
cells $\{C_{\mathbf k}\}_{\mathbf{k}=1}^{m^r}$. The basic idea of \texttt{CM-MIB} is to turn the
continuous-context problem into one small bandit problem per cell. 
Whenever the scaled projected context falls in cell $C_{\mathbf k}$, the learner uses only the statistics stored for that cell: an active set of
arms, a count $n_{\mathbf k,a}$ and an empirical mean
$\widehat\mu_a(\mathbf k)$ for each arm.  
Among the active arms it
plays one with the smallest count, and eliminates arm $a$ once its upper
confidence bound is below the lower confidence bound of another active arm. 
We use
$U(n)=(\sigma+G_{\max})\sqrt{2\Lambda/n}$ with
$\Lambda=\log(2KT^{r+2})$, with $U(0)=+\infty$ and initial empirical means zero.

When the coordinates are unknown, the first $T_0$ rounds are used only to
construct the coordinate system in which this cell-wise procedure will run.
One block estimates the latent row space and applies the canonical lock to
obtain $\widehat L$; an independent second block estimates the projected
support $\widehat{\mathcal B}$ and its coordinate-wise rescaling
$\widehat S:\widehat{\mathcal B}\to[0,1]^r$.
{
Specifically, on the second block $I_{\rm box}$, set
$\ell_j=\min_{i\in I_{\rm box}}(\widehat L X_i)_j$,
$u_j=\max_{i\in I_{\rm box}}(\widehat L X_i)_j$,
$\widehat{\mathcal B}=\prod_{j=1}^r[\ell_j,u_j]$, and
$\widehat S(z)_j=(z_j-\ell_j)/(u_j-\ell_j)$.
If any side length is zero, play a fixed fallback arm.
}
For a later context we form
$\widetilde Z_t=
\widehat S(\Pi_{\widehat{\mathcal B}}(\widehat L X_t))$, where
$\Pi_{\widehat{\mathcal B}}$ clips each coordinate to the estimated box, and
run the bandit associated with the cell containing $\widetilde Z_t$.
With known coordinates and a known box, these preliminary steps disappear and
we take $T_0=0$.

The important point is that, once a cell is fixed, the arm-selection rule uses
the cell index and its stored statistics but not the exact location of the
context inside that cell. Thus arm $a$ is compared through a single cell
average
$\mu_a(\mathbf k)=
\E[g_a(Z)\mid \widetilde Z\in C_{\mathbf k}]$,
rather than by estimating the whole function $g_a$. The price of this
compression is the variation of the rewards within a cell; the analysis below
shows that coordinate-wise monotonicity controls the sum of these variations
over all cells.
{
Selecting the least-sampled active arm keeps exploration balanced within
each cell. Finer cells reduce approximation error but spread observations
across more cell-wise bandit problems. The grid size balances these two costs.
}

\begin{algorithm}[t]
\caption{\texttt{CM-MIB}}
\small
\label{alg:cm-main}
\begin{algorithmic}[1]
\STATE \textbf{Input:} $T$, $K$, $r$, burn-in $T_0$, grid size $m$, confidence radius $U(\cdot)$, chart-conditioning bound $\kappa_0$.
\STATE \textbf{Chart.}
If $L$ is known, set $\widehat L=L$.
Otherwise, use the first $\lceil T_0/2\rceil$ rounds for uniform exploration
and estimate
$\widehat L_{\rm raw}
=[\,\widehat V_{\rm raw}\mid\widehat U_{\rm raw}\,]$.
If $\widehat V_{\rm raw}$ is singular or
$\|\widehat V_{\rm raw}^{-1}\|_{\op}>2\kappa_0$,
play a fixed arm thereafter.
Otherwise set
$\widehat L=\widehat V_{\rm raw}^{-1}\widehat L_{\rm raw}
=[\,I_r\mid\widehat W\,]$.

\STATE \textbf{Box.} If the box is known, use it.  Otherwise  use the remaining  $\lfloor T_0/2\rfloor$ burn-in rounds to form
$\widehat{\mathcal B}$ from the coordinate-wise minima and maxima of
$\widehat LX_t$, and freeze the corresponding rescaling map $\widehat S$. {
If any estimated side length is zero, play a fixed arm thereafter.
}
\FOR{$t=T_0+1,\ldots,T$}
    \STATE Compute
    $\widetilde Z_t=
    \widehat S(\Pi_{\widehat{\mathcal B}}(\widehat L X_t))$
    and let $C_{\mathbf k}$ be its grid cell.

    \IF{$C_{\mathbf k}$ is visited for the first time}
        \STATE Set $\mathcal A_{\mathbf k}=[K]$ and
        $n_{\mathbf k,a}=0$ for all $a\in[K]$.
    \ENDIF
  \STATE Play an arm of $\mathcal A_{\mathbf k}$ with the smallest $n_{\mathbf k,a}$, breaking ties by index, Observe $Y_t$ and update
    $n_{\mathbf k,a_t}$ and mean $\widehat\mu_{a_t}(\mathbf k)$.
  \STATE Remove every $a\in\mathcal A_{\mathbf k}$ with
  $\widehat\mu_a(\mathbf k)+U(n_{\mathbf k,a})
  <\max_{b\in\mathcal A_{\mathbf k}}\{\widehat\mu_b(\mathbf k)-U(n_{\mathbf k,b})\}$.
\ENDFOR
\end{algorithmic}
\end{algorithm}

\subsection{Regret upper bound}
\label{subsec:cm-ub-main}

Monotonicity gives no uniform control inside a cell. A monotone function can
jump by $G_{\max}$ inside a single cell. We first show that the difference between the supremum and
infimum of $g$ on cell $C_{\mathbf k}$, when summed over all cells is bounded.

When the projection $L$ is unknown, we use standard inverse-regression
conditions. We assume that $\Sigma_X$, the covariance of context vector, is positive definite and
$\E[X\mid LX]$ is affine in $LX$. Under uniform exploration,
$\Sigma_X^{-1/2}\Cov(\E[X\mid Y,A])\Sigma_X^{-1/2}$ has positive
$r$-th eigenvalue $\lambda_r$. Moreover, from $n$ uniform-exploration
samples, the chosen subspace estimator satisfies
$\E\|P_{\widehat L_{\rm raw}}-P_L\|_{\rm op}^2
\le \frac{C_2dr}{n\lambda_r},$
where, $n\ge n_{\min}$.

Here $P_M$ denotes projection onto the row space of $M$.
{ We use the concrete slicing-free estimator of
Proposition~\ref{prop:concrete_subspace}, which verifies
this bound under bounded features and the population
conditions above.}
$C_2,n_{\min}$ are oracle constants. 

\begin{theorem}[\texttt{CM-MIB} regret]
\label{thm:cm-main}
Under the bounded stationary model, anchor-coordinate and nearby-density conditions stated above, suppose the links are CM and Lipschitz, and the
subspace estimator satisfies the mean-square guarantee stated above. Then, for $r\geq 1$, by choosing $T_0\asymp T^{2/3}$, and the cell width $h\asymp(KT)^{-1/(r+2)}$ up to logarithmic factors, Algorithm \ref{alg:cm-main} achieves
\[
\E[R_T]\le\tildeO \!\left[(KT)^{(r+1)/(r+2)}\right].
\]

\end{theorem}

The  proofs are Theorems~\ref{thm:cm_known} and~\ref{thm:cm_regret_bound} in
Appendix~\ref{sec:coordwise_monotone}.

\subsection{Lower bound}
\label{subsec:cm-lower-main}

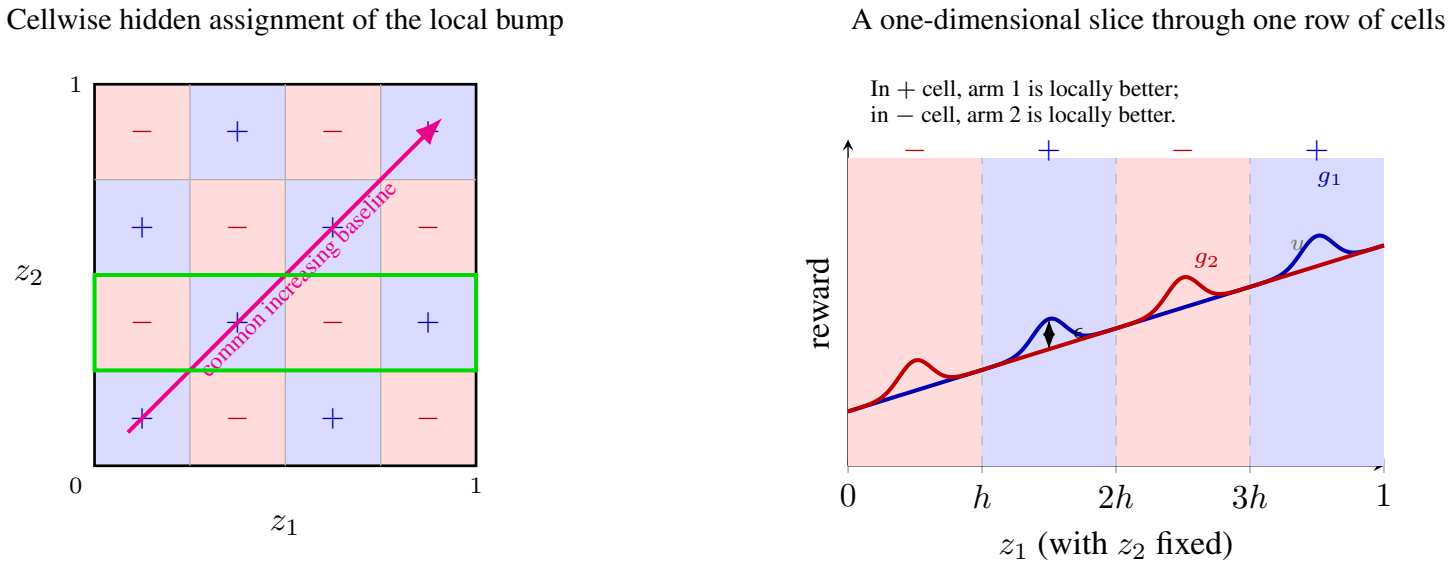
\begin{figure}[t]
\centering
\resizebox{0.7\columnwidth}{!}{

\begin{tikzpicture}[>=Latex]

\colorlet{plusfill}{blue!14}
\colorlet{minusfill}{red!14}
\colorlet{plusline}{blue!70!black}
\colorlet{minusline}{red!75!black}
\colorlet{basecol}{black!55}

\begin{scope}[shift={(0,0)}]
    \node[font=\small] at (2,4.65)
    {Cellwise hidden assignment of the local bump};

    \fill[plusfill]  (0,0) rectangle (1,1);
    \fill[minusfill] (1,0) rectangle (2,1);
    \fill[plusfill]  (2,0) rectangle (3,1);
    \fill[minusfill] (3,0) rectangle (4,1);

    \fill[minusfill] (0,1) rectangle (1,2);
    \fill[plusfill]  (1,1) rectangle (2,2);
    \fill[minusfill] (2,1) rectangle (3,2);
    \fill[plusfill]  (3,1) rectangle (4,2);

    \fill[plusfill]  (0,2) rectangle (1,3);
    \fill[minusfill] (1,2) rectangle (2,3);
    \fill[plusfill]  (2,2) rectangle (3,3);
    \fill[minusfill] (3,2) rectangle (4,3);

    \fill[minusfill] (0,3) rectangle (1,4);
    \fill[plusfill]  (1,3) rectangle (2,4);
    \fill[minusfill] (2,3) rectangle (3,4);
    \fill[plusfill]  (3,3) rectangle (4,4);

    \draw[thick] (0,0) rectangle (4,4);

    \foreach \x in {1,2,3} \draw[gray!60] (\x,0) -- (\x,4);
    \foreach \y in {1,2,3} \draw[gray!60] (0,\y) -- (4,\y);

    \node[below] at (2,-0.4) {$z_1$};
    \node[left] at (-0.4,2) {$z_2$};

    \node[below left] at (0,0) {\scriptsize $0$};
    \node[below] at (4,0) {\scriptsize $1$};
    \node[left] at (0,4) {\scriptsize $1$};

    \node[text=plusline]  at (0.5,0.5) {\small $+$};
    \node[text=minusline] at (1.5,0.5) {\small $-$};
    \node[text=plusline]  at (2.5,0.5) {\small $+$};
    \node[text=minusline] at (3.5,0.5) {\small $-$};

    \node[text=minusline] at (0.5,1.5) {\small $-$};
    \node[text=plusline]  at (1.5,1.5) {\small $+$};
    \node[text=minusline] at (2.5,1.5) {\small $-$};
    \node[text=plusline]  at (3.5,1.5) {\small $+$};

    \node[text=plusline]  at (0.5,2.5) {\small $+$};
    \node[text=minusline] at (1.5,2.5) {\small $-$};
    \node[text=plusline]  at (2.5,2.5) {\small $+$};
    \node[text=minusline] at (3.5,2.5) {\small $-$};

    \node[text=minusline] at (0.5,3.5) {\small $-$};
    \node[text=plusline]  at (1.5,3.5) {\small $+$};
    \node[text=minusline] at (2.5,3.5) {\small $-$};
    \node[text=plusline]  at (3.5,3.5) {\small $+$};

    \draw[very thick,->,magenta] (0.35,0.35) -- (3.65,3.65);
    \node[magenta, rotate=45, font=\scriptsize] at (2.15,1.95)
    {common increasing baseline};

    \draw[very thick, green!85!black] (0,1) rectangle (4,2);

\end{scope}

\begin{scope}[shift={(7.9,0.0)}]
    \node[font=\small] at (3.15,4.65)
    {A one-dimensional slice through one row of cells};

    \begin{axis}[
        width=7.2cm,
        height=5.0cm,
        xmin=0, xmax=1,
        ymin=0, ymax=1.08,
        axis lines=left,
        xlabel={$z_1$ (with $z_2$ fixed)},
        ylabel={reward},
        xtick={0,0.25,0.5,0.75,1},
        xticklabels={$0$,$h$,$2h$,$3h$,$1$},
        ytick=\empty,
        domain=0:1,
        samples=300,
        clip=false
    ]

    \path[fill=minusfill] (axis cs:0,0) rectangle (axis cs:0.25,1.02);
    \path[fill=plusfill]  (axis cs:0.25,0) rectangle (axis cs:0.50,1.02);
    \path[fill=minusfill] (axis cs:0.50,0) rectangle (axis cs:0.75,1.02);
    \path[fill=plusfill]  (axis cs:0.75,0) rectangle (axis cs:1.00,1.02);

    \addplot[gray!55, dashed] coordinates {(0.25,0) (0.25,1.02)};
    \addplot[gray!55, dashed] coordinates {(0.50,0) (0.50,1.02)};
    \addplot[gray!55, dashed] coordinates {(0.75,0) (0.75,1.02)};

    \node[font=\small, text=minusline] at (axis cs:0.125,1.045) {$-$};
    \node[font=\small, text=plusline]  at (axis cs:0.375,1.045) {$+$};
    \node[font=\small, text=minusline] at (axis cs:0.625,1.045) {$-$};
    \node[font=\small, text=plusline]  at (axis cs:0.875,1.045) {$+$};

    \addplot[basecol, thick] {0.18 + 0.55*x};
    \node[font=\scriptsize, text=basecol] at (axis cs:0.84,0.73)
    {$u$};

    \addplot[plusline, very thick]
    {0.18 + 0.55*x
     + 0.10*exp(-((x-0.375)^2)/0.0018)
     + 0.10*exp(-((x-0.875)^2)/0.0018)};

    \addplot[minusline, very thick]
    {0.18 + 0.55*x
     + 0.10*exp(-((x-0.125)^2)/0.0018)
     + 0.10*exp(-((x-0.625)^2)/0.0018)};

    \node[font=\scriptsize, text=plusline] at (axis cs:0.90,0.95) {$g_1$};
    \node[font=\scriptsize, text=minusline] at (axis cs:0.67,0.68) {$g_2$};

    \draw[<->, thin] (axis cs:0.375,0.385) -- (axis cs:0.375,0.485);
    \node[font=\scriptsize] at (axis cs:0.43,0.44) {$\epsilon$};

    \node[anchor=west, align=left, font=\scriptsize] at (axis cs:0.02,1.2)
    {In  \(+\) cell, arm 1 is locally better;\\
     in \(-\) cell, arm 2 is locally better.};

    \end{axis}
\end{scope}

\end{tikzpicture}
}
\caption{
Illustration of the coordinate-wise monotone lower-bound construction.
The domain is partitioned into cells of width \(h\).
All arms share a common increasing baseline \(u\).
Each cell carries a hidden sign:
in a \(+\) cell, arm 1 receives a local bump of height \(\epsilon\);
in a \(-\) cell, arm 2 receives that bump.
Thus the identity of the better arm changes from cell to cell,
while both reward functions remain coordinate-wise monotone because the common baseline dominates the local perturbations.
}
\label{fig:cm-lb-polished}
\end{figure}

We now look at the minimax lower bound over the class of all coordinate-wise monotone reward functions.
\begin{theorem}[CM lower bound]
\label{thm:cm-lb-main}
Let $\Theta_{\rm CM}$ denote the class of instances with known $L=I_r$, contexts uniformly distributed on $[0,1]^r$, independent Gaussian noise with fixed positive variance, and coordinate-wise monotone reward functions taking values in $[0,G_{\max}]$ and satisfying a fixed positive Lipschitz bound. Then, for every fixed $r\ge1$ and $K\ge2$, and for all sufficiently large $T$,
\[
\inf_{\pi}\sup_{\theta\in\Theta_{\rm CM}}
\E_{\theta}[R_T(\pi)]
\ge c\,T^{(r+1)/(r+2)},
\]
where $c>0$ depends only on the fixed problem parameters. Equivalently, for every policy $\pi$, there exists an instance $\theta\in\Theta_{\rm CM}$ for which the above lower bound holds.
\end{theorem}

\paragraph{Construction.} We now construct a problem instance to discuss the minimax lower bound. The dependence on $r$ is intrinsic to the CM class. We make the problem tractable by giving the learner the projection information $d=r$, $L=I_r$, contexts uniform on $[0,1]^r$, and Gaussian noise. Partition the domain into cells of width $h$. All arms share the increasing baseline $u(z)=\frac{G_{\max}}{2r}\sum_j z_j$. In each cell, an independent hidden sign determines whether arm~1 or arm~2 is better by a local perturbation of height $\epsilon$ (see Fig~ \ref{fig:cm-lb-polished}). The perturbation vanishes at the cell boundary, and with $\epsilon=G_{\max}h/(8r^2)$, the slope of the baseline dominates its variation, so every arm remains monotone and Lipschitz.

A cell is visited about $Th^r$ times, while distinguishing its hidden sign requires about $\sigma^2/\epsilon^2$ samples. Choosing $\epsilon^2Th^r\asymp\sigma^2$ gives $h\asymp T^{-1/(r+2)}$ and $\epsilon\asymp h$. The learner therefore chooses the wrong arm on a constant fraction of rounds, giving regret of order $T\epsilon\asymp T^{(r+1)/(r+2)}$. The full construction is in Appendix~\ref{subsec:cm_lower}.

\begin{remark}[Intrinsic dimension dependence]
The lower bound already holds when $L$ is known.  Hence the exponent
$(r+1)/(r+2)$ is not caused by estimating the latent subspace; it is an
intrinsic limitation of coordinate-wise monotonicity.  In particular, the
exponent approaches one as $r$ grows.
\end{remark}

\section{Entirely Monotone Multi-Index Bandits}
\label{sec:em}

Unlike coordinate-wise monotonicity, which controls only first-order increments, entire monotonicity controls all mixed increments. We show that this extra structure removes $r$ from the polynomial exponent of the horizon.

\subsection{Entirely monotone regression under random design}
\label{subsec:em-reg-main}
\cite{fangetal} obtains statistical rates of entirely monotone regression for fixed design. However, as evident from our problem structure, we need to extend the formulation to random design. By \cite{fangetal} (Lemma~\ref{lem:intrep}), every bounded right-continuous
$f\in\FEM$ can be written as
\begin{equation}
\label{eq:em-representation-main}
f(\bz)=f(\bzero)+\int_{[0,1]^r}\mathbf 1\{\ba\preceq\bz\}\,d\nu(\ba),
\qquad \nu\ge0,\quad \nu([0,1]^r)=f(\bone)-f(\bzero).
\end{equation}
We call $\mathbf z\mapsto\mathbf 1\{\mathbf a\preceq\mathbf z\}$ the
\emph{corner indicator} anchored at $\mathbf a$. Thus an entirely monotone function is an intercept plus a nonnegative mixture of corner indicators; normalizing $\nu$ by its total mass turns this mixture into a multivariate distribution function. Equivalently, an entirely monotone function is an intercept plus a bounded nonnegative multiple of a distribution function. We fit over
\[
\mathcal F_V=\bigl\{\beta+f:\ |\beta|\le G_{\max},\ f(\bzero)=0,\
f(\bone)\le V_{\max},\ f\text{ right-continuous and entirely monotone}\bigr\},
\]
where one may always take $V_{\max}=2G_{\max}$, since $|g_a|\le G_{\max}$, its corner difference is at most
$2G_{\max}$.  Given i.i.d.\ data
$(Z_i,Y_i)_{i=1}^n$, we use any approximate least-squares fit
$\widehat f\in\mathcal F_V$ with
\begin{equation}
\label{eq:em-lse-main}
\frac1n\sum_{i=1}^n\bigl(Y_i-\widehat f(Z_i)\bigr)^2
\le
\inf_{f\in\mathcal F_V}
\frac1n\sum_{i=1}^n\bigl(Y_i-f(Z_i)\bigr)^2+\eta_n.
\end{equation}

The fast rate comes from \emph{bracketing entropy}, the logarithm of the number
of pairs $\ell\le u$ of $L_2$-width $\epsilon$ needed to sandwich every
function in the class.  For distribution functions it is of order
$\epsilon^{-1}$ up to logarithms \cite{gao2013bracketing}, and we show, by
\eqref{eq:em-representation-main} the same holds for $\mathcal F_V$
(Lemma~\ref{lem:em_bracketing}).  The bound is stated for Lebesgue measure,
but a design density bounded by $M$ only enlarges bracket widths by $\sqrt M$
(Lemma~\ref{lem:bracket_transfer}).  A least-squares argument then
gives the following bound.

\begin{theorem}[Entirely monotone regression]
\label{thm:em-regression-main}
Under a bounded design density and conditionally sub-Gaussian noise, for a
bounded truth $g\in\mathcal F_V$,
\begin{equation}
\label{eq:em-regression-main}
\E\norm{\widehat f-g}_{L_2(P_Z)}^2
\le
C n^{-2/3}\{\log(en)\}^{q_r}+C\eta_n,
\qquad
q_r=\max\left\{2,\frac{4r-2}{3}\right\}.
\end{equation}
\end{theorem}

\begin{remark}[Dependence on the effective dimension]
The polynomial rate $n^{-2/3}$ does not depend on $r$.  The dimension
still enters through logarithmic factors and constants, so the theorem is
not uniform in $r$.  This is the main statistical distinction from the
coordinate-wise monotone class.
\end{remark}

{
\begin{remark}[Relation to earlier regression results]
For bounded responses and exact least squares,
Theorem~1 of \citet{bibaut2019fast} gives the same
$\widetilde O_P(n^{-2/3})$ squared prediction rate.
Our bandit algorithm must additionally account for
estimating the projection. For a fixed arm $a$, we fit
rewards using $U=\widehat S(\widehat L X)$, so the
regression target is
$m(u)=\E[Y\mid U=u,A=a]$.
Although $g_a$ is entirely monotone in the true coordinates,
$m$ may violate entire monotonicity in the estimated
coordinates. The residual $Y-m(U)$ may also depend on $U$.
Section~\ref{subsec:em_transfer} constructs an EM function
$f_{0,a}$ with $\|m-f_{0,a}\|_\infty\le\beta$,
where $\beta=L_gC_X\epsilon_W$.
Lemma~\ref{lem:misspecified_lse} first bounds the distance
between the fitted function $\widehat f_a$ and $f_{0,a}$.
Since $f_{0,a}$ is close to $m$, it follows that
\[
\|\widehat f_a-m\|_{L_2(P_{U\mid A=a})}^2
\le 
 \underbrace{\widetilde{\mathcal O}(n_a^{-2/3})}
             _{\text{finite-sample error}}
 +\underbrace{O(\beta^2)}_{\text{projection error}}
 +\underbrace{O(\eta_{n_a})}_{\text{optimisation error}}
.
\]
The lemma gives both a high-probability bound and the
corresponding expectation bound.
\end{remark}
}

\paragraph{Computability.}
The fit in \eqref{eq:em-lse-main} is computationally explicit for fixed $r$.
On a sample of size $n$, the problem reduces to a finite convex program over
corner-indicator functions on the sample grid.  A Frank--Wolfe procedure
reaches the required optimisation tolerance $\eta_n\le n^{-2/3}$ after
$O(n^{2/3})$ iterations, and therefore gives polynomial-time computation for
fixed $r$. {
The full sample dictionary can contain
$(n+1)^r-1$ atoms, and \texttt{EM-MIB+} performs up to $K$ fits
per doubling epoch. These are the main computational
costs as the effective dimension and sample size grow.
} The finite reduction, algorithm, and arithmetic complexity are
given in Appendix~\ref{sec:app_computation_em}; see in particular
Proposition~\ref{prop:fw_guarantee}.

\begin{algorithm}[t!]
\caption{\texttt{EM-MIB}}
\small
\label{alg:em-etc-main}
\begin{algorithmic}[1]
\STATE \textbf{Input:} $T$, $K$, exploration budget $N\le T$.
\STATE Pull arms uniformly for the first $N$ rounds, and split these rounds
into three independent blocks of about $N/3$ rounds each.
\STATE \textbf{Chart.} Estimate $\widehat L_{\rm raw}$ on the first block and
apply the canonical lock; if it is rejected, play a fixed arm thereafter.
\label{step:etc-lock}
\STATE \textbf{Box.} Form $\widehat{\mathcal B}$ and $\widehat S$ from the
second block.  If the box is degenerate, play a fixed arm thereafter.
\label{step:etc-box}
\STATE \textbf{Fit.} For each arm $a$, fit $\widehat f_a\in\mathcal F_V$ on
its third-block rounds with $\widehat LX_t\in\widehat{\mathcal B}$, with
tolerance $\eta_{n_a}\le n_a^{-2/3}$ (zero function if $n_a=0$).
\label{step:etc-fit}
\FOR{$t=N+1,\ldots,T$}
  \IF{$\widehat LX_t\in\widehat{\mathcal B}$}
    \STATE $U_t=\widehat S(\widehat LX_t)$; play
    $a_t\in\argmax_a\widehat f_a(U_t)$.
  \ELSE
    \STATE Play a fixed arm.
  \ENDIF
\ENDFOR
\end{algorithmic}
\end{algorithm}

\subsection{A simple explore-then-commit algorithm: \texttt{EM-MIB}}
\label{subsec:em-mib-main}

We first use the regression result in a simple explore-then-commit scheme.
\texttt{EM-MIB} spends the first $N$ rounds on uniform exploration and splits
them into three independent blocks.  The first block estimates the latent
subspace and converts it to the canonical chart $\widehat L$.  The second
estimates the projected support and the increasing rescaling
$\widehat S:\widehat{\mathcal B}\to[0,1]^r$.  On the third block, each arm is
pulled uniformly and an entirely monotone regression function
$\widehat f_a\in\mathcal F_V$ is fitted to its observations.  After these three
steps the estimates are frozen.  For every later context inside
$\widehat{\mathcal B}$, the learner computes
$U_t=\widehat S(\widehat L X_t)$ and plays
$a_t\in\argmax_a\widehat f_a(U_t)$.  Contexts outside the estimated box are
rare and are handled by a fixed fallback arm.  Algorithm~\ref{alg:em-etc-main}
summarizes the procedure.

The three blocks separate the estimation of the coordinates, the scaling box,
and the reward functions.  Up to constants, each arm receives $N/K$ regression
samples, so Theorem~\ref{thm:em-regression-main} gives prediction error of
order $(N/K)^{-1/3}$.  Thus the exploration and exploitation costs satisfy
$\E[R_T]\lesssim N+K^{4/3}TN^{-1/3}$.  Balancing them gives
$N\asymp KT^{3/4}$.The chart step uses the same {concrete subspace estimator} as CM-MIB, {with its mean-square guarantee verified in
Proposition~\ref{prop:concrete_subspace}.} 

Throughout this section, we use the bounded stationary model and canonical
coordinates described above. For unknown $L$, we additionally assume the
mean-square subspace guarantee
$\E\|P_{\widehat L_{\rm raw}}-P_L\|_{\rm op}^2
\le C_2dr/(n\lambda_r)$ for $n\ge n_{\min}$.
\begin{theorem}[\texttt{EM-MIB} regret]
\label{thm:em-main}
Under the standing conditions above, suppose the reward functions are
Lipschitz and entirely monotone and the projected design has bounded density.
Then \texttt{EM-MIB}, with $N\asymp KT^{3/4}$ up to logarithmic factors,
satisfies
\[
\E[R_T]\le
\widetilde O\!\left(KT^{3/4}+\sqrt K\,T^{5/8}\right).
\]
\end{theorem}

\begin{remark}
The $T^{3/4}$ rate is a consequence of the one-shot
explore--then--commit conversion, not of the regression rate itself.
The estimator has squared prediction error $\widetilde O(n^{-2/3})$;
the loss occurs because EM-MIB freezes the fitted functions after the
initial exploration phase.
\end{remark}

\subsection{An epoch-based algorithm: \texttt{EM-MIB+}}
\label{subsec:em-oracle}

\texttt{EM-MIB+} avoids the one-shot limitation of \texttt{EM-MIB} by
repeatedly refitting the reward functions and continuing to explore arms that
remain competitive.

The chart and scaling box are estimated once at the beginning.  A later round
is called \emph{retained} when $\widehat L X_t\in\widehat{\mathcal B}$; rounds
outside the box use the fallback arm and are discarded from regression.
Retained rounds are divided into epochs of doubling length.  At the beginning
of epoch $m$, each arm is refitted using its observations from epoch $m-1$.
For a new context, let $\widehat a_t$ be the arm with the largest fitted
reward.  Every other arm $a$ is sampled with probability
$p_t(a)=1/(K+\gamma_m[\widehat f_{m,\widehat a_t}(U_t)
-\widehat f_{m,a}(U_t)])$, and the remaining probability is assigned to
$\widehat a_t$.  Hence arms with small estimated gaps continue to be explored,
while clearly inferior arms are sampled less often.  This is the
inverse-gap-weighting rule used in Algorithm~\ref{alg:em-igw-main}.

Let $\Xi(n)$ be a known upper envelope for the prediction error; up to
logarithmic and fixed model-dependent factors,
$\Xi(n)=\widetilde O(Kn^{-2/3}+\beta^2)$, where $\beta$ accounts for
chart-estimation error.  Inverse-gap weighting converts this
squared prediction error into epoch regret of order
$2^m\sqrt{K\Xi(2^{m-1})}$, which is $O(K2^{2m/3})$.  Summing the doubling
epochs therefore gives $\widetilde O(KT^{2/3})$ regret.

Two technical issues arise because the data are now collected adaptively.
First, the chart estimate must hold with high probability over all epochs.
We obtain this by running the mean-square subspace estimator on
$O(\log T)$ independent blocks and selecting an estimate supported by a
majority of the others.  Second, an arm played with probability $q_a$ receives about $nq_a$
samples, while conditioning on that arm can inflate the design density by
a factor of order $1/q_a$.  The EM regression bound therefore gives
conditional squared error of order
$q_a^{-1/3}(nq_a)^{-2/3}=q_a^{-1}n^{-2/3}$.
In the joint prediction error this is weighted by $q_a$, so the dependence
on $q_a$ cancels.  Summing over the $K$ arms gives
$\widetilde{\mathcal O}(Kn^{-2/3})$ without an arm-conditional density
assumption; see Proposition~\ref{prop:em_oracle_free}.

{
\paragraph{Relation to offline regression.}
For \texttt{EM-MIB+}, each arm's reward function is estimated
using only the contexts where that arm was selected.
The offline rate of \citet{bibaut2019fast} must therefore
be combined with control of the resulting context
distributions and arm sample sizes.
The preceding calculation provides this additional step:
Proposition~\ref{prop:em_oracle_free} gives a joint
prediction bound that remains valid for any arm-selection
policy used within an epoch. This is the prediction
guarantee needed in the regret analysis of \texttt{EM-MIB+}.
}

\begin{algorithm}[!htbp]
\caption{\texttt{EM-MIB+}}
\small
\label{alg:em-igw-main}
\begin{algorithmic}[1]
\STATE \textbf{Input:} $T$, $K$, initial length $T_1$, error envelope $\Xi(\cdot)$.
\STATE \textbf{Chart.} Pull arms uniformly on a subspace block of
$n_{\rm sub}\asymp T_1$ rounds.  Split it into $k=\lceil16\log T\rceil$
sub-blocks, estimate a projector on each, and keep the one closest to a
majority of the others.  Apply the canonical lock as in
Step~\ref{step:etc-lock} of Algorithm~\ref{alg:em-etc-main}.
\STATE \textbf{Box.} Form $\widehat{\mathcal B}$ and $\widehat S$ from an
independent block, as in Step~\ref{step:etc-box} of
Algorithm~\ref{alg:em-etc-main}.  On every later context outside the box,
play a fixed arm and discard the observation.
\STATE Sample uniformly in the first epoch of two retained rounds.
\FOR{epochs $m=2,3,\ldots$ of length $2^m$}
  \STATE Fit $\widehat f_{m,a}$ for each arm as in
  Step~\ref{step:etc-fit} of Algorithm~\ref{alg:em-etc-main}, but on its
  retained data from epoch $m-1$; set $\gamma_m=\frac12\sqrt{K/\Xi(2^{m-1})}$.
  \FOR{each retained round $t$ of epoch $m$}
    \STATE $U_t=\widehat S(\widehat LX_t)$,\quad
    $\widehat a_t\in\argmax_a\widehat f_{m,a}(U_t)$.
    \STATE For $a\neq\widehat a_t$, set
    $p_t(a)=1/\bigl(K+\gamma_m[\widehat f_{m,\widehat a_t}(U_t)-\widehat f_{m,a}(U_t)]\bigr)$;
    give the rest to $\widehat a_t$.  Sample $a_t\sim p_t$.
  \ENDFOR
\ENDFOR
\end{algorithmic}
\end{algorithm}

\begin{theorem}[\texttt{EM-MIB+} regret]
\label{thm:em-oracle-main}
Under the same model conditions as Theorem~\ref{thm:em-main}, with known
upper bounds on the constants used to calibrate $\Xi$, and with
$T_1\asymp T^{2/3}$, we have
$\E[R_T]\le
\widetilde{\mathcal O}\!(KT^{2/3}).$
\end{theorem}

Thus the epoch-based procedure fully exploits the $n^{-2/3}$ entirely
monotone regression rate, yielding $\widetilde O(KT^{2/3})$ regret under
the standing EM conditions. The polynomial exponent in $T$ remains $2/3$;
estimating the chart affects only the dependence on the fixed dimension and
model parameters. Under the additional arm-conditional design condition, the
dependence on the number of arms improves from $K$ to $K^{5/6}$.
The full statements and proofs of both bounds are given in
Appendix~\ref{subsec:em_oracle_upper}; see \ref{subsec:em_oracle_free}.

\subsection{Minimax lower bound}
\label{subsec:em-lb-main}

We next show that the $T^{2/3}$ horizon exponent is unavoidable.  As in the
CM lower bound, we make the problem easier by giving the projection to the
learner.  Thus the hardness below comes entirely from learning the reward
functions.

\begin{theorem}[EM minimax lower bound]
\label{thm:em-lb-main}
Let $\Theta_{\rm EM}$ denote the bounded Lipschitz EM instances satisfying
the standing model, chart, variation, linearity, and population
SIR-identifiability conditions. No subspace-estimation oracle is assumed.
Then, for $K\ge2$ and all sufficiently large $T$,
\[
\inf_\pi\sup_{\theta\in\Theta_{\rm EM}}
\E_\theta[R_T(\pi)]
\ge cK^{1/3}T^{2/3},
\]
where $c>0$ depends only on the fixed problem parameters. The bound already
holds in the easier setting where $L$ is revealed to the learner.
\end{theorem}

\textbf{Construction.} Take $L=[\,I_r\mid 0\,]$ and rescale the projected context to $Z\in[0,1]^r$. All arms share the increasing additive baseline $\sum_{i=1}^r w_iZ_i$ with distinct positive weights $w_i$. We partition the first coordinate into $N$ slabs. Each slab $j$ has an independent hidden label $\omega_j\in[K]$ that names the better arm there. That arm receives a trapezoidal bump of height $\epsilon\asymp 1/N$ supported inside the slab, and the other arms keep only the baseline.

The bump is chosen so that baseline plus bump remains nondecreasing in $z_1$. Every reward is additive across coordinates, so all mixed differences of order at least two vanish, and hence every reward is entirely monotone. The distinct weights play no role in the testing argument. They keep every latent direction visible to population inverse regression, so the SIR-identifiability condition also holds. Section~\ref{subsec:em_lower} verifies all model conditions.

Each slab is visited about $T/N$ times. On a constant fraction of these visits, the learner cannot tell which of the $K$ arms carries the Gaussian mean shift $\epsilon$ when $\epsilon^2T/N\lesssim K\sigma^2$. With $\epsilon\asymp 1/N$, this gives the hard scale $N\asymp(T/K)^{1/3}$. The learner loses order $\epsilon$ on each ambiguous visit, so the regret is of order $T\epsilon\asymp K^{1/3}T^{2/3}$.

The formal lower-bound construction and testing argument are given in
Theorem~\ref{thm:em_lower}. Together with Theorem~\ref{thm:em-oracle-main},
this shows that the upper and lower bounds match in the horizon exponent
$2/3$, independently of $r$. For known $L$, this yields the minimax horizon
rate $\widetilde\Theta(T^{2/3})$. For unknown $L$, the same conclusion holds
conditional on the stated uniform subspace-estimation guarantee. The
dependence on $K$ remains open: $K^{1/3}$ in the lower bound versus $K$ in the
general upper bound.

%% file: iclr2027/assumptions_appendix.tex
\section{Assumptions}
\label{app:assumptions}
We use the bounded-feature and stationary-noise conditions throughout. Lipschitz continuity and the subspace oracle are required only for unknown-chart upper bounds; linearity and population identifiability describe the inverse-regression model. Known-chart results and lower bounds do not assume the subspace oracle.
The notation $\|\cdot\|$ is used to denote the Euclidean norm.

\begin{assumption}[Bounded Features]\label{ass:features}
The feature vectors $\{X_t\}_{t \geq 1}$ are i.i.d. and
$\|X_t\| \leq C_X$ almost surely for some constant $C_X < \infty$.
\end{assumption}
The boundedness assumption is ubiquitous in contextual, linear and
generalized bandits (\cite{yadkori,chu-contextual,filippi-glm}).

\begin{assumption}[Lipschitz reward]\label{ass:lipschitz_main}
Each $g_a:\R^r \to \R$ is $L_g$-Lipschitz and bounded:
$|g_a(\bz) - g_a(\bz')| \le L_g\,\|\bz-\bz'\|$ and
$|g_a(\bz)| \le G_{\max}$ for
all $\bz,\bz' \in \R^r$ and all $a \in [K]$.
\end{assumption}
Even for the study of single index bandits, bounded Lipschitz
assumption is often used for tractability
(\cite{kang2025single,ma2025nonparametric}).

\begin{assumption}[Bounded design density]\label{ass:density_main}
The projected variable $Z := LX$ has a density $f_Z$
on a compact set $\mathcal{Z} \subset \R^r$ satisfying
$0\le f_Z(\bz)\le M_0<\infty$ for all
$\bz \in \mathcal{Z}$.
\end{assumption}

\begin{assumption}[Sub-Gaussian noise]\label{ass:noise}
The noise variables have a common zero-mean distribution.
At each round, $\xi_t$ is independent of
$(X_t,A_t,\mathcal F_{t-1})$, where $\mathcal F_{t-1}$
denotes the history before round $t$.
They satisfy
\[
  \E[\xi_t\mid X_t,A_t,\mathcal F_{t-1}]=0,
  \qquad
  \E[e^{\lambda\xi_t}\mid X_t,A_t,\mathcal F_{t-1}]
  \le e^{\lambda^2\sigma^2/2},
  \qquad \lambda\in\R.
\]
\end{assumption}
The following two conditions identify the subspace through
population inverse regression.
{
Proposition~\ref{prop:concrete_subspace} below verifies
the required finite-sample guarantee for a concrete estimator
under these conditions and bounded features.
}

\begin{assumption}[Linearity condition]\label{ass:linearity}
The covariance matrix $\Sigma_X:=\Cov(X)$ is positive definite,
and $\E[X\mid LX]$ is an affine function of $LX$.
\end{assumption}

\begin{assumption}[SIR identifiability]\label{ass:eigengap}
Define the population exploration distribution by drawing
$X$ from the context distribution, drawing $A$ uniformly
from $[K]$ independently of $X$, and setting
$Y=g_A(LX)+\xi$.
Here $\xi$ has the distribution in
Assumption~\ref{ass:noise} and is independent of $(X,A)$.
The matrix
\[
  \Sigma_X^{-1/2}
  \Cov\!\bigl(\E[X\mid Y,A]\bigr)
  \Sigma_X^{-1/2}
\]
has a strictly positive $r$-th eigenvalue, denoted by $\lambda_r$.
\end{assumption}

The symmetric matrix in Assumption~\ref{ass:eigengap}
has the same eigenvalues as
$\Sigma_X^{-1}\Cov(\E[X\mid Y,A])$.
The symmetric form makes their ordering explicit.

Assumption~\ref{ass:linearity} is required only along the
specified index space.
It holds for elliptically symmetric features.
It also holds for a coordinate-aligned product design when
the remaining coordinates are independent of the index
coordinates.
Assumption~\ref{ass:eigengap} requires inverse regression
to detect every direction of the index space.
Neither condition follows from boundedness or Lipschitzness
of the reward functions.

\paragraph{Statistical guarantee for subspace estimation.}
The unknown-chart upper bounds require a quantitative
subspace-estimation guarantee.
We state this separately from the model assumptions.
It is not imposed by the known-chart results or by the
lower-bound constructions.

\begin{assumption}[Mean-square subspace oracle]
\label{ass:subspace_mse}
From $n$ independent observations drawn from the uniform
exploration distribution of Assumption~\ref{ass:eigengap},
the chosen subspace estimator returns an $r$-dimensional
row space represented by $\widehat L_{\rm raw}$.
There are constants $C_2<\infty$ and $n_{\min}<\infty$
such that, for every deterministic $n\ge n_{\min}$,
\begin{equation}
\label{eq:subspace_mse}
  \E\!\left[
    \|P_{\widehat L_{\rm raw}}-P_L\|_{\op}^{2}
  \right]
  \le
  \frac{C_2dr}{n\lambda_r}.
\end{equation}
Here $P_M$ denotes the orthogonal projector onto the row
space of $M$.
The constants $C_2$ and $n_{\min}$ may depend on the
exploration distribution and the chosen estimator,
but not on $n$.
Any such dependence is retained in the upper-bound constants.
\end{assumption}

{
\begin{proposition}[A concrete estimator satisfying the
mean-square subspace guarantee]
\label{prop:concrete_subspace}
Fix a uniform-exploration distribution $P$ satisfying
Assumptions~\ref{ass:features}, \ref{ass:noise},
\ref{ass:linearity}, and~\ref{ass:eigengap}.
The estimator below satisfies
\[
\E_P\!\left[
 \|P_{\widehat L_{\rm raw}}-P_L\|_{\op}^2
\right]\le \frac{C(P)}{n},
\]
where $C(P)<\infty$ is independent of $n$.
Consequently, it satisfies Assumption~\ref{ass:subspace_mse}
with $C_2=C(P)\lambda_r/(dr)$.
\end{proposition}

\paragraph{Estimator.}
We use an unregularised version of the slicing-free
inverse-regression construction of \citet{mai2025slicing}.
For each exploration observation, set $Z_i=(A_i,\arctan Y_i)$.
Let $\bar X$ and $\widehat\Sigma_X$ be the empirical mean
and covariance, using normalisation $1/n$, and form
\[
\widehat M
=
-\frac{1}{n^2}\sum_{i,j=1}^n
 (X_i-\bar X)(X_j-\bar X)^\top
 \|Z_i-Z_j\|.
\]
If $\widehat\Sigma_X$ is invertible, return the leading
$r$ eigenvectors of
$\widehat\Sigma_X^{-1}\widehat M\widehat\Sigma_X^{-1}$
as the rows of $\widehat L_{\rm raw}$.
Otherwise, return a fixed $r$-dimensional subspace.
Use fixed rules for resolving eigenvalue ties.

\begin{proof}
The transformation $(A,Y)\mapsto(A,\arctan Y)$ is invertible
on its image, so it preserves the conditional mean
$\E[X\mid A,Y]$.
Let $\mu=\E[X]$, $\Sigma_X=\Cov(X)$, and
\[
M=-\E\!\left[
 (X-\mu)(X'-\mu)^\top\|Z-Z'\|
\right],
\]
where the primed variables are an independent copy.
Proposition~2 of \citet{mai2025slicing} shows that the
columns of $M$ span the inverse-regression mean directions.
Under Assumption~\ref{ass:linearity}, these directions lie
in the span of the columns of $\Sigma_XL^\top$.
Assumption~\ref{ass:eigengap} ensures that they span all
$r$ directions. Hence
$D=\Sigma_X^{-1}M\Sigma_X^{-1}$
has rank $r$, its nonzero eigenvectors span the row space
of $L$, and its $r$-th eigenvalue $\gamma$ is positive.

Both $X$ and $Z$ are bounded. With population centering,
the sample matrix is an average of bounded pairwise
kernels. In its variance expansion, terms involving
disjoint observation pairs are independent, leaving
$O(n^3)$ contributing terms out of $n^4$.
Replacing $\mu$ by $\bar X$ adds the same order of
mean-square error. Thus
\[
\E\|\widehat M-M\|_{\op}^2
+
\E\|\widehat\Sigma_X-\Sigma_X\|_{\op}^2
\le \frac{C(P)}{n}.
\]
Write $s=\lambda_{\min}(\Sigma_X)>0$.
On the event
$\|\widehat\Sigma_X-\Sigma_X\|_{\op}\le s/2$,
the sample inverse has norm at most $2/s$.
Expanding the covariance-corrected matrix difference and
applying eigenvector perturbation with gap $\gamma$
therefore gives squared projector error of order $1/n$
in expectation on this event.
Its complement has probability $O(1/n)$ by Markov's
inequality and contributes the same order because
squared projector distance is at most one.
This proves the claim.
\end{proof}

The constant $C(P)$ may depend on covariance conditioning
and on $\gamma$, the population gap of this construction.
Such distribution-dependent constants are permitted by
Assumption~\ref{ass:subspace_mse}.
}

Related inverse-regression rates under additional
distributional and sliced-stability conditions are given
by \citet{huang2026structural}.

{Proposition~\ref{prop:concrete_subspace} verifies the
mean-square guarantee directly for the exploration
distribution used here.}

The exploration blocks used below have predetermined sizes.
Applying \eqref{eq:subspace_mse} to a data-dependent sample
pool would require a separate justification.

For an unmodified estimator, the mean-square bound alone need not imply a logarithmic high-probability bound. The final EM-MIB+ algorithm instead runs that estimator on independent blocks and selects a majority-supported projector; Markov's inequality on each block and concentration of the number of good blocks yield the needed high-probability guarantee. Thus that algorithm requires the mean-square oracle, not an additional high-probability assumption.

%% file: coordinatewise_monotone_revised.tex
\section{Coordinate-wise Monotone Multi-Index Bandits}
\label{sec:coordwise_monotone}

We study a contextual bandit in which the dependence on the ambient context is
low-dimensional and the arm-specific reward functions are monotone in a
particular low-dimensional coordinate system.  There are $K$ arms, indexed by
$[K]=\{1,\ldots,K\}$.  At round $t$ the learner observes a context
$X_t\in\R^d$, chooses an arm $a_t\in[K]$, and observes
\begin{equation}
\label{eq:cm_model}
  Y_t=g_{a_t}(LX_t)+\xi_t,
  \qquad
  R_T=\sum_{t=1}^T\left\{\max_{a\in[K]}g_a(LX_t)-g_{a_t}(LX_t)\right\}.
\end{equation}
Here $L\in\R^{r\times d}$, with $r\ll d$, is a common projection matrix and
$g_a:\R^r\to\R$ is the reward function of arm $a$.  In the full problem both
$L$ and the functions $g_a$ are unknown.  We use the standing bounded-feature
and noise assumptions, Assumptions~\ref{ass:features} and~\ref{ass:noise},
throughout.  Thus $\|X_t\|\le C_X$ almost surely, and the noise is conditionally
centred and sub-Gaussian.  The standing Lipschitz assumption
(Assumption~\ref{ass:lipschitz_main}) will be invoked only when the projection
has to be estimated; the known-projection analysis below does not use
smoothness.

Two geometric objects will appear repeatedly.  The projected context is
$Z=LX\in\R^r$.  Its \emph{scaling box} is the smallest axis-aligned rectangle
containing the support of $Z$; the associated map $S$ rescales that rectangle
coordinate by coordinate onto $[0,1]^r$.  Thus binning always takes place in a
fixed unit cube, even when the original projected coordinates have different
ranges.

\paragraph{Roadmap.}
We first fix the correct monotone coordinate system and prove the structural
oscillation bound that drives the analysis.  We then study the easier benchmark
in which the canonical projection $L$ is known: a simple successive-elimination
procedure is run independently in each grid cell and achieves
$\tildeO(T^{(r+1)/(r+2)})$ regret.  We next return to the full problem,
estimate the row space of $L$, convert the arbitrary estimated basis into the
same canonical coordinates, estimate the scaling box, and run the same
cell-wise algorithm.  The additional price of learning the chart is of smaller
order in $T$ (and of the same $T^{2/3}$ order when $r=1$), so the horizon
exponent is unchanged.  Finally, we give a matching lower bound for the
known-chart benchmark.  That lower bound isolates the intrinsic decision
hardness; a formal minimax statement for a more restricted unknown-chart class
also requires the lower-bound instances to satisfy the particular subspace
estimation assumptions imposed on that class.

Throughout this section, $\tildeO_{\mathrm{par}}(\cdot)$ suppresses
polylogarithmic factors and multiplicative constants depending only on fixed
problem or oracle parameters.  When a dependence such as the number of arms
$K$ is displayed explicitly, it is not absorbed into this notation.

\subsection{Model and coordinate system}

For $\ba,\bb\in\R^r$, write $\ba\preceq\bb$ when $a_j\le b_j$ for every
$j$.  We use $\bzero=(0,\dots,0)$ and $\bone=(1,\dots,1)$.

\begin{definition}[Coordinate-wise monotonicity]
\label{def:cm_link}
A function $g$ is coordinate-wise monotone if $g(z)\le g(z')$ whenever
$z\preceq z'$.  We write $\FCM(G_{\max})$ for the measurable functions on
$[0,1]^r$ that are coordinate-wise nondecreasing and take values in
$[0,G_{\max}]$.  When the range bound is understood, we write $\FCM$.
\end{definition}

The phrase ``the projection $L$'' needs some care because a subspace has many
matrix representations.  Let $L_{\rm raw}$ be any orthonormal row basis of the
unknown $r$-dimensional index space.  After a fixed, known permutation of the
ambient coordinates, write $L_{\rm raw}=[\,V\mid U\,]$ with
$V\in\R^{r\times r}$ invertible.  Multiplying by $V^{-1}$ removes the arbitrary
basis choice and gives the canonical representative
$L=V^{-1}L_{\rm raw}=[\,I_r\mid W\,]$, where $W=V^{-1}U$.  The reward functions
$g_a$ in \eqref{eq:cm_model} are always understood in these canonical
coordinates.

This normalization is necessary because coordinate-wise monotonicity is not a
property of a row space alone.  For example, $g(z_1,z_2)=z_1+z_2$ is
nondecreasing in both coordinates, whereas the same surface written after the
reflection $(z_1,z_2)\mapsto(-z_1,z_2)$ becomes $-z_1+z_2$, which is decreasing
in the first coordinate.  Hence a subspace estimator that is accurate only up
to rotation is not yet enough for a monotone model.

\begin{assumption}[Identifiable monotone chart]
\label{ass:monotone_chart}
After a known permutation of the ambient coordinates, the common index space
has an orthonormal row representative $[\,V\mid U\,]$ with $V$ invertible and
$\|V^{-1}\|_{\op}\le\kappa_0$.  With $W=V^{-1}U$, the canonical chart is
$L=[\,I_r\mid W\,]$.

There exist $\rho^*>0$ and an axis-aligned rectangle $\mathcal R\subset\R^r$
that contains the supports of $[\,I_r\mid W'\,]X$ for every
$\|W'-W\|_F\le\rho^*$.  On $\mathcal R$, every $g_a$ takes values in
$[0,G_{\max}]$ and is coordinate-wise nondecreasing.
\end{assumption}

{
\paragraph{An example with known anchors.}
Suppose $x_1,x_2$ measure dedicated CPU and memory
capacities, and an additional resource $s$ contributes
unknown amounts of both. Effective capacities are
$z_1=x_1+w_1s$ and $z_2=x_2+w_2s$.
The dedicated capacities are known anchors, while
$w_1,w_2$ must be learned.
For a job with random CPU and memory requirements,
the probability of meeting both requirements is their
joint distribution function evaluated at $(z_1,z_2)$,
which is entirely monotone.
}

The neighborhood in this assumption is needed only when $L$ is estimated: it
ensures that the same reward function can be evaluated at both the true and a
nearby estimated projection.  The condition itself is a shape constraint, not a
smoothness condition; discontinuities are allowed.

The standing density Assumption~\ref{ass:density_main} controls the true
projected design.  For the unknown-chart argument we also need this control to
be stable under the nearby canonical charts that the learner may produce.

\begin{assumption}[Design stability near the canonical chart]
\label{ass:density_chart}
For every $L'=[\,I_r\mid W'\,]$ with $\|W'-W\|_F\le\rho^*$, the smallest
axis-aligned rectangle containing the support of $L'X$ has positive side
lengths.  After this rectangle is mapped coordinate-wise and increasingly to
$[0,1]^r$, the resulting density is bounded above by a common constant
$M_0'<\infty$.
\end{assumption}

Only the upper density bound is used in the regret proofs; no positive lower density bound is imposed.

\subsection{Oscillation and decision error}
\label{subsec:cm_estimation}

Let $m\ge1$, set the cell width $h=1/m$, and partition $[0,1]^r$
into $M=m^r$ axis-aligned cells $C_{\mathbf k}$, indexed by
$\mathbf k\in\{0,\ldots,m-1\}^r$.  The last interval in each coordinate is
closed at its right endpoint, so every point of the cube belongs to exactly one
cell.  For a bounded function $g$, define its oscillation on a cell by
$\mathrm{osc}_{\mathbf k}(g)=\sup_{z\in C_{\mathbf k}}g(z)-\inf_{z\in C_{\mathbf k}}g(z)$.

The next lemma is the structural reason monotonicity is useful.  It does
\emph{not} say that every cell has small variation; a discontinuous monotone
function can jump by $G_{\max}$ inside one cell.  It says that such large jumps
cannot occur independently in many cells: the \emph{sum} of all cell
oscillations is controlled.

\begin{lemma}[Summability of oscillations]
\label{lem:cm_osc}
For every $g\in\FCM(G_{\max})$,
\begin{equation}
\label{eq:cm_osc}
  \sum_{\mathbf k}\mathrm{osc}_{\mathbf k}(g)
  \le rG_{\max}m^{r-1}=rG_{\max}h^{-(r-1)}.
\end{equation}
\end{lemma}

\begin{proof}
Let $z^-_{\mathbf k}=h\mathbf k$ and
$z^+_{\mathbf k}=z^-_{\mathbf k}+h\bone$.  Monotonicity gives
$\mathrm{osc}_{\mathbf k}(g)\le g(z^+_{\mathbf k})-g(z^-_{\mathbf k})$.
Move from $z^-_{\mathbf k}$ to $z^+_{\mathbf k}$ one coordinate at a time.
The resulting $r$ increments telescope.  For a fixed coordinate $j$ and fixed
values of the other $r-1$ cell indices, summing over the $m$ cells along that
coordinate telescopes to at most $G_{\max}$.  There are $m^{r-1}$ choices of
the remaining indices.  Summing over $j=1,\ldots,r$ yields
\eqref{eq:cm_osc}.
\end{proof}

Under a density bounded above by $M_0'$, the lemma implies an expected
within-cell variation of order $M_0'rG_{\max}h$.  This is the approximation
term that will later be balanced against the statistical cost of learning a
separate bandit problem in each cell.

\subsection{Relation to isotonic estimation and subspace recovery}
\label{subsec:cm_related}

Our use of monotonicity is different from classical multivariate isotonic
regression.  Han et al.~\cite{han2019isotonic} study least-squares estimation of
the entire coordinate-wise monotone regression surface.  In the random-design
setting, their upper and lower bounds give the familiar dimension-dependent
isotonic risk, of order $n^{-1/r}$ for $r\ge2$ up to logarithmic factors under
bounded signals and a design density bounded above and away from zero.  We do
not estimate the functions $g_a$ globally.  Instead, we estimate only one mean
per arm and grid cell and use monotonicity through
Lemma~\ref{lem:cm_osc} to control the aggregate discretisation error.  This is
why the bandit analysis needs no isotonic least-squares optimisation and, for
the known-chart result, no lower density bound.

A closer comparison for the unknown projection is the high-dimensional
Gaussian-process bandit method of \cite{djolonga13high}.  Their SI-BO procedure first approximates a
matrix of gradients by finite differences, recovers that low-rank matrix with
a matrix Dantzig selector, and then takes its leading singular vectors to
estimate the active subspace before running GP-UCB.  The recovered matrix is a
basis for the correct subspace only up to rotation, which is sufficient there
because the model and isotropic kernel are rotation-invariant.  Their
subspace-identification argument uses substantially stronger smoothness,
including second-order differentiability, Lipschitz-continuous second
derivatives and a nondegeneracy condition on the Hessian.  Our monotone model
cannot ignore the rotation because monotonicity is coordinate dependent; this
is the reason for the canonical lock $[\,I_r\mid W\,]$.  Conversely, our
subspace step is supplied by an SIR-type oracle and therefore relies on
inverse-regression identifiability rather than finite-difference smoothness.
Thus neither set of assumptions uniformly dominates the other.  The advantage
of the present route is that the decision problem with known $L$ requires no
smoothness at all, while the unknown-chart extension uses only the standing
Lipschitz condition to translate projection error into reward error.

\subsection{Binned elimination with a known chart}
\label{subsec:cm_known}

We first isolate the decision problem from the difficulty of estimating the
projection.  In this subsection the canonical chart $L=[\,I_r\mid W\,]$ and the
scaling box of $Z=LX$ are known.  Let $S$ be the increasing coordinate-wise
affine map from that box to $[0,1]^r$, and write $\widetilde Z=S(Z)$.  The
context therefore determines a grid cell, and after the cell is identified the
algorithm ignores the exact position inside that cell.

For each arm $a$ and cell $\mathbf k$, define the true cell mean and its gap by
\begin{equation}
\label{eq:cm_celltarget}
  \mu_a(\mathbf k)=\E[g_a(Z)\mid \widetilde Z\in C_{\mathbf k}],
  \qquad
  \Delta_a(\mathbf k)=\max_{b\in[K]}\mu_b(\mathbf k)-\mu_a(\mathbf k).
\end{equation}
Thus $\mu_a(\mathbf k)$ is the average reward arm $a$ would obtain when the
context falls in cell $\mathbf k$, and $\Delta_a(\mathbf k)$ is the loss from
using arm $a$ instead of the best \emph{cell-average} arm.  These are not the
same as the pointwise rewards $g_a(Z_t)$; the difference between cell averages
and pointwise rewards is the approximation error controlled later by
monotonicity.

When arm $a$ has been played $n_{\mathbf k,a}>0$ times in cell $\mathbf k$,
write $\widehat\mu_a(\mathbf k)$ for the empirical average of those observed
rewards.  We use this notation, rather than $\widehat\mu_{\mathbf k,a}$, so that
the empirical quantity mirrors its target $\mu_a(\mathbf k)$.  Define the
confidence radius $U(n)=(\sigma+G_{\max})\sqrt{2\Lambda/n}$ with
$\Lambda=\log(2KT^{r+2})$.

\begin{algorithm}[ht]
\caption{\texttt{CM-MIB, known chart}}
\label{alg:mib_cm_known}
\begin{algorithmic}[1]
\STATE \textbf{Input:} horizon $T$, arms $K$, dimension $r$, chart $L$, scaling map $S$, and grid size $m$.
\STATE Set $h=1/m$.  For each visited cell $\mathbf k$, initialise
$\mathcal A_{\mathbf k}=[K]$, $n_{\mathbf k,a}=0$, and
$\widehat\mu_a(\mathbf k)=0$.
\FOR{$t=1,\ldots,T$}
\STATE Observe $X_t$, compute $\widetilde Z_t=S(LX_t)$, and locate its cell $\mathbf k(t)$.
\STATE Among the active arms $\mathcal A_{\mathbf k(t)}$, play one with the smallest count $n_{\mathbf k(t),a}$; resolve count ties by a fixed arm order.
\STATE Observe $Y_t$ and update $n_{\mathbf k(t),a_t}$ and $\widehat\mu_{a_t}(\mathbf k(t))$.
\STATE Once every active arm in this cell has been sampled, eliminate every arm $a$ for which
\[
  \widehat\mu_a(\mathbf k(t))+U(n_{\mathbf k(t),a})
  <\max_{b\in\mathcal A_{\mathbf k(t)}}
    \{\widehat\mu_b(\mathbf k(t))-U(n_{\mathbf k(t),b})\}.
\]
\ENDFOR
\end{algorithmic}
\end{algorithm}

The fixed tie-breaking rule is not cosmetic.  Conditional on the past and on
the current cell, the selected arm depends only on the cell statistics, not on
the exact position of the context inside that cell.  Consequently, rewards
collected for arm $a$ in cell $\mathbf k$ are centred at the same target
$\mu_a(\mathbf k)$.

Define the simultaneous confidence event
\[
\mathcal G=\left\{
  |\widehat\mu_a(\mathbf k)-\mu_a(\mathbf k)|\le U(n)
  \text{ whenever arm $a$ in cell $\mathbf k$ has count $n\le T$}
\right\}.
\]
The next lemma says that, on this event, each cell behaves like an ordinary
successive-elimination bandit: a suboptimal arm can survive to count $s$ only
if its cell gap is of order $1/\sqrt{s}$.

\begin{lemma}[Per-cell elimination]
\label{lem:cm_percell}
If $K\ge2$, $T\ge2$ and $m\le T$, then
$\mathbb P(\mathcal G^c)\le1/T$.  On $\mathcal G$, simultaneously for every
cell $\mathbf k$,
\begin{equation}
\label{eq:cm_percell}
  \sum_{t\le T:\,\mathbf k(t)=\mathbf k}\Delta_{a_t}(\mathbf k)
  \le16(\sigma+G_{\max})\sqrt{K n_{\mathbf k}\Lambda},
\end{equation}
where $n_{\mathbf k}$ is the number of visits to cell $\mathbf k$.
\end{lemma}

\begin{proof}
Conditional on the past, the cell, and the selected arm, the reward has
mean $\mu_a(\mathbf k)$. This holds because selection uses only the cell
and its past statistics. The centred reward has a conditional sub-Gaussian
proxy at most $(\sigma+G_{\max})^2$. Apply the exponential
supermartingale bound at the time of the $n$-th observation of a fixed
cell-arm pair. It gives
\[
 \mathbb P\bigl(n\text{ observations are collected and }
 |\widehat\mu_a(\mathbf k)-\mu_a(\mathbf k)|>U(n)\bigr)
 \le 2e^{-\Lambda}.
\]
A union bound over at most $Km^rT$ triples gives the claimed
failure probability. No independence of the adaptively selected sample
counts is required.

Work now on $\mathcal G$.  A cell-optimal arm $a^*$ is never eliminated:
for every active $b$, its lower confidence bound is at most
$\mu_b(\mathbf k)\le\mu_{a^*}(\mathbf k)$, while the upper confidence bound of
$a^*$ is at least $\mu_{a^*}(\mathbf k)$.

After every surviving arm has been sampled once, suppose the algorithm next
selects arm $a$ with current count $s$.  Because the rule selects a least-pulled
active arm, the surviving optimal arm has count $n_{\mathbf k,a^*}\ge s$.
Since $a$ has not been eliminated, its upper confidence bound overlaps the
lower confidence bound of $a^*$.  Combining this overlap with the confidence
event gives
$\Delta_a(\mathbf k)\le2U(s)+2U(n_{\mathbf k,a^*})\le4U(s)$.
Summing these $s^{-1/2}$ bounds over pulls and then over arms yields
\eqref{eq:cm_percell}; the first sample of each arm contributes only the same
order.  This is the standard successive-elimination calculation.
\end{proof}

The lemma itself uses no monotonicity.  Monotonicity enters only when we compare
the cell-average problem to the true contextual regret.

\begin{theorem}[Known-chart regret]
\label{thm:cm_known}
Suppose the chart $L$ and its scaling box are known, and
Assumptions~\ref{ass:monotone_chart} and~\ref{ass:density_chart} hold.  Choose
the grid width by balancing the learning and approximation terms below (for
fixed parameters, $h\asymp T^{-1/(r+2)}$, up to logarithmic and $K$ factors).
Then Algorithm~\ref{alg:mib_cm_known} satisfies
\begin{equation}
\label{eq:cm_known_ub}
  \E[R_T]
  =\tildeO_{\mathrm{par}}\!\left(
      K^{(r+1)/(r+2)}T^{(r+1)/(r+2)}\right).
\end{equation}
The proof does not use the Lipschitz part of
Assumption~\ref{ass:lipschitz_main}; the same conclusion therefore holds for
bounded coordinate-wise monotone rewards without any smoothness assumption.
\end{theorem}

\begin{proof}
Let $\overline{\mathrm{osc}}_{\mathbf k}$ be the largest oscillation, over arms,
of $g_a\circ S^{-1}$ on cell $\mathbf k$, and let
$R^{\mathrm{bin}}=\sum_t\Delta_{a_t}(\mathbf k(t))$ be the regret of the
artificial cell-average bandit problems.

For a context in cell $\mathbf k(t)$, both the pointwise reward $g_a(Z_t)$ and
the cell mean $\mu_a(\mathbf k(t))$ lie between the minimum and maximum of the
same function on that cell.  Hence
$|g_a(Z_t)-\mu_a(\mathbf k(t))|\le\overline{\mathrm{osc}}_{\mathbf k(t)}$.
Applying this once to the pointwise-optimal arm and once to the selected arm
gives the central decomposition
\begin{equation}
\label{eq:cm_known_decomp}
  \E[R_T]\le \E[R^{\mathrm{bin}}]
  +2\E\!\left[\sum_{\mathbf k}n_{\mathbf k}
      \overline{\mathrm{osc}}_{\mathbf k}\right].
\end{equation}
The first term is the price of \emph{learning the best cell-average arm}; the
second is the price of \emph{representing an entire cell by one average}.

Lemma~\ref{lem:cm_percell} and Cauchy--Schwarz give
$\E[R^{\mathrm{bin}}]\lesssim(\sigma+G_{\max})
\sqrt{KT\Lambda}\,h^{-r/2}+G_{\max}$.  For the second term,
Assumption~\ref{ass:density_chart} gives
$\E[n_{\mathbf k}]\le M_0'Th^r$, while
Lemma~\ref{lem:cm_osc} gives
$\sum_{\mathbf k}\overline{\mathrm{osc}}_{\mathbf k}
\le KrG_{\max}h^{-(r-1)}$.  Therefore
\begin{equation}
\label{eq:cm_known_unbalanced}
  \E[R_T]
  \lesssim
  (\sigma+G_{\max})\sqrt{KT\Lambda}\,h^{-r/2}
  +K M_0'rG_{\max}Th+G_{\max}.
\end{equation}
This equation contains the whole tradeoff.  Smaller cells reduce the
approximation error $Th$ but create more independent cell-bandit problems,
which increases the learning term $\sqrt{T}\,h^{-r/2}$.  Balancing the two
terms gives \eqref{eq:cm_known_ub}; the trivial bound $R_T\le G_{\max}T$ handles
short-horizon and boundary choices of the grid.
\end{proof}

If $K=1$ or $G_{\max}=0$, regret is zero.  If every arm mean is constant on the
relevant rectangle, one may take $m=1$ and recover the usual
$\mathcal O((\sigma+G_{\max})\sqrt{KT\log(eKT)})$ finite-armed rate.

\begin{remark}[An estimated scaling box]
\label{rem:cm_estbox}
Knowing the rectangle is a convenience rather than a necessity, and in
particular it is not what makes Theorem~\ref{thm:cm_known} free of a
smoothness hypothesis. Suppose the chart is known but the rectangle is
not. Form $\widehat{\mathcal B}$ from the coordinate-wise minima and
maxima of $n$ independent contexts, and let $\widehat S$ be the
increasing coordinate-wise affine map carrying $\widehat{\mathcal B}$
onto $[0,1]^r$. On a subsequent round with
$LX_t\notin\widehat{\mathcal B}$, play an arbitrary arm and discard the
observation; otherwise proceed as in Algorithm~\ref{alg:mib_cm_known}
with $\widehat S$ in place of $S$.

No clipping occurs, so the binned law acquires no boundary atoms. Since
$\widehat{\mathcal B}$ is contained in the rectangle of the support and
$\widehat S$ is increasing and coordinate-wise affine, the retained
observations still satisfy $g_a\circ\widehat S^{-1}\in\FCM(G_{\max})$,
and by Assumption~\ref{ass:density_chart} the cell probabilities are
still at most $M_0'h^r$. Each projected coordinate has a continuous
marginal law, so exchangeability of the $n$ construction contexts with
a fresh one, together with a union bound over coordinates, gives
\begin{equation}
\label{eq:cm_boxcoverage}
  \E\left[\mathbb P\{LX\notin\widehat{\mathcal B}
     \mid\widehat{\mathcal B}\}\right]
  \le\frac{2r}{n+1}.
\end{equation}
The construction rounds and the discarded rounds each cost at most
$G_{\max}$, so the total additional regret is at most
\begin{equation*}
  G_{\max}n+\frac{2rG_{\max}T}{n+1}.
\end{equation*}
Taking $n=\min\{\lceil\sqrt{2rT}\,\rceil,T\}$ makes this
$\calO(G_{\max}\sqrt{rT})$, which for every $r\ge1$ is of smaller order
in $T$ than \eqref{eq:cm_known_ub}. The conclusion of
Theorem~\ref{thm:cm_known} therefore persists with an estimated box,
still with no smoothness hypothesis. This concerns the scaling box
alone and says nothing about an unknown projection.
\end{remark}

\subsection{An unknown chart}
\label{subsec:cm_unknown}

We now return to the full problem in which $L$ is unknown.  The learner bins
$\widehat L X$ rather than $LX$, so two new geometric errors appear.  First,
the estimated projection moves the point from $LX$ to $\widehat L X$.  Second,
the scaling box is built from finitely many projected samples, so a future
projection may fall outside that box.  From this subsection onward we invoke
the standing Lipschitz Assumption~\ref{ass:lipschitz_main}: it converts these
geometric displacements into reward errors.  This is the only reason
smoothness is needed in the unknown-chart analysis.

For an estimated box
$\widehat{\mathcal B}=\prod_{j=1}^r[\widehat m_j,\widehat M_j]$, let
$\Pi_{\widehat{\mathcal B}}(z)$ denote coordinate-wise clipping, i.e. replacing
each $z_j$ by its nearest point in
$[\widehat m_j,\widehat M_j]$.  Let $\widehat S$ be the increasing affine map
from $\widehat{\mathcal B}$ to $[0,1]^r$.  Thus the binned context used after
burn-in is
$\widetilde Z_t=\widehat S(\Pi_{\widehat{\mathcal B}}(\widehat L X_t))$.

\paragraph{Two-phase construction.}
Use a burn-in of $T_0$ rounds.  One half estimates the row space of $L$; the
other half, after the chart estimate is frozen, estimates its scaling box.
Future rounds then run exactly the same cell-wise successive elimination as in
Algorithm~\ref{alg:mib_cm_known}.  Splitting the burn-in keeps the box sample
independent of the chart estimator, and future contexts are independent of
both frozen objects.

\begin{algorithm}[ht]
\caption{\texttt{CM-MIB, estimated chart}}
\label{alg:mib_cm}
\begin{algorithmic}[1]
\STATE \textbf{Input:} horizon $T$, arms $K$, dimensions $d,r$, burn-in $T_0$, and grid size $m$.  Use the same $\Lambda$ and confidence radius $U(n)$ as in Algorithm~\ref{alg:mib_cm_known}.
\STATE Pull arms independently and uniformly for the first
$\lceil T_0/2\rceil$ rounds. Use the remaining burn-in rounds to
collect an independent box sample. If $T_0=T$, stop.

\STATE From the first $n=\lceil T_0/2\rceil$ rounds, compute an orthonormal-row subspace estimate $\widehat L_{\rm raw}$ satisfying the oracle bound \eqref{eq:cm_sir_input}.  Let $\widehat V_{\rm raw}$ be its leading $r\times r$ block.
\STATE If $\sigma_{\min}(\widehat V_{\rm raw})<1/(2\kappa_0)$, play a fixed arm thereafter.  Otherwise freeze the canonical estimate
$\widehat L=\widehat V_{\rm raw}^{-1}\widehat L_{\rm raw}=[\,I_r\mid\widehat W\,]$.
\STATE From the remaining $n_{\rm box}=\lfloor T_0/2\rfloor$ exploration contexts, form $\widehat{\mathcal B}$ from the coordinate-wise minima and maxima of $\widehat L X_t$.  If any side length is zero, play a fixed arm thereafter; otherwise freeze $\widehat S$.
\STATE Initialise the same cell statistics and active sets as in Algorithm~\ref{alg:mib_cm_known}.
\FOR{$t=T_0+1,\ldots,T$}
\STATE Observe $X_t$, compute $\widetilde Z_t=\widehat S(\Pi_{\widehat{\mathcal B}}(\widehat L X_t))$, locate its cell, and perform the same least-pulled selection, update and elimination steps as in Algorithm~\ref{alg:mib_cm_known}.
\ENDFOR
\end{algorithmic}
\end{algorithm}

\subsubsection{From subspace error to canonical-chart error}
\label{subsec:cm_subspace}

The subspace estimator returns a row space, not the particular basis in which
monotonicity is valid.  The canonical lock removes this arbitrary basis choice.
If the raw estimate were replaced by $Q\widehat L_{\rm raw}$ for an orthogonal
$Q$, then its leading block would become $Q\widehat V_{\rm raw}$ and
$(Q\widehat V_{\rm raw})^{-1}Q\widehat L_{\rm raw}
=\widehat V_{\rm raw}^{-1}\widehat L_{\rm raw}$.  Hence the canonical estimate
is basis invariant.

Let $P_L$ and $P_{\widehat L}$ denote the orthogonal projectors onto the true
and estimated row spaces, and define the subspace error
$\delta=\|P_{\widehat L}-P_L\|_{\op}$.

\begin{lemma}[Perturbation of the canonical chart]
\label{lem:cm_perturbation}
Suppose $[\,V\mid U\,]$ and $\widehat L_{\rm raw}$ have orthonormal rows,
$\|V^{-1}\|_{\op}\le\kappa_0$, and $\delta\le1/(2\kappa_0)$.  Then
$\widehat V_{\rm raw}$ is invertible,
$\|\widehat V_{\rm raw}^{-1}\|_{\op}\le2\kappa_0$, and
\begin{equation}
\label{eq:epsilonW_cm}
  \epsilon_W:=\|\widehat W-W\|_F
  \le2\kappa_0^2\sqrt r\,\delta.
\end{equation}
\end{lemma}

\begin{proof}
For $v\in\R^r$, embed $v$ as $(v,0)\in\R^d$.  Orthonormality gives
$\|\widehat V_{\rm raw}v\|=\|P_{\widehat L}(v,0)\|
\ge(\kappa_0^{-1}-\delta)\|v\|$, proving the inverse bound.

The columns of $\binom{-W}{I_{d-r}}$ are orthogonal to the true row space, and
one obtains the identity
\[
  \widehat W-W
  =\widehat V_{\rm raw}^{-1}\widehat L_{\rm raw}(I_d-P_L)
    \binom{-W}{I_{d-r}}.
\]
Moreover $\|\binom{-W}{I_{d-r}}\|_{\op}\le\kappa_0$, while
$\widehat L_{\rm raw}(I_d-P_L)
=\widehat L_{\rm raw}(P_{\widehat L}-P_L)$ has Frobenius norm at most
$\sqrt r\,\delta$.  Combining these three bounds proves
\eqref{eq:epsilonW_cm}.  If $d=r$, both canonical representatives equal $I_r$.
\end{proof}

We invoke Assumption~\ref{ass:subspace_mse}.
For a subspace block of deterministic size $n\ge n_{\min}$,
write
$\delta:=\|P_{\widehat L_{\rm raw}}-P_L\|_{\op}$.
Then
\begin{equation}
\label{eq:cm_sir_input}
  \E[\delta^2]\le\frac{C_2dr}{n\lambda_r}.
\end{equation}
{
For the estimator of
Proposition~\ref{prop:concrete_subspace}, this guarantee
follows from the bounded-feature, linearity, and
identifiability conditions.
}
Lemma~\ref{lem:cm_perturbation} converts it into a bound
on the canonical-chart error on the good-chart event.
Thus the row-space error is root-$n$ in mean square.  The constants and the
validity of this oracle inequality depend on the chosen inverse-regression
construction and exploration distribution; monotonicity alone does not imply
it.

\paragraph{Compatibility with the lower-bound family.}
The lower-bound construction in Section~\ref{subsec:cm_lower} can be modified,
when $K\ge r+2$, so that the inverse-regression matrix has a fixed positive
eigengap.  Replace $r$ duplicate arms by
$g_{2+i}(z)=c\langle\bone-\tfrac12e_i,z\rangle$, $i=1,\ldots,r$, and keep any
remaining arms as duplicates.  These added arms are bounded above by the
baseline used in the lower-bound construction, so they do not change its
binary testing argument.  Under uniform exploration over arms, if a vector
$v$ had zero variance against $\E[Z\mid Y,A]$, then for every added arm
$0=\operatorname{Cov}(v^\top Z,Y\mid A=2+i)
=(c/12)v^\top(\bone-\tfrac12e_i)$.  The $r$ displayed directions are linearly
independent, forcing $v=0$.  Thus the eigengap component of an SIR assumption
can be made compatible with the lower-bound family.  Other hypotheses of a
particular SIR theorem still require separate verification, so this observation
does not by itself establish a matching minimax lower bound for every
SIR-restricted class.

Define the good-chart event
\begin{equation}
\label{eq:cm_goodevent}
  \mathcal L=\{\delta\le\tau\},
  \qquad
  \tau=\min\left\{\frac1{2\kappa_0},
  \frac{\rho^*}{2\kappa_0^2\sqrt r}\right\}.
\end{equation}
The first threshold guarantees that the canonical lock is stable; the second
keeps $\widehat W$ inside the neighbourhood where the monotonicity and density
assumptions are valid.  Lemma~\ref{lem:cm_perturbation} and
\eqref{eq:cm_sir_input} imply
$\E[\epsilon_W\mathbf1_{\mathcal L}]
\lesssim_{\mathrm{par}}n^{-1/2}$ and
$\mathbb P(\mathcal L^c)\lesssim_{\mathrm{par}}n^{-1}$.

\subsubsection{What the estimated chart does to rewards}
\label{subsec:cm_misspec}

Write $Z=LX$ and $\widehat Z=\widehat L X$.  On $\mathcal L$,
$\|Z-\widehat Z\|\le C_X\epsilon_W$.  By the standing Lipschitz assumption,
for every arm $a$,
\begin{equation}
\label{eq:cm_misspec_decomp}
  |g_a(LX)-g_a(\widehat L X)|\le L_g C_X\epsilon_W.
\end{equation}
This is the first genuinely new error relative to the known-chart proof: even a
perfect cell-wise bandit algorithm would be evaluating the reward function at a
slightly displaced point.

\begin{lemma}[Fibre averaging]
\label{lem:cm_fibre}
Fix a realised chart on $\mathcal L$.  For any arm $a$ whose observation noise
is conditionally centred,
\begin{equation}
\label{eq:cm_fibre}
  \left|\E[Y\mid \widehat L X=\widehat z,A=a]-g_a(\widehat z)\right|
  \le L_g C_X\epsilon_W
\end{equation}
for almost every $\widehat z$.
\end{lemma}

\begin{proof}
Every context on the fibre $\widehat Lx=\widehat z$ satisfies
$\|Lx-\widehat z\|
=\|(\widehat W-W)x_{\rm rest}\|\le C_X\epsilon_W$.
Apply Assumption~\ref{ass:lipschitz_main} pointwise and then average conditional
on $\widehat L X=\widehat z$ and $A=a$.
\end{proof}

The conditional mean above need not itself be monotone as a function of
$\widehat z$.  This causes no problem: Lemma~\ref{lem:cm_percell} needs only a
well-defined cell-conditional mean, not monotonicity of that conditional mean.
Monotonicity is used later only to control the oscillations of the original
functions $g_a$ in canonical coordinates.

Conditional on the frozen chart and box, define $\mu_a(\mathbf k)$ and
$\Delta_a(\mathbf k)$ exactly as in \eqref{eq:cm_celltarget}, but with the
clipped-and-scaled $\widetilde Z$ defined above.  The empirical mean
$\widehat\mu_a(\mathbf k)$ is again centred at this cell target.

\subsubsection{Cost of estimating the scaling box}

A fresh projected context can lie outside the sample box.  Let
$\varrho=\|\widehat Z-\Pi_{\widehat{\mathcal B}}(\widehat Z)\|$ be its distance
to the clipped point.  The next lemma shows that both the probability and the
average size of such an overshoot are of order $1/n_{\rm box}$.

\begin{lemma}[Cost of the frozen box]
\label{lem:cm_overshoot}
On $\mathcal L$, for an independent fresh context,
\begin{equation}
\label{eq:cm_overshoot}
  \mathbb P(\widehat Z\notin\widehat{\mathcal B}\mid\widehat L)
  \le\frac{2r}{n_{\rm box}+1},
  \qquad
  \E[\varrho\mid\widehat L]
  \le\frac{8r\kappa_0 C_X}{n_{\rm box}+1}.
\end{equation}
For a fixed realised box, each interior grid cell has probability at most
$M_0'h^r$, and
$|g_a(\widehat Z)-g_a(\Pi_{\widehat{\mathcal B}}\widehat Z)|
\le L_g\varrho$.
\end{lemma}
The probability and overshoot bounds above average over the random box-building
sample as well as the fresh context; they are not asserted uniformly after
conditioning on a particular realised box.  The interior-cell mass bound is
the statement that is used conditionally on a fixed box.
\begin{proof}
For each coordinate, among the $n_{\rm box}$ box-building samples and one fresh
sample, exchangeability gives probability $1/(n_{\rm box}+1)$ that the fresh
sample is the largest and the same probability that it is the smallest.  A
union bound over $r$ coordinates gives the first statement.  On $\mathcal L$,
$\|\widehat L\|_{\op}\le2\kappa_0$, so each support width is at most
$4\kappa_0 C_X$; multiplying this width by the probability of exceeding a
sample extreme gives the overshoot bound.  The cell-mass bound follows from
Assumption~\ref{ass:density_chart}, and the reward-displacement bound follows
from Assumption~\ref{ass:lipschitz_main}.
\end{proof}

\begin{lemma}[Retaining observations in the frozen box]
\label{lem:box_retention}
Fix a chart on the good event $\mathcal L$, and construct its sample box
from $s\ge2$ independent contexts. Write $p_{\mathcal B}$ for the
conditional probability that a fresh projected context belongs to this box.
For every $u\in(0,1)$,
\[
 \mathbb P(1-p_{\mathcal B}>u\mid\widehat L)
 \le 2r\exp\left(-\frac{su}{2r}\right).
\]
On $p_{\mathcal B}\ge1/2$, the law of the rescaled projection conditional
on retention has a density bounded above by $2M_0'$.
The retained observations form an i.i.d. sequence whenever the original
observations under the fixed sampling kernel are i.i.d.
\end{lemma}
\begin{proof}
For each coordinate, the population probability below the sample minimum
exceeds $v$ with probability at most $(1-v)^s\le e^{-sv}$.
The same holds above the sample maximum. Continuity of the marginal laws
follows from the design-density assumption. The probability outside the
box is at most the sum of these $2r$ tail probabilities. Set
$v=u/(2r)$ and take a union bound.

Let $\mathcal B_*$ be the true support rectangle for the fixed chart.
The density bound after rescaling $\mathcal B_*$ implies that the
unscaled density is at most $M_0'/\operatorname{vol}(\mathcal B_*)$.
The sample box is contained in $\mathcal B_*$. Its affine rescaling
therefore produces an unnormalised density at most $M_0'$.
Conditioning on retention divides this density by $p_{\mathcal B}$.
Finally, retention depends only on each fresh context and the frozen box.
Independent thinning gives the last assertion.
\end{proof}

\subsubsection{Regret upper bound}
\label{subsec:cm_regret}

The proof is best read as the known-chart decomposition plus three new costs:
burn-in, projection error, and box/clipping error.  Conditional on the frozen
chart and box, the per-cell learning term is still governed by
Lemma~\ref{lem:cm_percell}.

\begin{theorem}[Regret with an estimated chart]
\label{thm:cm_regret_bound}
Suppose Assumptions~\ref{ass:features}, 
\ref{ass:lipschitz_main}, \ref{ass:noise},\ref{ass:subspace_mse}, \ref{ass:monotone_chart} and
\ref{ass:density_chart} hold. Choose the same grid order as in the known-chart
case and take $T_0\asymp T^{2/3}$ up to fixed problem/oracle factors.
Assume $T$ is sufficiently large that $T_0\le T$ and the subspace block
contains at least $n_{\min}$ observations.
Then Algorithm~\ref{alg:mib_cm} satisfies
\begin{equation}
\label{eq:cm_ub}
 \mathbb E[R_T]
 \le \widetilde O_{\mathrm{par}}\!\left(
 K^{(r+1)/(r+2)}T^{(r+1)/(r+2)}+T^{2/3}\right).
\end{equation}
For fixed $K$, the horizon exponent is $(r+1)/(r+2)$.
When $r=1$, both contributions have exponent $2/3$.
The constants include those of the stated subspace oracle.
\end{theorem}

\begin{proof}
Assume first $4\le T_0<T$ and work on the good-chart event $\mathcal L$ from
\eqref{eq:cm_goodevent}.  Let $R^{\rm bin}$ be the sum of the cell gaps after
burn-in and let $\overline{\mathrm{osc}}_{\mathbf k}$ be the largest arm
oscillation in cell $\mathbf k$.

For a context in cell $\mathbf k$, the difference between the true pointwise
reward and its cell mean now has three sources: variation inside the cell,
displacement from $L$ to $\widehat L$, and clipping at the estimated box.  The
previous lemmas give, up to the corresponding conditional average for the cell,
\[
 |g_a(Z_t)-\mu_a(\mathbf k)|
 \le \overline{\mathrm{osc}}_{\mathbf k}
     +2L_g C_X\epsilon_W
     +L_g\{\varrho_t+\E[\varrho\mid\widetilde Z\in C_{\mathbf k},
          \widehat L,\widehat{\mathcal B}]\}.
\]
Applying this once to the pointwise-optimal arm and once to the selected arm,
then summing and averaging, yields the conceptual decomposition
\begin{equation}
\label{eq:cm_regret_decomp}
\begin{split}
\E[R_T]\lesssim{}&
\underbrace{G_{\max}T_0}_{\text{burn-in}}
+\underbrace{\E[R^{\rm bin}\mathbf1_{\mathcal L}]}_{\text{cell learning}}
+\underbrace{\E\!\left[\mathbf1_{\mathcal L}
  \sum_{\mathbf k}n_{\mathbf k}\overline{\mathrm{osc}}_{\mathbf k}\right]}_{\text{cell approximation}}\\
&+\underbrace{L_g C_XT\E[\epsilon_W\mathbf1_{\mathcal L}]}_{\text{chart displacement}}
+\underbrace{L_gT\E[\varrho\mathbf1_{\mathcal L}]}_{\text{box/clipping}}
+\underbrace{G_{\max}T\mathbb P(\mathcal L^c)}_{\text{bad-chart event}}.
\end{split}
\end{equation}
The displayed constants are immaterial for the rate; the exact preceding
lemmas provide fixed numerical factors if desired.

The first two post-burn-in terms are the known-chart terms.  Lemma
\ref{lem:cm_percell} gives
$\E[R^{\rm bin}\mathbf1_{\mathcal L}]
\lesssim_{\mathrm{par}}\sqrt{KT\log T}\,h^{-r/2}$.
For contexts inside the frozen box, Lemma~\ref{lem:cm_osc} and the density bound
give an approximation cost
$\lesssim_{\mathrm{par}}KT h$.  Exterior visits occur with probability
$\calO_{\mathrm{par}}(1/T_0)$ and contribute another
$\calO_{\mathrm{par}}(T/T_0)$ term.

The first half of burn-in has $n\asymp T_0$ samples, so
Lemma~\ref{lem:cm_perturbation} and the SIR oracle give
$\E[\epsilon_W\mathbf1_{\mathcal L}]
=\calO_{\mathrm{par}}(T_0^{-1/2})$ and
$\mathbb P(\mathcal L^c)=\calO_{\mathrm{par}}(T_0^{-1})$.
Lemma~\ref{lem:cm_overshoot} likewise gives
$\E[\varrho\mathbf1_{\mathcal L}]=\calO_{\mathrm{par}}(T_0^{-1})$.
Consequently
\begin{equation}
\label{eq:cm_ub_unbalanced}
  \E[R_T]
  \lesssim_{\mathrm{par}}
  T_0+\sqrt{KT\log T}\,h^{-r/2}+KT h
  +T T_0^{-1/2}+T/T_0+1.
\end{equation}
This is the unknown-chart analogue of \eqref{eq:cm_known_unbalanced}.  The
terms involving $h$ are unchanged, so the same balancing gives the
$T^{(r+1)/(r+2)}$ contribution.  Balancing the burn-in cost $T_0$ with the
chart-displacement cost $T/\sqrt{T_0}$ gives $T_0\asymp T^{2/3}$ and a
$T^{2/3}$ contribution; the remaining $T/T_0$ terms are then only
$T^{1/3}$.  This proves \eqref{eq:cm_ub}.  The trivial bound
$R_T\le G_{\max}T$ covers short horizons and the fallback cases.
\end{proof}

The role of Lipschitz continuity should be kept separate from the role of
monotonicity.  Monotonicity controls the aggregate within-cell oscillation and
is what makes the known-chart approximation term small without any smoothness.
Lipschitz continuity is used here only when the same reward function is
evaluated at two different points: $LX$ versus $\widehat LX$, and
$\widehat Z$ versus its clipped version.  The second use can be avoided by
discarding out-of-box rounds; the first is intrinsic to this particular
unknown-chart argument.  We do not claim that Lipschitz continuity is necessary
for every possible unknown-chart method.

\subsection{A matching lower bound with a known chart}

\label{subsec:cm_lower}

We now consider $d=r$, $L=I_r$ known to the learner and
$X_t$ uniform on $[0,1]^r$. The noise is independent Gaussian with
variance $\sigma^2>0$. The construction below already uses Lipschitz
monotone functions. It therefore gives a lower bound for the larger
bounded monotone class as well.

Use the grid defined in Section~\ref{subsec:cm_estimation}. Let
$\delta=1/(4r)$ and define, for $u\in\R$,
\begin{equation*}
  \chi(u)=\max\{0,\min\{1,u/\delta,(1-u)/\delta\}\},
  \qquad
  \varphi(u)=\prod_{j=1}^r\chi(u_j).
\end{equation*}
The function $\chi$ vanishes outside $[0,1]$ and equals one on
$[\delta,1-\delta]$. Set
$\psi_{\mathbf k}(z)=\varphi((z-h\mathbf k)/h)$ and let
$B_{\mathbf k}=\{z\in C_{\mathbf k}:\psi_{\mathbf k}(z)=1\}$.
The bumps vanish on cell boundaries. Almost everywhere,
\begin{equation}
\label{eq:cm_bumpfacts}
  |\partial_j\psi_{\mathbf k}|\le4r/h,
  \qquad
  |B_{\mathbf k}|=
       \left(1-\frac1{2r}\right)^rh^r\ge\frac12h^r.
\end{equation}
The last inequality follows from Bernoulli's inequality.

Let $c=G_{\max}/(2r)$ and $u(z)=c\sum_{j=1}^r z_j$.
For $\omega\in\{-1,+1\}^M$, define
\begin{equation}
\label{eq:cm_hyp}
\begin{aligned}
  g_1^\omega
    &=u+\epsilon\sum_{\mathbf k}
                  \frac{1-\omega_{\mathbf k}}2\psi_{\mathbf k},\\
  g_2^\omega
    &=u+\epsilon\sum_{\mathbf k}
                  \frac{1+\omega_{\mathbf k}}2\psi_{\mathbf k}.
\end{aligned}
\end{equation}
Arms $3,\dots,K$ duplicate arm $1$.
On $B_{\mathbf k}$, arm $2$ is optimal if
$\omega_{\mathbf k}=+1$, and the other arms are optimal if
$\omega_{\mathbf k}=-1$. Choosing the wrong group loses exactly
$\epsilon$. The duplicates make this binary comparison immediate.

\begin{lemma}[Feasibility]
\label{lem:cm_feasible}
If
\begin{equation}
\label{eq:cm_epscond}
  0<\epsilon\le\frac{G_{\max}h}{8r^2},
\end{equation}
then every $g_a^\omega$ belongs to $\FCM(G_{\max})$ and has
Lipschitz constant at most $G_{\max}/\sqrt r$.
\end{lemma}

\begin{proof}
At any point, at most one bump is nonzero. Almost everywhere,
\begin{equation*}
  0\le c-\frac{4r\epsilon}{h}
       \le\partial_jg_a^\omega
       \le c+\frac{4r\epsilon}{h}
       \le2c.
\end{equation*}
Along each coordinate line the function is continuous and piecewise
linear with nonnegative slope, so it is nondecreasing.
Also, $0\le u\le G_{\max}/2$ and
$\epsilon\le G_{\max}/(8r^2)\le G_{\max}/2$, which proves the range
bound. Finally,
$\norm{\nabla g_a^\omega}\le2c\sqrt r=G_{\max}/\sqrt r$
almost everywhere. Integrating along line segments proves the
Lipschitz bound.
\end{proof}

\begin{theorem}[Known-chart lower bound]
\label{thm:cm_lower_bound}
Fix $r\ge1$, $K\ge2$, $G_{\max}>0$ and $\sigma>0$. Define
\begin{equation}
\label{eq:cm_hstar}
  h^*=\left(\frac{8r^2\sigma}{G_{\max}\sqrt T}\right)^{2/(r+2)},
  \qquad n_0^*=T(h^*)^r.
\end{equation}
Suppose
\begin{equation}
\label{eq:cm_Tthreshold}
  T\ge\max\left\{
       \left(\frac{8r^2\sigma}{G_{\max}}\right)^2,\,
       2^{r(r+2)/2}
       \left(\frac{G_{\max}}{8r^2\sigma}\right)^r\right\}.
\end{equation}
For every policy $\pi$,
\begin{equation}
\label{eq:cm_lb}
  \sup_\omega\E_\pi^\omega[R_T]
  \ge\frac1{48}
       \left(\frac{G_{\max}}{8r^2}\right)^{r/(r+2)}
       \sigma^{2/(r+2)}T^{(r+1)/(r+2)},
\end{equation}
where the instances have $d=r$, known $L=I_r$, uniform contexts and
Gaussian noise of variance $\sigma^2$. {Their reward
functions lie in $\FCM(G_{\max})$ and are Lipschitz with constant
$G_{\max}/\sqrt r$. The bound therefore applies verbatim to every class
of reward functions containing them, in particular to $\FCM(G_{\max})$
itself, to the $L_g$-Lipschitz functions with values in $[0,G_{\max}]$
for every $L_g\ge G_{\max}/\sqrt r$, and to the intersection of the
two.}
\end{theorem}

\begin{proof}
Set $m=\lceil1/h^*\rceil$, $h=1/m$ and
$\epsilon=G_{\max}h/(8r^2)$.
The threshold implies $h^*\le1$ and $n_0^*\ge2^r$.
Hence $h^*/2\le h\le h^*$ and, writing $n_0=Th^r$,
\begin{equation}
\label{eq:cm_klbudget}
  n_0\ge1,
  \qquad
  \epsilon^2n_0
  =\frac{G_{\max}^2}{64r^4}Th^{r+2}
  \le\sigma^2.
\end{equation}
Feasibility follows from Lemma~\ref{lem:cm_feasible}.

Let $S_{\mathbf k}(\omega)$ count the rounds in
$B_{\mathbf k}$ on which the policy selects the wrong group of
arms. Since regret is nonnegative outside these plateaus,
\begin{equation}
\label{eq:cm_regdecomp}
  \E_\omega[R_T]
  \ge\epsilon\sum_{\mathbf k}
                    \E_\omega[S_{\mathbf k}(\omega)].
\end{equation}

Fix $\mathbf k$, and let $\omega'$ differ from $\omega$ only at
that cell. Conditional on the complete context sequence
$\mathcal X=(X_1,\dots,X_T)$, the action kernels are the same under
the two instances. Reward means agree outside $C_{\mathbf k}$
and differ in absolute value by at most $\epsilon$ within it,
regardless of the chosen arm. The chain rule for Gaussian
relative entropy gives
\begin{equation}
\label{eq:cm_kl}
  \mathrm{KL}(\mathbb P_\omega^{\mathcal X}
                    \,\|\,\mathbb P_{\omega'}^{\mathcal X})
  \le\frac{\epsilon^2}{2\sigma^2}N_{\mathbf k},
  \qquad
  N_{\mathbf k}=\sum_{t=1}^T\mathbf1\{X_t\in C_{\mathbf k}\}.
\end{equation}
Conditioning here is only on the exogenous contexts, whose law is
common to the two instances.

At each round in $B_{\mathbf k}$, the two error events are
complementary. The Bretagnolle--Huber inequality therefore gives
\begin{equation}
\label{eq:cm_percell_lb}
  \E_\omega[S_{\mathbf k}(\omega)\mid\mathcal X]
  +\E_{\omega'}[S_{\mathbf k}(\omega')\mid\mathcal X]
  \ge\frac{N_{B_{\mathbf k}}}{2}
       \exp\left(-\frac{\epsilon^2N_{\mathbf k}}{2\sigma^2}\right),
\end{equation}
where $N_{B_{\mathbf k}}$ counts visits to the plateau.

Put $\alpha=\epsilon^2/(2\sigma^2)$.
The variables $N_{B_{\mathbf k}}$ and $N_{\mathbf k}$ are
dependent, so we average their product directly. Independence of
the contexts gives the exact identity
\begin{equation*}
  \E[N_{B_{\mathbf k}}e^{-\alpha N_{\mathbf k}}]
  =T|B_{\mathbf k}|e^{-\alpha}
       \E[e^{-\alpha N'}],
  \qquad N'\sim\mathrm{Bin}(T-1,h^r).
\end{equation*}
By Jensen's inequality,
$\E[e^{-\alpha N'}]\ge e^{-\alpha n_0}$.
Also $\alpha n_0\le1/2$, $\alpha\le1/2$, and
$T|B_{\mathbf k}|\ge n_0/2$. Thus
\begin{equation}
\label{eq:cm_percell2}
  \E_\omega[S_{\mathbf k}(\omega)]
  +\E_{\omega'}[S_{\mathbf k}(\omega')]
  \ge\frac{n_0}{4e}.
\end{equation}

Average \eqref{eq:cm_regdecomp} over all sign vectors and pair each
vector with its $\mathbf k$-flip. Since $Mn_0=T$,
\begin{equation*}
  2^{-M}\sum_\omega\E_\omega[R_T]
  \ge\frac{\epsilon Mn_0}{8e}
  =\frac{\epsilon T}{8e}
  \ge\frac{\epsilon T}{24}.
\end{equation*}
Finally, $\epsilon\ge G_{\max}h^*/(16r^2)$, and
\begin{equation*}
  \frac{G_{\max}}{8r^2}h^*T
  =\left(\frac{G_{\max}}{8r^2}\right)^{r/(r+2)}
       \sigma^{2/(r+2)}T^{(r+1)/(r+2)}.
\end{equation*}
This proves \eqref{eq:cm_lb}.
\end{proof}

\begin{remark}[Smaller Lipschitz constants]
\label{rem:cm_smallLg}
Fix $L_g>0$ and put
\begin{equation}
\label{eq:cm_Adef}
  c_{L_g}=\min\left\{\frac{G_{\max}}{2r},\,
                     \frac{L_g}{2\sqrt r}\right\},
  \qquad
  A=\min\left\{\frac{G_{\max}}{8r^2},\,
               \frac{L_g}{8r^{3/2}}\right\}
   =\frac{c_{L_g}}{4r}.
\end{equation}
Running the construction of \eqref{eq:cm_hyp} with $c_{L_g}$ in place
of $c$ and with $\epsilon\le Ah$ in place of \eqref{eq:cm_epscond}
gives $\norm{\nabla g_a^\omega}\le2c_{L_g}\sqrt r\le L_g$ and
$u\le c_{L_g}r\le G_{\max}/2$, so the functions are $L_g$-Lipschitz and
still lie in $\FCM(G_{\max})$. The proof of
Lemma~\ref{lem:cm_feasible} applies unchanged with these constants.
Replacing $G_{\max}/(8r^2)$ by $A$ in \eqref{eq:cm_hstar},
\eqref{eq:cm_Tthreshold} and \eqref{eq:cm_lb} then gives the same
conclusion with lower-bound coefficient proportional to
$A^{r/(r+2)}\sigma^{2/(r+2)}$, for every fixed $L_g>0$.
The case $L_g=0$ is excluded: every arm function is then constant on
the rectangle and the construction degenerates.
\end{remark}

\begin{corollary}[Minimax rate for a known chart]
\label{cor:cm_minimax}
For fixed $r\ge1$, $K\ge2$, $G_{\max}>0$ and $\sigma>0$, consider
uniform contexts on $[0,1]^r$, a known identity chart, independent
Gaussian noise of variance $\sigma^2$, and bounded coordinate-wise
monotone arm functions. The minimax regret satisfies
\begin{equation*}
  \mathfrak R^*(T)=\Omega(T^{(r+1)/(r+2)}),
  \qquad
  \mathfrak R^*(T)=\tildeO(T^{(r+1)/(r+2)}).
\end{equation*}
The same conclusion holds after restricting the class to
those functions that are also $L_g$-Lipschitz, for every fixed
$L_g>0$.
\end{corollary}

\begin{proof}
The upper bound is Theorem~\ref{thm:cm_known} with
$M_0'=1$ and $S$ the identity; restricting the class can only decrease
the minimax value. For the lower bound over $\FCM(G_{\max})$, and over
its intersection with the $L_g$-Lipschitz functions when
$L_g\ge G_{\max}/\sqrt r$, use Theorem~\ref{thm:cm_lower_bound}, whose
functions lie in both classes. For smaller $L_g$, use
Remark~\ref{rem:cm_smallLg}, which supplies the same statement with
$G_{\max}/(8r^2)$ replaced by the constant $A$ of
\eqref{eq:cm_Adef}.
\end{proof}

\begin{remark}[The role of monotonicity]
\label{rem:cm_role}
Theorem~\ref{thm:cm_known} uses only the range bound and the ordering.
Its approximation step is Lemma~\ref{lem:cm_osc}, which bounds a sum of
cell oscillations rather than each oscillation separately. A single cell
may have oscillation $G_{\max}$, and functions in $\FCM(G_{\max})$ need
not be continuous.

Were one instead to assume that each $g_a$ is $L_g$-Lipschitz, the same
elimination argument would apply with an oscillation bound in place of
Lemma~\ref{lem:cm_osc}. That bound must be stated in the binned
coordinates. Writing $\ell_{\max}$ for the largest side length of the
rectangle carried onto $[0,1]^r$ by $S$, the inverse map $S^{-1}$ is
coordinate-wise affine with Lipschitz constant $\ell_{\max}$, so
\begin{equation}
\label{eq:cm_lipschitz_osc}
  \mathrm{osc}_{\mathbf k}(g_a\circ S^{-1})
  \le L_g\ell_{\max}\sqrt r\,h,
\end{equation}
the factor $\ell_{\max}$ being one exactly when $S$ is the identity on
the unit cube. Balancing this against the elimination cost again gives
the exponent $(r+1)/(r+2)$. The two hypotheses are not comparable:
$\FCM(G_{\max})$ contains discontinuous functions, which are Lipschitz
for no constant, and the Lipschitz class contains functions that are
not coordinate-wise monotone. Since the construction of
Theorem~\ref{thm:cm_lower_bound} lies in the intersection, and a lower
bound over a class is inherited by every class containing it, the
exponent is minimax for each of the three classes.

On the intersection the two approximation bounds may be combined. The
bound \eqref{eq:cm_lipschitz_osc} holds cell by cell and uniformly over
arms, so summing it against $\sum_{\mathbf k}\E[n_{\mathbf k}]=T$
carries no factor $K$, whereas Lemma~\ref{lem:cm_osc} is summed over
arms and does. The cell term of \eqref{eq:cm_known_unbalanced}
therefore becomes
\begin{equation*}
  2Th\min\left\{KM_0'rG_{\max},\;
                L_g\ell_{\max}\sqrt r\right\},
\end{equation*}
and monotonicity is the sharper of the two when
$L_g\ell_{\max}>K\sqrt r\,M_0'G_{\max}$, that is, for steep functions
of small range, on a grid with many arms. The comparison thus depends
on $K$ and on the scaling as well as on $r$, $M_0'$ and $G_{\max}$. The
exponent $(r+1)/(r+2)$ is not specific to a shape constraint; what is
specific to monotonicity is that it delivers the exponent with no
smoothness at all.
\end{remark}

\subsection{Optimality and interpretation}
\label{subsec:cm_optimality}

The lower bound uses two informative arm profiles and therefore
does not match the upper bound's dependence on $K$. The present
result matches the horizon exponent for fixed $K$ and $r$.
In the upper bound, the estimate
$\sum_{\mathbf k}\max_a\mathrm{osc}_{\mathbf k}
 \le\sum_a\sum_{\mathbf k}\mathrm{osc}_{\mathbf k}$
can be loose. No sharp minimax dependence on $K$ is claimed.

It is also useful to compare elimination with a fixed exploration
schedule. Consider policies that allocate a deterministic budget
$T_{\exp}$ equally among arms, independently of the contexts, and
then use a decision rule fitted only to that exploration data.
Subsequent rewards are not used to revise the decisions.
In the known-chart class, one arm of constant mean $G_{\max}/4$
and $K-1$ arms of mean zero force at least
$G_{\max}T_{\exp}/8$ exploration regret, when the equal allocation
is exact. Integer allocation changes this only by a bounded
initial cost.

For the exploitation cost, put $A=G_{\max}/(8r^2)$ and use the bump
family with
\begin{equation*}
  h^\flat
  =\min\left\{1,
       \left(\frac{\sigma}
       {A\sqrt{\max\{T_{\exp},1\}}}\right)^{2/(r+2)}\right\},
  \qquad
  h=\frac1{\lceil1/h^\flat\rceil},\qquad \epsilon=Ah.
\end{equation*}
The relative entropy between adjacent exploration experiments is
at most $\epsilon^2T_{\exp}h^r/(2\sigma^2)\le1/2$.
A future context is independent of those experiments.
Applying the same two-point inequality conditional on that future
context and averaging over the plateaus gives exploitation regret
at least an absolute constant times
\begin{equation*}
  (T-T_{\exp})\min\left\{
    A,\,
    A^{r/(r+2)}\sigma^{2/(r+2)}
       \max\{T_{\exp},1\}^{-1/(r+2)}\right\}.
\end{equation*}
For fixed positive parameters and sufficiently large $T$, balancing
this expression against the exploration cost yields
\begin{equation}
\label{eq:cm_twophase}
  \sup\E_\pi[R_T]
  \ge c\,G_{\max}^{(r+1)/(r+3)}
          \sigma^{2/(r+3)}r^{-2r/(r+3)}
          T^{(r+2)/(r+3)}.
\end{equation}
If $T_{\exp}>T/2$, the exploration cost alone is linear.
For smaller budgets the preceding balance applies; its truncated
branch also covers budgets with too little data for a nontrivial
grid. This explains why learning within each cell continues during
the second phase. Elimination stops sampling an arm once it is
inferior in that cell.

The improvement of the exponent $(r+1)/(r+2)$ over the two-phase
guarantee $(r+2)/(r+3)$ is a consequence of adaptive elimination
rather than of the shape constraint. As noted in
Remark~\ref{rem:cm_role}, the exponent itself is attainable under a
Lipschitz hypothesis with no shape constraint; what monotonicity
supplies is the same exponent with no smoothness at all.

For $r=1$, the known-chart minimax exponent is $2/3$.
The model still has arm-specific functions, so the best arm need
not be constant along the index. This differs from
\cite{kang2025single}, where the arms have different feature
vectors but share a common link and a common parameter.
For a common nondecreasing link, maximising the scalar index
selects an optimal arm. Equality of the two sets of maximisers
requires further strictness when the link has flat intervals.

After the initial subspace estimation, the computation per round
is $\calO(rd+K)$, using direct projection and an elimination scan.
Storing statistics only for visited cells uses
$\calO(rd+(K+r)\min\{M,T\})$ memory, including the chart
and the coordinate keys of visited cells.
No shape-constrained optimisation is required.
This computational simplicity should not be confused with
hardness of isotonic regression. Finite-sample isotonic least
squares on a general partial order is a convex quadratic
optimisation problem and admits polynomial-time methods
\cite{han2019isotonic}; ordinary pool-adjacent-violators applies
directly to a total order.

The horizon exponent approaches one as $r$ increases.
Thus the known-chart lower bound already exhibits a curse of
effective dimension. The upper bound separates this decision
cost from the statistical cost of estimating the chart.
Any sharper claim for the full unknown-chart model must also
control the oracle constants and verify that its lower-bound
instances satisfy the same assumptions.

%% file: em_improved.tex
\section{Details of Entirely Monotone Reward Function}\label{app:entirely_monotone}

We drop the arm index throughout this section for readability. We use reward function and link function interchangeably.
\begin{definition}[Corner indicator function]\label{def:corner}
For any $\ba \in [0,1]^r$, the corner indicator above $\ba$ is
\[
\mathbf{1}_{[\ba,\bone]}(\bz) := \prod_{j=1}^r \mathbf{1}[z_j \ge a_j]
=
\begin{cases}
1 & \text{if } \ba \preceq \bz,\\
0 & \text{otherwise.}
\end{cases}
\]
\end{definition}

\begin{definition}[Mixed finite difference]\label{def:mixed_diff}
For a non-empty $S \subseteq \{1,\dots,r\}$, points $\ba,\bb \in [0,1]^r$ with $a_j < b_j$ for all $j \in S$, and a function $f : [0,1]^r \to \R$, define
\[
\Delta_S(f; \ba,\bb) := \sum_{\bu \in \{0,1\}^S} (-1)^{|S| - \sum_{j \in S} u_j} \, f\big(\bz(\bu)\big),
\]
where, 
\[
z(\bu)_j =
\begin{cases}
b_j & \text{if } j \in S \text{ and } u_j = 1,\\
a_j & \text{if } j \in S \text{ and } u_j = 0,\\
a_j = b_j & \text{if } j \notin S.
\end{cases}
\]
\end{definition}

\begin{remark}
For $r=2$ and $S=\{1,2\}$, we have
\[
\Delta_{\{1,2\}}(f;a,b)
= f(b_1,b_2) - f(b_1,a_2) - f(a_1,b_2) + f(a_1,a_2),
\]
the second-order mixed difference over the rectangle $[a,b]$.
\end{remark}

\begin{definition}[Entire monotonicity]\label{def:EM}
A function $f : [0,1]^r \to \R$ is entirely monotone if $
\Delta_S(f;\ba,\bb) \ge 0$ for every non-empty $S \subseteq \{1,\dots,r\}$ and every $\ba,\bb$ with $a_j < b_j$ for all $j \in S$.

The class of all entirely monotone functions on $[0,1]^r$ is denoted $\FEM$.
\end{definition}

The definition \ref{def:EM} of monotonicity above matches the mixed-difference formulation used in \cite{fangetal}.

\paragraph{Coordinates and sampling.}
We use Assumption~\ref{ass:monotone_chart} with entire monotonicity on its
rectangle $\mathcal R$. The variation bound below is imposed on that
rectangle, so it also holds on every subrectangle used for fitting.
We use Assumption~\ref{ass:density_chart} for nearby canonical charts.
Entire monotonicity is preserved by increasing coordinatewise affine maps.
It is not preserved by arbitrary changes of basis.

For the regression-based procedures in this section we assume stationary
stochastic rewards. Under each fixed action kernel, fresh observations
are i.i.d. and the noise satisfies the Assumption \ref{ass:noise}.
This requirement is additional to a conditional moment bound that allows
the noise law to vary arbitrarily over time. All conditional regression
arguments below use fresh data after the chart and box have been frozen.

The following lemma is the structural foundation of the entire estimation route. It shows that $\FEM$ is, in a precise sense, no more complex than the one-dimensional class of non-decreasing functions.

\begin{lemma}[Indicator representation, see\cite{fangetal} Lemma 2.2]\label{lem:intrep}
    Every bounded, right-continuous $f \in \FEM$ with $f(\bzero)=0$ satisfies
\begin{equation}
f(\bz) = \int_{[0,1]^r} \mathbf{1}_{[\ba,\bone]}(\bz)\, d\nu(\ba),
\end{equation}
for a unique non-negative Borel measure $\nu$ on $[0,1]^r$ with total mass $ \nu([0,1]^r) = V^* := f(\bone) - f(\bzero).$
Conversely, every function of this form with $\nu \ge 0$ belongs to $\FEM$.
\end{lemma}

\begin{assumption}[Variation budget]
\label{assum:bounded_variation}
Each link has corner difference at most the known constant $V_{\max}$
on $\mathcal R$. One may always take $V_{\max}=2G_{\max}$
under Assumption \ref{ass:lipschitz_main}.
\end{assumption}

\begin{definition}[EM-LSE]\label{def:EMLSE}
The \emph{Entirely Monotone Least Squares Estimator} is any solution to

\begin{equation}
  \hatf\;\in\;\operatorname*{arg\,min}_{f\,\in\,\FEM}
  \;\frac{1}{n}\sum_{i=1}^n\bigl(Y_i-f(Z_i)\bigr)^2.
  \label{eq:EMLSE}
\end{equation}

Existence follows from \cite{fangetal}.
\end{definition}

\begin{definition}[Variation-constrained least squares]
\label{def:EMLSE_constrained}
Set
\[
 \mathcal F_V=
 \left\{\beta+f\;\middle|\;
 \begin{array}{l}
 |\beta|\le G_{\max},\quad f(0)=0,\quad f(1)\le V_{\max},\\
 f\text{ is right-continuous and entirely monotone}
 \end{array}\right\}.
\]
Its elements are bounded in absolute value by
$B_0=G_{\max}+V_{\max}$.
An estimator with optimisation tolerance $\eta_n\ge0$ satisfies
\[
 \frac1n\sum_{i=1}^n(Y_i-\widehat f(Z_i))^2
 \le \inf_{f\in\mathcal F_V}
       \frac1n\sum_{i=1}^n(Y_i-f(Z_i))^2+\eta_n.
\]
We use measurable estimators and a separable version of the class.
Exact minimisation is the case $\eta_n=0$, when a minimiser is attained.
\end{definition}

\subsection{Entropy and regression error}
\label{subsec:improved_rate}

\begin{proposition}[Bracketing entropy of $r$-dimensional distribution functions,
\cite{gao2013bracketing}]
\label{prop:cdf_entropy}
Let $\mathcal{D}_r$ denote the class of distribution functions of probability measures on
$[0,1]^r$, $r\ge2$, and let $\lambda$ denote Lebesgue measure on $[0,1]^r$. For every
$p\in[1,\infty)$ there is a constant $c_{r,p}$ such that for every $\eta\in(0,e^{-1})$,
\[
  \log N_{[\,]}\bigl(\eta,\;\mathcal{D}_r,\;L_p(\lambda)\bigr)
  \;\le\;
  c_{r,p}\,\frac{1}{\eta}\bigl|\log\eta\bigr|^{2(r-1)} .
\]
We use the case $p=2$ throughout.
\end{proposition}

\begin{remark}[The univariate case]
Define the logarithmic exponent in the bracketing bound by $\alpha_r:=2(r-1).$
For $r=1$, a stronger statement holds.
The class $\mathcal D_1$ is contained in the class of
nondecreasing functions from $[0,1]$ to $[0,1]$.
For this larger class, the bracketing bound is
  $\log N_{[]}(\eta,\mathcal D_1,L_2(Q))
  \le C\eta^{-1},$ where $\qquad 0<\eta<1,$
and $C$ is independent of the probability measure $Q$.
See \cite{vandegeer1991,vandegeer2000}.
The same order holds for functions with total variation at
most one and a uniformly bounded value at a fixed point.
The latter restriction is necessary to control additive
constants.

Thus $\alpha_1=0$.
The entropy bound holds directly under the design distribution,
without a density assumption.
Lemma~\ref{lem:bracket_transfer} is therefore unnecessary
when $r=1$.
\end{remark}

\begin{remark}[Why we use bracketing entropy]
\label{rem:cover_vs_bracket}
For $r\ge2$, the metric entropy of distribution functions
under Lebesgue measure satisfies $ \log N(\eta,\mathcal D_r,L_2(\lambda))
  \lesssim
  \eta^{-1}\{\log(1/\eta)\}^{r-1/2},$ where $ 0<\eta<e^{-1}.$
This order is sharp when $r=2$
\cite{blei2007metric}.
However, this covering bound does not directly supply the
bracketing bound required by the empirical-process inequality
in Lemma~\ref{lem:misspecified_lse}.
In general, a small covering number does not imply a small
bracketing number.

A bounded design density allows both covers and brackets
to transfer from Lebesgue measure to the population design
measure.
Indeed, if the density is bounded above by $M$, then
\[
  \|f-g\|_{L_2(P)}
  \le
  \sqrt M\,\|f-g\|_{L_2(\lambda)}.
\]
The additional difficulty is control under the random empirical
measure.
A population $L_2$ cover alone does not provide such control.
Brackets provide pointwise bounds
  $\ell\le f\le u.$ These bounds allow the bracketing maximal inequality to control
the empirical process using population bracket widths.
Proposition~\ref{prop:cdf_entropy}, obtained from
\cite{gao2013bracketing}, supplies precisely this input.

Supremum-norm covering is not a useful substitute for the
fitted class.
It contains the distribution functions
\[
  h_t(z)
  =
  \mathbf 1\{z_1\ge t\},
  \qquad 0<t<1.
\]
Distinct thresholds satisfy $\|h_t-h_s\|_\infty=1.$
Consequently,
  $N(\eta,\mathcal D_r,\|\cdot\|_\infty)=\infty,
 $ where $0<\eta<\tfrac12.$
Uniform $L_2$ covering entropy is a different notion.
It controls $\sup_Q\log N(\eta,\mathcal D_r,L_2(Q)),$ where $Q$ ranges over finitely supported probability measures.
Such a bound could support an alternative empirical-process
argument.
However, it does not follow from the displayed
Lebesgue-measure covering bound.
Our proof instead uses the available bracketing bound.
We do not claim that every proof of the statistical rate
must use brackets.
\end{remark}

\begin{lemma}[Entropy of the constrained class]
\label{lem:em_bracketing}
Put $\alpha_r=2(r-1)$. There are constants $A\ge1$ and
$D\ge\max\{1,2B_0\}$, depending only on the range, variation,
dimension, and density bounds, such that
\[
 \log N_{[]}(v,\mathcal F_V,L_2(P))
 \le \frac{A}{v}\left(\log\frac{eD}{v}\right)^{\alpha_r},
 \qquad 0<v\le2B_0,
\]
whenever $P$ has density bounded above by the specified constant.
The assertion includes the zero-variation class of constant functions.
\end{lemma}
\begin{proof}
For positive mass, Lemma~\ref{lem:intrep} writes the nonconstant part
as $v_*F$, with $0<v_*\le V_{\max}$ and $F\in\mathcal D_r$.
The zero-mass function is treated separately.
For $V_{\max}>0$, bracket $F$ at resolution
$\epsilon/(4V_{\max})$, partition the mass interval into pieces of
length at most $\epsilon/4$, and partition the intercept interval
into pieces of length at most $\epsilon/2$.
Truncate CDF bracket endpoints to $[0,1]$.
For $v_*\in[v_-,v_+]$ and $\ell\le F\le u$,
\[
 v_-\ell\le v_*F\le v_+u,
 \qquad
 \|v_+u-v_-\ell\|_2
 \le V_{\max}\|u-\ell\|_2+(v_+-v_-)
 \le\epsilon/2.
\]
The numbers of mass and intercept intervals are bounded by
$1+4V_{\max}/\epsilon$ and $1+4G_{\max}/\epsilon$.
Their logarithms add to the CDF entropy.
For $V_{\max}=0$, only the intercept partition is needed.
Enlarging $A,D$ covers all resolutions in the stated interval.
Finally apply Lemma~\ref{lem:bracket_transfer}.
\end{proof}

\begin{lemma}[Transfer to the design distribution]
\label{lem:bracket_transfer}
Suppose $\PZ$ admits a density bounded above by $M_0$, as in
Assumption~\ref{ass:density_main}. Then for every class $\mathcal{F}$ and every
$v>0$,
\[
   N_{[]}(\sqrt{M_0}\,v,\mathcal F,L_2(\PZ))
 \le N_{[]}(v,\mathcal F,L_2(\lambda)).
\]
The same statement holds for any probability measure on $[0,1]^r$
with density bounded above by $M$, with $M$ in place of $M_0$.
Consequently, in Lemma~\ref{lem:em_bracketing} the constants may be taken as
$A=A_\lambda\sqrt M$ and $D=D_\lambda\sqrt M$, where $A_\lambda,D_\lambda$ are the
constants for Lebesgue measure.
\end{lemma}

\begin{proof}
For any measurable $h$ we have
$\norm{h}^{2}_{L_2(\PZ)}=\int h^{2}\,d\PZ\le M_0\int h^{2}\,d\lambda=M_0\norm{h}^{2}_{L_2(\lambda)}$.
A bracket of width $v$ in $L_2(\lambda)$ is therefore a bracket of width at most
$\sqrt{M_0}\,v$ in $L_2(\PZ)$, and the same collection of brackets serves both purposes.
\end{proof}

\begin{remark}[The gap between coordinate-wise and entire monotonicity]
\label{rem:cm_vs_em_entropy}
Entire monotonicity imposes nonnegativity of every mixed difference,
whereas coordinate-wise monotonicity controls only first-order differences.
This additional structure reduces the complexity of the function class.

For uniformly bounded coordinate-wise monotone functions on $[0,1]^2$,
the $L_2(\lambda)$ bracketing entropy is bounded above by
$C\epsilon^{-2}\{\log(1/\epsilon)\}^2$
\cite{gaowellner2007}.
The polynomial entropy exponent is $2$, at the boundary of
integrability of the square-root entropy.
The corresponding global least-squares rate in squared $L_2$ loss
is $n^{-1/2}$ up to logarithmic factors under the usual
design and noise conditions.

In contrast, Lemma~\ref{lem:intrep} represents a right-continuous
entirely monotone function as an additive constant plus a
nonnegative multiple of a distribution function.
Under the intercept and variation bounds, the bracketing entropy
has polynomial exponent $1$.
This yields the $n^{-2/3}$ statistical term in
Theorem~\ref{thm:improved_rate}.
Such a rate cannot hold uniformly over the full bounded
bivariate coordinate-wise monotone class.
For $r=1$, the two monotonicity notions coincide.
\end{remark}

\subsubsection{The improved estimation rate}
\paragraph{From empirical fit to prediction error.}
A small training error does not by itself guarantee accurate
predictions on fresh data.
We therefore compare the empirical and population squared losses.
The conditional mean of the response need not belong to our fitted
class.
This occurs, for example, when the fitted coordinates come from an
estimated chart.
We assume instead that the class contains a function uniformly close
to that conditional mean.

The lemma below separates three sources of prediction error.
These are the error from a finite sample, the approximation error
of the fitted class, and the error from approximate optimisation.
Its proof controls the whole loss difference.
This treats the noise fluctuation and the fluctuation of the
squared prediction error together, without a separate
empirical-to-population norm conversion.

\begin{lemma}[Least squares with bounded approximation error]
\label{lem:misspecified_lse}
Let $(U_i,Y_i)_{i=1}^{n}$ be independent observations with a common
distribution.
Here $U_i$ is the regression input and $Y_i$ is the response.
Write $P_U$ for the distribution of a fresh input $U$, and define
the conditional mean by $m(u):=\mathbb E[Y\mid U=u]$.
Thus $Y_i=m(U_i)+\varepsilon_i.$
Assume that, conditionally on $U_i$, the noise $\varepsilon_i$ is centred
and sub-Gaussian with variance proxy $s^2$, as in Assumption~\ref{ass:noise}.
(In the bandit applications below, $s^2\le\sigma^2+4G_{\max}^2$.)

Let $f_0 \in \mathcal F_V$ be a fixed comparator satisfying
$\|m-f_0\|_\infty\le\beta$, for some $\beta\ge0$. Let $\widehat f \in \mathcal F_V$  be a measurable $\eta_n$-approximate least-squares estimator in the sense of Defn. \ref{def:EMLSE_constrained}.
Write $B:=B_0=G_{\max}+V_{\max}$ for the uniform bound of $\mathcal F_V$.
Assume $|m(u)|\le B$ for $P_U$-almost every $u$.
In our bandit applications this follows from
$|g_a|\le G_{\max}\le B$.
Take the optimisation tolerance $\eta_n$ to be deterministic.
Recall the bracketing entropy constants $A\ge1$, $D\ge\max\{1,2B\}$, and logarithmic exponent $\alpha\ge0$ from Lemma \ref{lem:em_bracketing}, applied with $P=P_U$; this requires the density of $P_U$ to be bounded above, and $A,D$ depend on that bound as in Lemma~\ref{lem:bracket_transfer}. For $0<\delta<1$, define
\[
  \ell_\delta
  :=
  \log\frac{8enD(1+A)}{\delta},
  \qquad
  q_\alpha
  :=
  \max\left\{2,\frac{2\alpha+2}{3}\right\}.
\]
Then, with probability at least $1-\delta$,
\[
  \|\widehat f-f_0\|_{L_2(P_U)}^2
  \le
  C\left\{
    A^{2/3}n^{-2/3}\ell_\delta^{q_\alpha}
    +\beta^2+\eta_n
  \right\}.
\]
Moreover,
\[
  \mathbb E\|\widehat f-f_0\|_{L_2(P_U)}^2
  \le
  C\left\{
    A^{2/3}n^{-2/3}
    \{\log(8enD(1+A))\}^{q_\alpha}
    +\beta^2+\eta_n
  \right\}.
\]
The constant $C$ depends only on $B$, $s$, and $\alpha$.
The same bounds, with a different constant, hold with $m$
in place of $f_0$ on the left.
\end{lemma}

\begin{proof}
Throughout the proof, $C$ denotes a finite constant depending
only on $B$, $s$, and $\alpha$.
Its value may change between displays.
Write $\ell=\ell_\delta$.

\paragraph{Bounding the responses for the analysis.}
We first clip the noise at the level $H=s\sqrt{2\ell}$.
Define
\[
  \varepsilon^H
  :=
  \max\{-H,\min\{\varepsilon,H\}\},
  \qquad
  Y^H:=m(U)+\varepsilon^H.
\]
When $s=0$, the noise is zero almost surely and we set
$\varepsilon^H=0$.
The estimator still uses the original responses.
Clipping is only a device used in this proof.

The original and clipped samples agree unless at least one
noise value exceeds $H$ in absolute value.
The sub-Gaussian tail bound and a union bound give
\[
  \mathbb P\!\left(
    \exists i\le n:\varepsilon_i^H\ne\varepsilon_i
  \right)
  \le 2ne^{-\ell}.
\]
Clipping may introduce a small conditional bias.
Write $b_H(u):=\mathbb E[\varepsilon^H\mid U=u]$.
Since the original noise is conditionally centred, tail
integration gives, for $s>0$,
\[
  \|b_H\|_\infty
  \le
  \int_H^\infty 2e^{-v^2/(2s^2)}\,dv
  \le
  \frac{2s^2}{H}e^{-\ell}.
\]
In particular, $\|b_H\|_\infty\le C e^{-\ell}$.

\paragraph{The population loss controls prediction error.}
For this proof, let $P$ denote expectation under the joint
law of $(U,Y^H)$.
Let $P_n$ denote the empirical average over the clipped sample.
Explicitly, for a measurable function $h$,
\[
  Ph:=\mathbb E[h(U,Y^H)],
  \qquad
  P_nh:=\frac1n\sum_{i=1}^{n}h(U_i,Y_i^H).
\]

For $f\in\mathcal F_V$, define its population distance from the
comparator by
$\rho(f):=\|f-f_0\|_{L_2(P_U)}$.
Define its loss difference by
\[
  Q_f(U,Y^H)
  :=
  (Y^H-f(U))^2-(Y^H-f_0(U))^2.
\]
Thus $PQ_f$ is the difference in population squared loss,
and $P_nQ_f$ is the difference in empirical squared loss.

Expanding the squares and taking the conditional expectation
of the noise gives
\[
  PQ_f
  =
  \rho(f)^2
  -
  2\mathbb E\!\left[
    \{m(U)-f_0(U)+b_H(U)\}\{f(U)-f_0(U)\}
  \right].
\]
Cauchy--Schwarz and the inequality
$2ab\le a^2/2+2b^2$ imply
\[
  PQ_f
  \ge
  \frac12\rho(f)^2
  -
  2\{\beta+\|b_H\|_\infty\}^2.
\]
Hence a function far from $f_0$ has a larger population loss,
apart from the approximation and clipping errors.

\paragraph{Controlling the empirical loss fluctuation.}
We next bound $(P_n-P)Q_f$ uniformly over functions with
$\rho(f)\le t$.
Put $L_H:=2B+H$.
This quantity controls the size of the clipped loss difference.
Indeed,
\[
  |Q_f|\le C B L_H,
  \qquad
  P Q_f^2\le C L_H^2t^2
  \quad\text{when }\rho(f)\le t.
\]

To transfer brackets to the loss class, first clip their
endpoints to $[-B,B]$.
This preserves coverage of $\mathcal F_V$ and cannot increase
their widths.
For a fixed observation, the squared loss is
$C L_H$-Lipschitz in its fitted value on this interval.
Taking the minimum and maximum of the loss over each bracket
therefore gives a bracket for $Q_f$.

Define the bracketing entropy integral
\[
  J(t)
  :=
  \int_0^t
  \sqrt{1+\log N_{[]}(v,\mathcal F_V},L_2(P_U))\,dv.
\]
The assumed entropy bound gives
\[
  J(t)
  \le
  C\left\{
    \sqrt{At}
    \left(\log\frac{eD}{t}\right)^{\alpha/2}
    +t
  \right\},
  \qquad 0<t\le2B.
\]
This is the entropy-integral calculation obtained by
substituting $v=tu$.
The additional $t$ accounts for the constant one under
the square root.

Apply the bounded bracketing maximal inequality
\cite[Lemma~3.4.2]{vandervaartwellner1996}
to the loss-difference class.
Using the preceding envelope and second-moment bounds gives
\[
  \mathbb E
  \sup_{\rho(f)\le t}|(P_n-P)Q_f|
  \le
  C\left\{
    \frac{L_HJ(t)}{\sqrt n}
    +
    \frac{L_H^2J(t)^2}{nt^2}
  \right\}.
\]
The bounded empirical-process concentration inequality
of \cite{bousquet2002}, applied also to the negative class,
then gives the following statement.
For each fixed $t$ and $x>0$, outside an event of probability
at most $2e^{-x}$,
\[
  \sup_{\rho(f)\le t}|(P_n-P)Q_f|
  \le
  C\left\{
    \frac{L_HJ(t)}{\sqrt n}
    +
    \frac{L_H^2J(t)^2}{nt^2}
    +
    L_Ht\sqrt{\frac{x}{n}}
    +
    \frac{L_H^2x}{n}
  \right\}.
\]

\paragraph{Choosing the statistical error scale.}
Choose a sufficiently large constant $C_0$, depending only
on $B$, $s$, and $\alpha$, and define
\[
  a_n^2
  :=
  C_0A^{2/3}n^{-2/3}\ell^{q_\alpha}.
\]
This is the squared statistical error scale.
If $a_n\ge2B$, the asserted probability bound follows
immediately from boundedness.

Otherwise partition the possible distances in $(a_n,2B]$
into dyadic shells.
Let
\[
  M
  :=
  \left\lceil\log_2\frac{2B}{a_n}\right\rceil,
  \qquad
  t_j:=\min\{2^j a_n,2B\},
  \quad j=1,\ldots,M.
\]
Every distance $\rho\in(a_n,2B]$ belongs to a shell whose
upper endpoint satisfies $\rho\le t_j\le2\rho$.
Also $M\le C\log(en)$.

Apply the concentration bound at all these endpoints with
$x=\log(4M/\delta)$.
A union bound makes the resulting inequalities simultaneous,
with failure probability at most $\delta/2$.

At these radii,
$\log(eD/t_j)\le C\ell$, $L_H^2\le C\ell$, and $x\le C\ell$.
The terms in the concentration bound are at most $t_j^2/32$
once
\[
  t_j^3\ge C A\ell^{\alpha+1}/n,
  \qquad
  t_j^2\ge C\ell^2/n.
\]
Both inequalities follow from $t_j\ge a_n$ and the definition
of $q_\alpha$, after increasing $C_0$.
Consequently, on the simultaneous event,
\[
  |(P_n-P)Q_f|
  \le
  \frac18\rho(f)^2
  \qquad\text{for every }f\in{\mathcal F_V}
  \text{ with }\rho(f)>a_n.
\]

\paragraph{Applying approximate minimisation.}
On the event that the original and clipped samples agree,
the estimator satisfies $P_nQ_{\widehat f}\le\eta_n$,
because $f_0\in\mathcal F_V$.
If $\rho(\widehat f)>a_n$, the population loss lower bound
and the fluctuation bound therefore imply
\[
  \frac38\rho(\widehat f)^2
  \le
  \eta_n+2\{\beta+\|b_H\|_\infty\}^2.
\]
If $\rho(\widehat f)\le a_n$, no further argument is needed.
Combining these cases, and absorbing the exponentially small
clipping bias, gives
\[
  \rho(\widehat f)^2
  \le C\{a_n^2+\beta^2+\eta_n\}.
\]
The total failure probability is at most $\delta$, since
$2ne^{-\ell}\le\delta/2$.
This proves the probability bound.

For the expectation bound, take $\delta=(en)^{-2}$.
On the failure event use
$\rho(\widehat f)^2\le4B^2$.
The resulting logarithm is at most a constant multiple of
$\log(8enD(1+A))$, and the failure contribution is absorbed
by the statistical term.

Finally,
\[
  \|\widehat f-m\|_{L_2(P_U)}^2
  \le
  2\|\widehat f-f_0\|_{L_2(P_U)}^2+2\beta^2.
\]
This proves the corresponding bounds for prediction of the
conditional mean.
\end{proof}

\begin{theorem}[Estimation rate]
\label{thm:improved_rate}
Under a fixed upper design-density bound, the estimator of
Definition~\ref{def:EMLSE_constrained} satisfies
\[
 \mathbb E\|\widehat f-g\|_{L_2(P_Z)}^2
 \le C n^{-2/3}\{\log(en)\}^{q_r}+C\eta_n,
 \qquad q_r=\max\left\{2,\frac{4r-2}{3}\right\},
\]
for a bounded entirely monotone truth in $\mathcal F_V$ and i.i.d.
conditionally sub-Gaussian observations.
With confidence $1-\delta$, replace $\log(en)$ by
$\log(Cen/\delta)$. The constant depends on the fixed model parameters.
\end{theorem}
\begin{proof}
Apply Lemmas~\ref{lem:em_bracketing} and~\ref{lem:misspecified_lse}
with $f_0=m=g$ and $\beta=0$.
\end{proof}

\begin{remark}[Interpretation and dependence on dimension]
\label{rem:improved_interpretation}
The polynomial sample-size exponent $2/3$ does not depend on
the effective dimension $r$.
The dimension enters through the logarithmic power
$q_r=\max\{2,(4r-2)/3\}$ and through the constant $C$.
Thus the rate is dimension free only in its polynomial exponent.
It is not a bound uniform over dimensions.
The ambient dimension $d$ does not enter this regression theorem
directly, although it can affect the separate chart-estimation error.

Up to logarithmic factors, the rate has the same $n^{-2/3}$
order as the fixed uniform lattice results of \cite{fangetal}.
The present theorem gives a population prediction bound under
random design with a bounded density.
Lemma~\ref{lem:bracket_transfer} transfers the Lebesgue
bracketing bound to the design distribution.
Lemma~\ref{lem:misspecified_lse} then controls the population
prediction error directly.

The exponent comes from the bracketing entropy of the
variation-constrained class, whose polynomial entropy exponent
is one.
It does not require an infinite-atom implementation.
An approximate empirical minimiser retains the statistical rate
whenever its optimisation error satisfies
$\eta_n=O(n^{-2/3})$.
The additional logarithmic factors therefore leave the
polynomial regret exponent in
Theorem~\ref{thm:improved_regret} unchanged, under that theorem's
assumptions.
\end{remark}

\begin{lemma}[Basic inequality with slack]
\label{lem:basic_slack}
Let $\mathcal{F}$ be a class of functions on $[0,1]^{r}$ with $g\in\mathcal{F}$, let
$Y_i=g(Z_i)+\varepsilon_i$, and let $\tfa\in\mathcal{F}$ satisfy
$\frac1n\norm{Y-\tfa}^{2}\le\min_{f\in\mathcal{F}}\frac1n\norm{Y-f}^{2}+\delta_n$. Then
\[
  \norm{\tfa-g}^{2}_{\Pn}
  \;\le\;
  \frac{2}{n}\sum_{i=1}^{n}\varepsilon_i\bigl(\tfa-g\bigr)(Z_i)\;+\;\delta_n .
\]
\end{lemma}

\begin{proof}
Since $g\in\mathcal{F}$, the minimum is at most $\frac1n\norm{Y-g}^{2}=\frac1n\sum\varepsilon_i^{2}$.
Writing $Y_i-\tfa(Z_i)=\varepsilon_i+(g-\tfa)(Z_i)$ and expanding,
\[
  \frac1n\sum_{i=1}^{n}\varepsilon_i^{2}
  +\frac1n\sum_{i=1}^{n}(g-\tfa)^{2}(Z_i)
  +\frac2n\sum_{i=1}^{n}\varepsilon_i(g-\tfa)(Z_i)
  \;\le\;\frac1n\sum_{i=1}^{n}\varepsilon_i^{2}+\delta_n ,
\]
and cancelling and rearranging gives the claim.
\end{proof}

\subsection{Estimated coordinates and an exploration baseline}
\label{subsec:em_transfer}

Assume Assumption \ref{ass:subspace_mse} holds. Use the canonical lock, its rejection rule, and the good-chart event
$\mathcal L$ from Section~\ref{subsec:cm_subspace}.
Lemma~\ref{lem:cm_perturbation} gives the required chart perturbation bound.
For the mean-square oracle in \eqref{eq:cm_sir_input}, put
\[
 D_0=\frac{C_2dr}{\lambda_r},
 \qquad C_W=2\kappa_0^2\sqrt{rD_0}.
\]
With $n_{\rm sub}$ subspace observations,
\[
 \mathbb E[\epsilon_W^2\mathbf1_{\mathcal L}]
 \le C_W^2/n_{\rm sub},
 \qquad
 \mathbb P(\mathcal L^c)\le D_0/(n_{\rm sub}\tau^2).
\]
Here $\tau$ is defined in \eqref{eq:cm_goodevent}.

Construct an independent sample box after freezing the chart.
A subsequent context outside this box is assigned an arbitrary arm and
its observation is discarded. We never clip a regression design point.
On the event $p_{\mathcal B}\ge1/2$, Lemma~\ref{lem:box_retention}
gives a retained design density bounded by $2M_0'$.
For a retained context write
\[
 U=\widehat S(\widehat LX),
 \qquad f_{0,a}(u)=g_a(\widehat S^{-1}u),
 \qquad \beta=L_gC_X\epsilon_W.
\]
On $\mathcal L$, the comparator belongs to $\mathcal F_V$, and
 $|g_a(LX)-f_{0,a}(U)|\le\beta.$
The conditional mean given $U$ is within $\beta$ of this comparator.
Its centred noise is sub-Gaussian with proxy at most
$\sigma^2+4G_{\max}^2$. This follows by conditioning first on the full
context and then applying the bounded-variable moment bound to its reward
mean. Thus Lemma~\ref{lem:misspecified_lse} applies without requiring
monotonicity of the conditional mean.

\begin{lemma}[Prediction after estimating the chart]
\label{lem:total_prediction_error}
Adopt the assumptions and sampling scheme of
Section~\ref{subsec:em_transfer}.
Condition on a frozen chart $\widehat L$ and box
$\widehat{\mathcal B}$ for which the good-chart event
$\mathcal L$ holds and the retention probability satisfies
$p_{\mathcal B}\ge1/2$.

Fix an arm $a$.
Conditional on its retained sample size $n_a\ge1$, suppose its
fitting observations are i.i.d. from uniform exploration.
Let $\widehat f_a\in\mathcal F_V$ be their least-squares fit
with deterministic optimisation tolerance $\eta_{n_a}$.
Recall
\[
  U=\widehat S(\widehat LX),
  \qquad
  f_{0,a}(u)=g_a(\widehat S^{-1}u),
  \qquad
  \beta=L_gC_X\epsilon_W.
\]
For an independent test context drawn conditional on retention,
\[
  \mathbb E\!\left[
    |\widehat f_a(U)-g_a(LX)|
    \,\middle|\,
    \widehat L,\widehat{\mathcal B},n_a
  \right]
  \le
  C n_a^{-1/3}\{\log(en_a)\}^{q_r/2}
  +C\beta+C\sqrt{\eta_{n_a}},
\]
where $q_r=\max\{2,(4r-2)/3\}$.
The expectation averages over the fitting sample and the
independent retained test context.
The constant $C$ depends only on the fixed model parameters.
\end{lemma}

\begin{proof}
All expectations below are conditional on the frozen chart,
the frozen box, and the sample size $n_a$.
Let $Q$ denote the distribution of the rescaled input $U$
for a fresh retained context.
Uniform exploration makes $Q$ the input distribution for
the retained observations of arm $a$ as well.
Lemma~\ref{lem:box_retention} bounds its density by $2M_0'$.

The conditional mean response for this arm is
$  m_a(u)
  :=
  \mathbb E[g_a(LX)\mid U=u,\ X\text{ retained}].$
On the good-chart event, $f_{0,a}\in\mathcal F_V$.
The Lipschitz condition gives the pointwise bound
$|g_a(LX)-f_{0,a}(U)|\le\beta$.
Taking a conditional expectation therefore yields
$\|m_a-f_{0,a}\|_{L_\infty(Q)}\le\beta$.
The centred response noise has the conditional sub-Gaussian
bound established in Section~\ref{subsec:em_transfer}.
Hence Lemma~\ref{lem:misspecified_lse}, together with
Lemma~\ref{lem:em_bracketing}, gives
\[
  \mathbb E\|\widehat f_a-f_{0,a}\|_{L_2(Q)}^2
  \le
  C\left\{
    n_a^{-2/3}\{\log(en_a)\}^{q_r}
    +\beta^2+\eta_{n_a}
  \right\}.
\]

For the test context, the triangle inequality separates
estimation error from chart error.
Independence of this context from the fitting sample and
Cauchy--Schwarz give
\[
  \mathbb E|\widehat f_a(U)-g_a(LX)|
  \le
  \left(
    \mathbb E\|\widehat f_a-f_{0,a}\|_{L_2(Q)}^2
  \right)^{1/2}
  +\beta.
\]
Substituting the squared-risk bound and using
$\sqrt{x+y+z}\le\sqrt x+\sqrt y+\sqrt z$
proves the claim.
\end{proof}
\begin{remark}[When chart error is smaller than regression error]
\label{rem:rotation_not_dominate}
Under the assumed mean-square subspace guarantee, the expected
chart contribution on the good-chart event is bounded by
$L_gC_XC_W n_{\rm sub}^{-1/2}$.
Write $C_{\rm chart}:=L_gC_XC_W$.
With three exploration blocks of comparable size,
$n_{\rm sub}\asymp T_{\exp}$.
On the event that the box retains probability at least one half,
each arm receives order $T_{\exp}/K$ fitting observations
with high probability, provided this quantity is sufficiently large.

Ignoring logarithmic factors and fixed regression constants,
the chart-error bound is no larger than the regression-error
bound once
 $ C_{\rm chart}T_{\exp}^{-1/2}
  \lesssim (T_{\exp}/K)^{-1/3},$ equivalently $T_{\exp}\gtrsim C_{\rm chart}^{6}K^{-2}.$
For the exploration choice
$T_{\exp}\asymp K T^{3/4}$, up to logarithmic factors,
the corresponding comparison threshold is
$T\gtrsim C_{\rm chart}^{8}K^{-4}$.

This threshold compares only the two prediction-error terms.
The subspace oracle's sample requirements, the retained-count
conditions, and the feasibility condition $T_{\exp}\le T$
must also hold.
The regret contributions from bad-chart events and discarded
contexts are controlled separately.

If the oracle constants remain fixed as $K$ varies, increasing
$K$ under this exploration schedule enlarges the pooled
subspace sample while keeping the per-arm fitting sample
of the same order.
This explains the decreasing comparison threshold.
Above it, the chart term does not change the leading
polynomial regret exponent.
The constants and the required horizon can still depend on
the ambient dimension.
\end{remark}

\subsection{The Algorithm and Regret Bound}

We use an explore-then-commit algorithm called \texttt{EM-MIB}.
We split the exploration sample into three blocks.
The first estimates the common subspace and fixes its canonical coordinates.
The second constructs a box and freezes its coordinatewise rescaling.
The third fits one variation-constrained entirely monotone estimator
per arm, as in Definition~\ref{def:EMLSE_constrained}, using only
contexts inside the box.
During exploitation, we choose the arm with the largest fitted reward
for each in-box context and a fixed arm otherwise.
If the canonical lock is rejected or the box is degenerate,
we use a fixed arm for the remaining rounds.
Algorithm~\ref{alg:mib_ete} gives the complete procedure.

\begin{algorithm}[t]
\caption{\emph{Entirely Monotone Multi-Index Bandits}
(\texttt{EM-MIB})}
\label{alg:mib_ete}
\begin{algorithmic}[1]
\STATE \textbf{Input} Horizon $T$, exploration budget
$6\le N\le T$, arms $[K]$, and class $\mathcal F_V$.
\STATE Set $b=\lfloor N/3\rfloor$ and
\[
  I_{\rm sub}=\{1,\ldots,b\},\quad
  I_{\rm box}=\{b+1,\ldots,2b\},\quad
  I_{\rm fit}=\{2b+1,\ldots,N\}.
\]

\FOR{$t=1,\ldots,N$}
  \STATE Observe $X_t$, draw $A_t\sim\operatorname{Unif}([K])$
  independently of $X_t$ and the past, and observe $Y_t$.
\ENDFOR

\STATE Compute $\widehat L_{\rm raw}$ from
$\{(X_t,A_t,Y_t):t\in I_{\rm sub}\}$ using the estimator
assumed in \eqref{eq:cm_sir_input}.
\STATE Let $\widehat V_{\rm raw}$ be its first $r$ columns.
\IF{$\sigma_{\min}(\widehat V_{\rm raw})<(2\kappa_0)^{-1}$}
  \STATE Set $A_t=1$ for $t>N$ and \textbf{stop}.
\ENDIF
\STATE Apply the canonical lock of
Section~\ref{subsec:cm_subspace}
and Lemma~\ref{lem:cm_perturbation}
\[
  \widehat L
  =
  \widehat V_{\rm raw}^{-1}\widehat L_{\rm raw}.
\]

\STATE For $j\in[r]$, set
  $\widehat\ell_j
  =
  \min_{t\in I_{\rm box}}(\widehat LX_t)_j,
  \,\,\,
  \widehat u_j
  =
  \max_{t\in I_{\rm box}}(\widehat LX_t)_j.$

\IF{$\widehat u_j=\widehat\ell_j$ for some $j\in[r]$}
  \STATE Set $A_t=1$ for $t>N$ and \textbf{stop}.
\ENDIF
\STATE Freeze the box and rescaling map of
Lemma~\ref{lem:box_retention}
\[
  \widehat{\mathcal B}
  =
  \prod_{j=1}^{r}[\widehat\ell_j,\widehat u_j],
  \qquad
  \widehat S(z)_j
  =
  \frac{z_j-\widehat\ell_j}
       {\widehat u_j-\widehat\ell_j}.
\]

\FOR{$a\in[K]$}
  \STATE Form
  \[
    \mathcal D_a
    =
    \left\{
      \bigl(\widehat S(\widehat LX_t),Y_t\bigr)
      :
      t\in I_{\rm fit},\
      A_t=a,\
      \widehat LX_t\in\widehat{\mathcal B}
    \right\},
    \qquad n_a=|\mathcal D_a|.
  \]
  \IF{$n_a=0$}
    \STATE Set $\widehat f_a=0$.
  \ELSE
    \STATE Compute $\widehat f_a$ from $\mathcal D_a$
    by Definition~\ref{def:EMLSE_constrained},
    with tolerance $\eta_{n_a}\le n_a^{-2/3}$.
  \ENDIF
\ENDFOR

\FOR{$t=N+1,\ldots,T$}
  \STATE Observe $X_t$ and set $\widehat Z_t=\widehat LX_t$.
  \IF{$\widehat Z_t\in\widehat{\mathcal B}$}
    \STATE Choose
    $A_t\in\arg\max_{a\in[K]}
      \widehat f_a(\widehat S(\widehat Z_t))$,
    breaking ties by the smallest arm index.
  \ELSE
    \STATE Set $A_t=1$.
  \ENDIF
  \STATE Play $A_t$.
\ENDFOR
\end{algorithmic}
\end{algorithm}

\begin{theorem}[Exploration-baseline regret]
\label{thm:improved_regret}
Under the chart, design, stationary reward, and mean-square subspace-oracle
conditions above, for sufficiently large exploration blocks,
\[
 \mathbb E[R_T]\le
 C\left\{
 N+K^{4/3}TN^{-1/3}\{\log(eN)\}^{q_r/2}
 +K L_gC_X C_W TN^{-1/2}+T/N\right\}.
\]
Constants in $C$ may include $D_0/\tau^2$.
If the budget fits within the horizon, choosing
\[
 N\asymp K T^{3/4}\{\log(eT)\}^{3q_r/8}
\]
gives
\[
 \mathbb E[R_T]
 \le\widetilde O\left(
 KT^{3/4}+\sqrt K\,L_gC_X C_W T^{5/8}\right).
\]
Otherwise the trivial linear regret bound applies.
\end{theorem}
\begin{proof}
Exploration costs at most $2G_{\max}N$.
Conditional on a good chart and a box of retained mass at least one half,
each fitting count is binomial with success probability at least $1/(2K)$.
Splitting at half its mean and using a Chernoff bound gives
\[
 \mathbb E[(n_a\vee1)^{-1/3}]
 \le C(K/N)^{1/3}
\]
when $N\ge K$; bounded prediction error covers smaller budgets and zero
counts. Use Lemma~\ref{lem:total_prediction_error} and bound the maximum
arm error by its sum. Averaging the chart term gives the displayed
$K L_gC_X C_W T/\sqrt N$ contribution.
Bad charts cost at most $2G_{\max}TD_0/(n_{\rm sub}\tau^2)$.
Lemma~\ref{lem:box_retention} bounds the probability of retained mass below
one half by $2r e^{-n_{\rm box}/(4r)}$.
Exchangeability bounds the expected number of discarded post-exploration
contexts by $2rT/(n_{\rm box}+1)$.
These terms are absorbed in $CT/N$.
Balance the first two terms and substitute the resulting budget.
\end{proof}

The polynomial horizon exponent $3/4$ does not depend on
the ambient dimension $d$.
However, $d$ enters the chart-estimation term through $C_W$
and can affect the required exploration length and horizon
threshold.
Under the conditions of
Remark~\ref{rem:rotation_not_dominate}, the chart contribution
is dominated by the regression contribution.
This comparison does not establish a regret bound with
constants uniform in $d$.

\subsection{Lower Bound}
\label{subsec:em_lower}

We construct entirely monotone rewards for which every policy
incurs regret of order $K^{1/3}T^{2/3}$.
The projection is known to the learner.
Thus the lower bound concerns learning the reward functions.
The construction satisfies the linearity and population
SIR identifiability assumptions.
It does not rely on a subspace-estimation oracle.

\paragraph{The construction.}
Assume $V_{\max},G_{\max},L_g>0$, and define
\begin{equation}
\label{eq:lb_Lambda}
  \Lambda_{\rm lb}
  :=
  \min\{V_{\max},G_{\max},L_g/2\},
  \qquad
  w_i
  :=
  \frac{\Lambda_{\rm lb}}{2r}\left(1+\frac{i}{r}\right),
  \quad i\in[r].
\end{equation}
The weights are positive and distinct.
They satisfy $w_i\le\Lambda_{\rm lb}/r$ and
$\sum_iw_i\le\Lambda_{\rm lb}$.

Fix $d\ge r$.
Let $X$ be uniform on $[-1/2,1/2]^d$, take
$L=[I_r\mid0]$, and use independent Gaussian noise with
variance $\sigma^2>0$.
Write $Z=LX$.
To define the rewards on all of $\mathbb R^r$, set
$u_i(z):=\min\{1,\max\{0,z_i+1/2\}\}$.
On the support of $Z$, the vector $u(Z)$ is uniform on
$[0,1]^r$.

Partition the first coordinate of this unit cube into
$N$ intervals of length $1/N$.
For interval $j$, let $\Psi_j$ be the continuous trapezoidal
bump given by
\[
  \Psi_j(t)
  :=
  \max\left\{
    0,\,
    \min\left\{
      t-\frac{j-1}{N},\,
      \frac1{4N},\,
      \frac jN-t
    \right\}
  \right\}.
\]
It rises with slope one, is constant on the middle half
of the interval, and falls with slope minus one.
Its height is $1/(4N)$.
It vanishes outside its interval.

An instance is indexed by $\omega\in[K]^N$.
The entry $\omega_j$ specifies the preferred arm in interval $j$.
Define
\begin{equation}
\label{eq:lb_links}
  F_a^\omega(t)
  :=
  t+\sum_{j:\,\omega_j=a}\Psi_j(t),
  \qquad
  g_a^\omega(z)
  :=
  w_1F_a^\omega(u_1(z))
  +\sum_{i=2}^{r}w_i u_i(z).
\end{equation}
Every arm shares the same additive baseline.
Only its bumps depend on $\omega$.
Because each bump returns to zero, changing $\omega_j$
changes the rewards only in the corresponding slab.

\paragraph{Shape, smoothness, and design conditions.}
The slopes of $F_a^\omega$ lie in $[0,2]$.
Also $F_a^\omega(0)=0$ and $F_a^\omega(1)=1$.
Hence each reward is a sum of nondecreasing univariate functions.
Its first-order differences are nonnegative, and its mixed
differences of order at least two vanish.
Thus it is entirely monotone.

In the coordinates $u$, the reward vanishes at the origin
and has corner difference $\sum_iw_i\le\Lambda_{\rm lb}$.
Consequently, it satisfies the variation constraint.
On all of $\mathbb R^r$, its values lie in $[0,\Lambda_{\rm lb}]$.
Its almost-everywhere gradient satisfies
$\|\nabla g_a^\omega\|
\le(\Lambda_{\rm lb}/r)\sqrt{r+3}\le2\Lambda_{\rm lb}\le L_g$.
Since the function is continuous and piecewise affine,
this proves the global Lipschitz bound.

The feature and design assumptions hold whenever
$C_X\ge\sqrt d/2$ and $M_0\ge1$.
Moreover, $\Sigma_X=I_d/12$ and
$\mathbb E[X\mid LX]=(LX,0)$.
This verifies Assumption~\ref{ass:linearity}.
The true canonical chart has leading block $I_r$,
so its conditioning requirement holds for $\kappa_0\ge1$.

The rewards are entirely monotone on every rectangle,
including a common rectangle containing all nearby projected
supports.
The nearby design condition also holds with compatible constants.
Indeed, conditional on the last $d-r$ coordinates of $X$,
the variable $[I_r\mid W']X$ is uniform on a translated unit cube.
Its unconditional density is therefore at most one.
Its support rectangle has side lengths
$1+\sum_{\ell=1}^{d-r}|W'_{i\ell}|$.
After rescaling this rectangle, the density is bounded above by
\[
  \prod_{i=1}^{r}
  \left(1+\sum_{\ell=1}^{d-r}|W'_{i\ell}|\right)
  \le
  \left(1+\sqrt{d-r}\,\rho^*\right)^r
  \qquad\text{when }\|W'\|_F\le\rho^*.
\]
Thus Assumption~\ref{ass:density_chart} holds whenever its
constant $M_0'$ is at least this bound.
For $d=r$, the bound is one.

\paragraph{Population identifiability.}
Distinct weights are needed to make every index direction
visible to inverse regression.
We first verify this for the common baseline.

\begin{lemma}[Identifiability of the baseline]
\label{lem:lb_ident_base}
Let $Z$ be uniform on $[-1/2,1/2]^r$ and let
$Y_0=\sum_iw_iZ_i+\xi$, where
$\xi\sim N(0,\sigma^2)$ is independent of $Z$.
Then $M_{\rm base}:=\Cov(\mathbb E[Z\mid Y_0])$ is positive
definite.
In particular,
$\lambda_*:=12\lambda_{\min}(M_{\rm base})>0$
depends only on $r$, $\Lambda_{\rm lb}$, and $\sigma$.
\end{lemma}

\begin{proof}
Suppose $v^\top M_{\rm base}v=0$.
Since $\mathbb E[Z]=0$, this implies
$\mathbb E[v^\top Z\mid Y_0]=0$.
Therefore $\mathbb E[(v^\top Z)e^{tY_0}]=0$ for every $t>0$.
Independence of the Gaussian noise allows its positive
moment-generating function to be cancelled.

For a uniform variable on $[-1/2,1/2]$, the
moment-generating function is
$m(s)=\sinh(s/2)/(s/2)$.
Independence of the coordinates then gives
\[
  \sum_{i=1}^{r}v_i q(tw_i)=0,
  \qquad
  q(s):=\frac{m'(s)}{m(s)}
       =\frac12-\frac1s+\frac1{e^s-1}.
\]
Letting $t$ tend to infinity first gives $\sum_i v_i=0$.
Multiplying the remaining identity by $t$ and taking the
limit gives $\sum_i v_i/w_i=0$.
Hence
$\sum_i v_i/(e^{tw_i}-1)=0$ for every $t>0$.

Multiply this identity by $e^{tw_1}$ and let $t$ tend to
infinity.
Since $w_1$ is strictly smaller than every other weight,
the limit gives $v_1=0$.
Repeat with the remaining weights to obtain $v_i=0$ for
every $i$.
Thus $M_{\rm base}$ is positive definite.
\end{proof}

The baseline in \eqref{eq:lb_links} differs from $Y_0$
only by the constant $\sum_iw_i/2$.
This shift does not change its inverse-regression covariance.

\begin{lemma}[Identifiability after adding the bumps]
\label{lem:lb_ident}
Put $\varepsilon:=w_1/(4N)$.
Under uniform independent arm selection, every constructed
instance satisfies
\[
  \lambda_r
  \ge
  \lambda_*-\frac{9r\varepsilon}{\sigma}.
\]
\end{lemma}

\begin{proof}
The last $d-r$ feature coordinates are independent of
$(Z,A,Y)$ and have mean zero.
Since $\Sigma_X=I_d/12$, the nonzero eigenvalues in
Assumption~\ref{ass:eigengap} are those of
$12\Cov(\mathbb E[Z\mid Y,A])$.

Each arm's reward differs from the baseline by at most
$\varepsilon$.
The Gaussian divergence formula therefore bounds the
Kullback--Leibler divergence between the baseline and
perturbed laws of $(Z,A,Y)$ by
$\varepsilon^2/(2\sigma^2)$.
Pinsker's inequality bounds their total variation distance
by $\varepsilon/(2\sigma)$.

Fix a unit vector $v$ and put $W=v^\top Z$.
Then $|W|\le\sqrt r/2$ and $\mathbb E[W]=0$.
Under either law,
\[
  \mathbb E[\mathbb E[W\mid Y,A]^2]
  =
  \sup_{|h|\le\sqrt r/2}
  \mathbb E[2Wh(Y,A)-h(Y,A)^2].
\]
Every integrand on the right has absolute value at most
$3r/4$.
Changing the joint law therefore changes this supremum
by at most $3r\varepsilon/(4\sigma)$.
This bounds the change in every unit-vector quadratic form.
Multiplying by twelve proves the claimed eigenvalue bound.
\end{proof}

\paragraph{The regret bound.}
The next theorem concerns the model assumptions verified above.
Neither Assumption~\ref{ass:subspace_mse} nor
Assumption~\ref{ass:em_hp_sir} is imposed.

\begin{theorem}[Lower bound for entirely monotone multi-index bandits]
\label{thm:em_lower}
Let $d\ge r\ge1$, $K\ge2$, and $\sigma>0$.
Suppose $V_{\max},G_{\max},L_g>0$,
$C_X\ge\sqrt d/2$, and $M_0\ge1$.
Take compatible chart constants as described above.
Let $\Lambda_{\rm lb},w_1$ be defined in \eqref{eq:lb_Lambda},
and let $\lambda_*$ be given by
Lemma~\ref{lem:lb_ident_base}.
Define
\begin{equation}
\label{eq:lb_T0}
  T_{\rm lb}
  :=
  \max\left\{
    \frac{2K\sigma^2}{w_1^2},\,
    \frac{24^{3/2}w_1}{\sqrt{2K}\,\sigma},\,
    \frac{729Kr^3w_1}{4\lambda_*^3\sigma}
  \right\}.
\end{equation}
For every $T\ge T_{\rm lb}$ and every policy $\pi$,
\[
  \sup_\omega\mathbb E_\omega[R_T(\pi)]
  \ge
  \frac1{128}w_1^{1/3}\sigma^{2/3}K^{1/3}T^{2/3}
  \ge
  \frac1{128}
  \left(\frac{\Lambda_{\rm lb}}{2r}\right)^{1/3}
  \sigma^{2/3}K^{1/3}T^{2/3}.
\]
The instances satisfy
Assumptions~\ref{ass:features}, \ref{ass:lipschitz_main},
\ref{ass:density_main}, \ref{ass:noise},
\ref{ass:linearity}, and~\ref{ass:eigengap},
with $\lambda_r\ge\lambda_*/2$.
They also satisfy the entire-monotonicity, variation,
and chart conditions verified above.
The bound holds when $L=[I_r\mid0]$ is known to the learner.
\end{theorem}

\begin{proof}
Choose
$N=\lceil N_*\rceil$, where
$N_*=(w_1^2T/(2K\sigma^2))^{1/3}$,
and draw $\omega$ uniformly from $[K]^N$.
A lower bound on the average regret is also a lower bound
on the worst-instance regret.

\paragraph{Mistakes within a slab.}
Fix a slab $j$.
Let $m_j$ count the contexts whose first rescaled coordinate
lies in its interval.
Let $s_j$ count those in the middle half of that interval.
For each arm $a$, let $m_{j,a}$ and $s_{j,a}$ count the
corresponding rounds on which the policy selects $a$.

On the middle half, every incorrect arm incurs regret
$\varepsilon=w_1/(4N)$.
The additive baseline cancels from all reward gaps.
Unlike the product construction, no restriction on the
other coordinates is needed.

Fix the entire context path and the other labels
$\omega_{-j}$.
Let $\mathbb P_a$ denote the conditional history law when
$\omega_j=a$.
Let $\mathbb P_0$ denote the comparison law obtained by
removing the bump in slab $j$ from every arm.
The policy uses the same decision rule under these laws.
The chain rule for Gaussian divergence gives
\[
  \mathrm{KL}(\mathbb P_0\|\mathbb P_a)
  \le
  \frac{\varepsilon^2}{2\sigma^2}
  \mathbb E_0[m_{j,a}].
\]
The contexts have the same exogenous law under every
instance, so conditioning on their path is valid.

Since $s_{j,a}$ lies between zero and the fixed count $s_j$,
Pinsker's inequality gives
$\mathbb E_a[s_{j,a}]
\le\mathbb E_0[s_{j,a}]
+s_j\varepsilon\sqrt{\mathbb E_0[m_{j,a}]}/(2\sigma)$.
Average over $a$.
Using $\sum_a\mathbb E_0[s_{j,a}]=s_j$ and
Cauchy--Schwarz yields
\[
  \frac1K\sum_{a=1}^{K}
  \mathbb E_a[s_j-s_{j,a}]
  \ge
  s_j\left(
    1-\frac1K
    -\frac{\varepsilon}{2\sigma}\sqrt{\frac{m_j}{K}}
  \right).
\]
For $m_j=0$, both sides vanish.
For $m_j>0$, the right side is at least $s_j/4$ whenever
$\varepsilon\le(\sigma/2)\sqrt{K/m_j}$.

\paragraph{Averaging over the contexts.}
Write $\mu=T/N$ and retain only context paths with
$m_j\le2\mu$.
The count $m_j$ is binomial with mean $\mu$, while
$\mathbb E[s_j]=\mu/2$.
For $\mu\ge12$, Cauchy--Schwarz and the binomial
Chernoff bound imply
\[
  \mathbb E[s_j\mathbf1_{\{m_j\le2\mu\}}]
  \ge
  \frac{\mu}{2}
  -\mathbb E[m_j\mathbf1_{\{m_j>2\mu\}}]
  \ge
  \frac{\mu}{2}-\sqrt2\,\mu e^{-\mu/6}
  \ge
  \frac{\mu}{4}.
\]
On these paths, the preceding testing bound applies if
$\varepsilon\le(\sigma/2)\sqrt{KN/(2T)}$.
Our choice $N\ge N_*$ ensures this inequality.

Average also over $\omega_{-j}$ and sum over the $N$ slabs.
Regret is nonnegative outside their middle halves.
Thus
\[
  \frac1{K^N}\sum_{\omega}\mathbb E_\omega[R_T]
  \ge
  \frac{\varepsilon}{4}
  \sum_{j=1}^{N}
  \mathbb E[s_j\mathbf1_{\{m_j\le2\mu\}}]
  \ge
  \frac{\varepsilon T}{16}.
\]

\paragraph{Checking the parameter choices.}
The first condition in \eqref{eq:lb_T0} gives $N_*\ge1$,
so $N\le2N_*$.
The second gives $T\ge24N_*$ and hence $T/N\ge12$.
The third gives
$N_*\ge9rw_1/(2\lambda_*\sigma)$.
Consequently,
$\varepsilon\le\lambda_*\sigma/(18r)$,
and Lemma~\ref{lem:lb_ident} ensures
$\lambda_r\ge\lambda_*/2$ uniformly over $\omega$.

Finally,
$\varepsilon\ge w_1/(8N_*)
\ge w_1^{1/3}\sigma^{2/3}(K/T)^{1/3}/8$.
Substituting this into the preceding regret bound proves
the theorem.
\end{proof}

\begin{remark}[Scope of the lower bound]
\label{rem:lb_meaning}
The explicit dependence on the number of arms is $K^{1/3}$.
The horizon exponent $2/3$ is independent of $r$ and $d$.
The prefactor and the required horizon are not uniform
in the effective dimension.
In particular, the threshold depends on $\lambda_*^{-3}$.

The lower bound verifies population SIR identifiability.
Theorem~\ref{thm:em_igw_free} removes the two additional
assumptions used in Theorem~\ref{thm:em_igw_upper}.
It retains the mean-square subspace-oracle assumption
already used by \texttt{EM-MIB}.
The horizon exponent is therefore matched for a known chart.
For an unknown chart, the matching minimax conclusion requires
a uniform oracle guarantee on a class containing the
lower-bound family, as stated in
Corollary~\ref{cor:em_minimax}.
\end{remark}

\subsection{Improved Upper Bound via an Offline Regression Oracle}
\label{subsec:em_oracle_upper}

The \texttt{EM-MIB} upper bound in
Theorem~\ref{thm:improved_regret} has horizon exponent $3/4$,
whereas the lower bound in Theorem~\ref{thm:em_lower}
has exponent $2/3$.
The regression estimator itself has squared-error rate
$\widetilde O(n^{-2/3})$.
We now reuse this estimator within an epoch-based procedure.
Under the additional subspace and sampling-design assumptions
stated below, this gives a regret bound with horizon exponent
$2/3$.

\begin{remark}[Where the \texttt{EM-MIB} exponent comes from]
\label{rem:etc_exponent}
Suppose each armwise estimator has squared prediction error
of order $n^{-2\gamma}$.
Ignoring logarithmic factors, chart error, and fixed constants,
our explore-then-commit analysis gives
\[
  \mathbb E[R_T]
  \lesssim
  T_{\exp}+KT(K/T_{\exp})^\gamma.
\]
The second term uses about $T_{\exp}/K$ samples per arm
and sums the absolute prediction errors over the arms.
Balancing the two terms gives
$T_{\exp}\asymp K T^{1/(1+\gamma)}$,
provided this budget fits within the horizon.
For $\gamma=1/3$, the resulting bound is of order
$KT^{3/4}$.

This calculation explains the exponent in the
explore-then-commit bound.
The procedure stops collecting useful fitting data after
exploration.
The method below continues to update its estimates and
allocates exploration according to the estimated reward gaps.
\end{remark}

We use \texttt{FALCON+}, Algorithm~2 and Theorem~2 of
\cite{simchilevi2022bypassing}.
It divides the retained observations into epochs of doubling
length.
At the start of each epoch, it fits the reward functions
using the preceding epoch's data.
These fits remain fixed throughout the new epoch.

For each context, the algorithm identifies an arm with the
largest fitted reward.
Each other arm receives probability
$1/(K+\gamma_m\widehat\Delta_a)$,
where $\widehat\Delta_a$ is its fitted reward gap and
$\gamma_m$ controls exploration.
The fitted best arm receives the remaining probability.
Thus arms with smaller estimated gaps receive more exploration.

The fitting procedure is called an \emph{offline regression
oracle}.
Here its error must be controlled under the joint
context--action distribution generated in the preceding epoch.
A regression guarantee under the marginal context distribution
alone is insufficient for this application.

Proposition~\ref{prop:em_oracle} below establishes the required
joint prediction bound.
Writing $\Xi(n)$ for its calibrated error envelope,
the reduction gives an epoch contribution of order
$|\mathrm{epoch}\ m|\sqrt{K\Xi(n_m)}$,
where $n_m$ is the preceding epoch's sample size.
The statistical part of our envelope is
$\widetilde O(K^{2/3}n^{-2/3})$.
Summing over epochs therefore gives
$\widetilde O(K^{5/6}T^{2/3})$.
The chart approximation error and the initial exploration
cost are accounted for separately below.
The two assumptions stated next are used in
Theorem~\ref{thm:em_igw_upper}.
Section~\ref{subsec:em_oracle_free} shows that both can be removed,
at the cost of replacing $K^{5/6}$ by $K$.

\begin{assumption}[High-probability subspace oracle]
\label{ass:em_hp_sir}
For the uniform first-stage sample, a known constant $D_{\mathrm{hp}}$
satisfies, for each prescribed confidence level $\delta$,
\[
 \mathbb P\left(
 \|P_{\widehat L}-P_L\|_{\mathrm{op}}
 >D_{\mathrm{hp}}\sqrt{\frac{\log(2/\delta)}{n_{\rm sub}}}
 \right)\le\delta.
\]
The oracle is used only above its stated minimum sample size.
This assumption is separate from the expectation bound
\eqref{eq:cm_sir_input}.
\end{assumption}

\begin{assumption}[Conditional design bound within retained epochs]
\label{ass:oracle}
Condition on the frozen chart and box, and on the history before an epoch.
On the good-chart and good-box events, the rescaled retained context,
conditional on selection of any arm with positive probability, has a
Lebesgue density bounded by a known constant $M_{\mathrm{arm}}$.
The bound is uniform over the epochs.
\end{assumption}

This is an additional assumption on the sampling designs. It does not follow
from Assumption~\ref{ass:density_chart}. The latter bounds the context
 density before conditioning on the selected arm. We impose
Assumption~\ref{ass:oracle} only on retained contexts, so it is not
contradicted by clipping atoms. No clipping is used here.

\begin{proposition}[Joint regression guarantee]
\label{prop:em_oracle}
Fix a good chart and a box of retained mass at least one half.
Let $n$ retained observations be generated using a fixed action kernel.
Fit each arm by Definition~\ref{def:EMLSE_constrained}, with tolerance
at most $(n_a\vee1)^{-2/3}$. Use zero for an arm with no observations.
Under Assumption~\ref{ass:oracle}, with probability at least $1-\delta$,
\[
 \mathbb E_{X\mid\mathrm{retained},\ A\sim p(\cdot\mid X)}
 [\{\widehat f_A(U)-g_A(LX)\}^2]
 \le C\left\{
 K^{2/3}n^{-2/3}\left(\log\frac{CenK}{\delta}\right)^{q_r}
 +\beta^2\right\}.
\]
Here $\beta=L_gC_X\epsilon_W$, and the constant depends on
$M_{\mathrm{arm}}$ and the fixed regression parameters.
\end{proposition}
\begin{proof}
Let $q_a$ be the marginal selection probability for arm $a$, and put
$u=\log(CnK/\delta)$. Its count is binomial with parameters
$n,q_a$. Conditional on the count, its observations are i.i.d. from
the arm-conditional design. The comparator and residual-noise argument
preceding Lemma~\ref{lem:total_prediction_error} applies to this design.
For arms with $nq_a\ge c u$, a Chernoff bound and a union bound ensure
$n_a\ge nq_a/2$. Lemma~\ref{lem:misspecified_lse}, with confidence
allocated over the arms, therefore gives a weighted error at most
\[
 C n^{-2/3}u^{q_r}\sum_a q_a^{1/3}+C\beta^2
 \le C K^{2/3}n^{-2/3}u^{q_r}+C\beta^2.
\]
The same bound holds for the squared error against the original full-context
reward, by the pointwise comparator error and the squared triangle inequality.
For the remaining arms, boundedness gives total error at most
$C\min\{1,Ku/n\}$.
Since $q_r\ge2$, this is bounded by a constant multiple of
$K^{2/3}n^{-2/3}u^{q_r}$. This also covers zero counts.
Allocate the remaining confidence to the count events.
\end{proof}

For a known horizon, take one confidence budget sufficiently small for all
arm fits and epochs. Replace the sample-dependent logarithm in the last
proposition by the larger deterministic value $\log(CeKT^3)$.
It follows that a known constant $C_*$ gives a nonincreasing valid
error envelope
\[
 \Xi(n)=\min\left\{4B_0^2,
 C_*\left[K^{2/3}n^{-2/3}\{\log(CeKT^3)\}^{q_r}
                 +\overline\beta^{\,2}\right]\right\}.
\]
The cap follows from the predictor and reward bounds.
Degenerate zero-reward cases are treated separately.
All constants used to calibrate this envelope are assumed available to the
learner, as required by the oracle-based reduction.

\begin{algorithm}[t]
\caption{Entirely monotone bandits with \texttt{FALCON+}}
\label{alg:em_igw}
\begin{algorithmic}[1]
\STATE Split $T_1$ initial rounds into independent subspace and box blocks.
Sample arms independently and uniformly in the subspace block.
\STATE Estimate the chart and apply the canonical lock and its rejection rule.
Form a sample box from the second block. Freeze the chart and box.
Use a fixed arm thereafter if the lock is rejected or the box is degenerate.
\STATE On every later out-of-box context, play an arbitrary arm and discard
its observation. Count only in-box rounds in the following epochs.
\STATE Use epochs of lengths $2,4,8,\ldots$ on this retained sequence.
Sample uniformly in the first epoch.
\FOR{each later epoch $m$}
 \STATE Fit each arm using only its retained observations from epoch $m-1$.
 Fit each arm as in Proposition~\ref{prop:em_oracle_free},
 with tolerance $\eta_{n_a}\le n_a^{-2/3}$ when $n_a\ge1$.
 Use the zero function when $n_a=0$.
 \STATE Let $n_m$ be the preceding epoch length and set
 $\gamma_m=\tfrac12\sqrt{K/\Xi(n_m)}$.
 \FOR{each retained round $t$ of epoch $m$}
  \STATE Compute $U_t=\widehat S(\widehat LX_t)$ and
  $\widehat a_t\in\arg\max_a\widehat f_{m,a}(U_t)$.
  \STATE For $a\ne\widehat a_t$, set
  \[
   p_t(a)=\frac{1}{K+\gamma_m[
      \widehat f_{m,\widehat a_t}(U_t)-\widehat f_{m,a}(U_t)]}.
  \]
  \STATE Assign the remaining probability to $\widehat a_t$.
  Sample an arm and record its reward.
 \ENDFOR
\ENDFOR
\end{algorithmic}
\end{algorithm}

\begin{theorem}[Improved expected regret]
\label{thm:em_igw_upper}Suppose Assumptions~\ref{ass:features},
\ref{ass:lipschitz_main}, \ref{ass:noise},
\ref{assum:bounded_variation},
\ref{ass:monotone_chart}, \ref{ass:density_chart},
\ref{ass:em_hp_sir}, and~\ref{ass:oracle} hold.
Assume also the stationary sampling condition stated in
Section~\ref{app:entirely_monotone}.For any fixed arm-selection rule $p(a\mid x)$, where
$p(a\mid x)$ is the probability of choosing arm $a$
at context $x$, assume that fresh context--action--reward
observations are i.i.d.
Let
\[
 C_{W,\mathrm{hp}}=2\kappa_0^2\sqrt r\,D_{\mathrm{hp}},
 \qquad D_*=L_gC_X C_{W,\mathrm{hp}}.
\]
Choose $T_1$ large enough for the oracle sample threshold,
for its prescribed deviation bound to be at most $\tau$, and for
$n_{\rm box}\ge C r\log(eT)$. Use
\[
 \overline\beta=C D_*\sqrt{\frac{\log(eT)}{T_1}}.
\]
For a sufficiently large known constant in $\Xi$, Algorithm~\ref{alg:em_igw}
satisfies
\[
 \mathbb E[R_T]\le
 \widetilde O\left(
 G_{\max}T_1+K^{5/6}T^{2/3}
 +\sqrt K\,D_*T T_1^{-1/2}+G_{\max}T/T_1+1\right).
\]
If the resulting initial stage fits within the horizon, balancing its first
and third terms gives
\[
 T_1\asymp
 \left(\frac{\sqrt K\,D_*T\sqrt{\log(eT)}}{G_{\max}}\right)^{2/3}
\]
up to the stated minimum sample requirements, and hence
\[
 \mathbb E[R_T]\le
 \widetilde O\left(
 K^{5/6}T^{2/3}
 +G_{\max}^{1/3}K^{1/3}D_*^{2/3}T^{2/3}\right).
\]

\end{theorem}

This is a conditional upper bound. It uses the two additional assumptions
stated in this subsection. No minimax claim is made here.
\begin{proof}
Use confidence of order $T^{-2}$ for the subspace and box events.
Lemma~\ref{lem:cm_perturbation} gives the stated $\overline\beta$.
Lemma~\ref{lem:box_retention} ensures retained mass at least one half
except with the allocated probability. On these events, the retained
contexts form an i.i.d. stochastic bandit with a fixed context law.
The fits are fixed during each epoch. Proposition~\ref{prop:em_oracle}
therefore supplies the preceding-kernel error guarantee required by
\texttt{FALCON+}.

Apply Theorem~2 of \cite{simchilevi2022bypassing} through its
expected-regret argument in the appendix subsection on bounding true regret.
Its proof also covers known misspecification because the oracle error is
measured against the true full-context mean.
Affine reward rescaling supplies the source's mean-gap normalisation.
Observed rewards need not be bounded for this expected-regret conclusion.
The error cap allows uniform initialisation with a learning rate no larger
than the later learning rates.

For the retained sequence, the bound is
\[
 C\sum_m |\mathrm{epoch}\ m|\sqrt{K\Xi(n_m)}
 \le\widetilde O\left(
 K^{5/6}T^{2/3}+\sqrt K\,\overline\beta T\right).
\]
For completeness, its length at the physical horizon is random.
Extend the retained sequence to $T$ virtual observations and stop the
algorithm at the physical horizon. Pseudo-regret is nonnegative, so the
stopped sum is bounded by the extended sum. This justifies using the source's
deterministic-horizon guarantee.

The initial stage costs at most $2G_{\max}T_1$.
Exchangeability bounds discarded-round regret by
$4rG_{\max}T/(n_{\rm box}+1)$.
All simultaneous failure events have total probability $O(T^{-1})$
when each arm-epoch regression confidence is chosen of order
$(KT^2)^{-1}$. Their expected cost is bounded.
Adding these terms and balancing proves the result.
\end{proof}

\begin{remark}[Dependence on $K$ and additional assumptions]
The joint regression bound contains a factor $K^{2/3}$.
The reduction takes its square root and multiplies by $\sqrt K$,
giving $K^{5/6}$.
The corresponding explicit factors are $K^{1/3}$ in the lower
bound and $K$ in the leading explore-then-commit upper bound.
These comparisons hold with the other parameters fixed.
They do not establish the optimal dependence on $K$.

The improved upper bound uses the high-probability subspace
guarantee of Assumption~\ref{ass:em_hp_sir} and
Assumption~\ref{ass:oracle}.
The mean-square guarantee does not imply
Assumption~\ref{ass:em_hp_sir} for the \emph{same} estimator.
However, Section~\ref{subsec:em_oracle_free} shows that a
median-of-means version of that estimator satisfies it, and that
Assumption~\ref{ass:oracle} can be dropped at the price of replacing
$K^{5/6}$ by $K$.
\end{remark}

\subsection{Removing the two additional assumptions}
\label{subsec:em_oracle_free}

We now show that the horizon exponent $2/3$ is attained under exactly the
assumptions already used by \texttt{EM-MIB} in
Theorem~\ref{thm:improved_regret}.
Two changes are needed.
First, the mean-square subspace oracle is converted into a
high-probability one by a median-of-means selection.
Second, the arm-conditional design bound is replaced by an explicit
calculation: an arm that is rarely chosen has a more concentrated design,
but it also carries a smaller weight in the joint error.

\paragraph{A high-probability subspace estimate from the mean-square oracle.}

\begin{lemma}[Median-of-means subspace selection]
\label{lem:mom_subspace}
Suppose Assumption~\ref{ass:subspace_mse} holds.
Fix $\delta\in(0,1)$ and put $k=\lceil 8\log(1/\delta)\rceil$.
Let $n_{\rm sub}\ge k\max\{n_{\min},2\}$ observations from the uniform
exploration distribution be split into $k$ disjoint blocks of
deterministic size $b=\lfloor n_{\rm sub}/k\rfloor$; any remaining
observations are discarded.
Let $\widehat P_j$ be the projector onto the row space returned by the
subspace estimator on block $j$.
For each $j\in[k]$ define
\[
  \rho_j:=\min\left\{\rho\ge0:\
  \bigl|\{i\in[k]:\|\widehat P_i-\widehat P_j\|_{\op}\le\rho\}\bigr|>k/2
  \right\},
\]
choose $j^*\in\argmin_j\rho_j$, and let $\widehat L_{\rm raw}$ be an
orthonormal row basis of the range of $\widehat P_{j^*}$; the canonical lock is
applied to this orthonormalized basis.
If the subspace estimator is randomized, it uses independent internal
randomness on different blocks.
Neither convention changes the selected projector.
Then, with probability at least $1-\delta$,
\[
  \|P_{\widehat L_{\rm raw}}-P_L\|_{\op}
  \le D_{\rm hp}\sqrt{\frac{\log(2/\delta)}{n_{\rm sub}}},
  \qquad
  D_{\rm hp}:=34\sqrt{\frac{C_2dr}{\lambda_r}}.
\]
In particular, the selected estimator satisfies
Assumption~\ref{ass:em_hp_sir}.
\end{lemma}

\begin{proof}
Put $M:=C_2dr/(b\lambda_r)$ and $\delta_j:=\|\widehat P_j-P_L\|_{\op}$.
Since $b\ge n_{\min}$ is deterministic, Assumption~\ref{ass:subspace_mse}
and Markov's inequality give
$\mathbb P(\delta_j>2\sqrt M)=\mathbb P(\delta_j^2>4M)\le1/4$.
Call block $j$ good if $\delta_j\le2\sqrt M$.
The blocks are independent, so the number of bad blocks is a sum of
independent indicators with means at most $1/4$.
Hoeffding's inequality gives
$\mathbb P(\text{at least }k/2\text{ bad blocks})\le e^{-2k(1/4)^2}
=e^{-k/8}\le\delta$.

Work on the complementary event, so the set $\mathcal G$ of good blocks
has more than $k/2$ elements.
For $j\in\mathcal G$, every $i\in\mathcal G$ satisfies
$\|\widehat P_i-\widehat P_j\|_{\op}\le\delta_i+\delta_j\le4\sqrt M$.
Hence $\rho_j\le4\sqrt M$, and therefore $\rho_{j^*}\le4\sqrt M$.
More than $k/2$ blocks lie within $\rho_{j^*}$ of $\widehat P_{j^*}$,
and more than $k/2$ blocks are good.
Some good block $i$ belongs to both sets, so
\[
  \delta_{j^*}\le\|\widehat P_{j^*}-\widehat P_i\|_{\op}+\delta_i
  \le4\sqrt M+2\sqrt M=6\sqrt M.
\]
Finally, $n_{\rm sub}/k\ge2$ gives $b\ge n_{\rm sub}/(2k)$, and
$k\le8\log(1/\delta)+1\le8\log(e/\delta)\le16\log(2/\delta)$.
Thus $M\le32\,C_2dr\log(2/\delta)/(\lambda_rn_{\rm sub})$ and
$6\sqrt{32}\le34$.
\end{proof}

The selection rule needs no knowledge of $C_2$, $\lambda_r$ or $M$.
It only compares the $k$ candidate projectors with one another.
The price is a logarithmic factor in the block size.

\paragraph{A joint regression guarantee without an arm-conditional design bound.}
Assumption~\ref{ass:oracle} was used only to bound the design density of
each arm's data.
Without it, the density of arm $a$'s design can be as large as a constant
multiple of $1/q_a$, where $q_a$ is the probability of selecting arm $a$.
By Lemma~\ref{lem:bracket_transfer}, this enlarges the entropy constant by
the factor $q_a^{-1/2}$.
The next proposition shows that this loss is exactly offset in the joint
error, where arm $a$ carries weight $q_a$.

\begin{proposition}[Joint regression guarantee under the context density alone]
\label{prop:em_oracle_free}
Fix a chart in the good-chart event $\mathcal L$ and a box of retained mass
at least one half.
Let $n$ retained observations $(X_i,A_i,Y_i)$ be i.i.d., with $A_i$ drawn
from a fixed action kernel $p(\cdot\mid X_i)$.
Fit each arm by Definition~\ref{def:EMLSE_constrained} on its own
observations, with tolerance at most $(n_a\vee1)^{-2/3}$, and use zero for an
arm with no observations.
Then, with probability at least $1-\delta$,
\[
 \mathbb E_{X\mid\mathrm{retained},\ A\sim p(\cdot\mid X)}
 \bigl[\{\widehat f_A(U)-g_A(LX)\}^2\bigr]
 \le C\left\{
 K\,n^{-2/3}\left(\log\frac{CenK}{\delta}\right)^{q_r}
 +\beta^2\right\},
\]
where $\beta=L_gC_X\epsilon_W$ and $U=\widehat S(\widehat LX)$.
The constant $C$ depends only on $M_0'$, $G_{\max}$, $V_{\max}$, $\sigma$
and $r$.
It does not depend on $K$ or on the action kernel.
No assumption on the arm-conditional designs is made.
\end{proposition}

\begin{proof}
Put $u=\log(CenK/\delta)$ and $q_a=\mathbb P(A=a)$.
Arms with $q_a=0$ contribute zero to the joint risk
and are omitted below.
For $q_a>0$, let $Q_a$ be the law of $U$ given $A=a$.
By Lemma~\ref{lem:box_retention}, the retained input $U$ has a density
$f_U\le2M_0'$ on $[0,1]^r$.
Hence $Q_a$ has density
$f_U(u)\,\mathbb P(A=a\mid U=u)/q_a\le2M_0'/q_a$.
By Lemma~\ref{lem:em_bracketing} and Lemma~\ref{lem:bracket_transfer},
the entropy bound under $L_2(Q_a)$ holds with constants
\[
  A_a=A_\lambda\sqrt{2M_0'/q_a},
  \qquad
  D_a=D_\lambda\sqrt{2M_0'/q_a},
\]
where $A_\lambda,D_\lambda$ are the Lebesgue-measure constants of
Lemma~\ref{lem:em_bracketing}.

Conditional on its count $n_a$, the observations of arm $a$ are i.i.d.\
with input law $Q_a$.
Every retained $X$ satisfies $|g_a(LX)-f_{0,a}(U)|\le\beta$ on
$\mathcal L$, whatever the arm selected.
Hence the conditional mean of $Y$ given $(U,A=a)$ is within $\beta$ of
$f_{0,a}\in\mathcal F_V$.
The residual noise is conditionally sub-Gaussian with proxy at most
$\sigma^2+4G_{\max}^2$, as in Section~\ref{subsec:em_transfer}.

Call arm $a$ frequent if $nq_a\ge8u$.
For a frequent arm, the Chernoff bound gives $n_a\ge nq_a/2$ except with
probability $e^{-nq_a/8}\le\delta/(2K)$.
Also $q_a\ge8u/n\ge n^{-1}$, so $\log(1+A_a)$ and $\log D_a$ are at most a
constant multiple of $\log(en)$.
Lemma~\ref{lem:misspecified_lse}, with confidence $\delta/(2K)$, therefore
gives
\[
  q_a\|\widehat f_a-f_{0,a}\|_{L_2(Q_a)}^2
  \le Cq_a\left\{
  (2M_0')^{1/3}A_\lambda^{2/3}q_a^{-1/3}\Bigl(\frac{nq_a}{2}\Bigr)^{-2/3}u^{q_r}
  +\beta^2+\Bigl(\frac{nq_a}{2}\Bigr)^{-2/3}\right\}
  \le C\left\{n^{-2/3}u^{q_r}+q_a\beta^2\right\}.
\]
The factor $q_a$ cancels exactly:
$q_a\cdot q_a^{-1/3}\cdot q_a^{-2/3}=1$, and
$q_a^{1/3}\le1$ in the tolerance term.
Summing over the at most $K$ frequent arms gives
$C\{Kn^{-2/3}u^{q_r}+\beta^2\}$.

For an infrequent arm, both $\widehat f_a$ and $g_a$ are bounded by $B_0$,
so its weighted squared error is at most $4B_0^2q_a\le32B_0^2u/n$.
The total over at most $K$ such arms is $CKu/n\le CKn^{-2/3}u^{q_r}$,
because $q_r\ge2$.
This also covers arms with no observations.

Finally, for every arm,
$\{\widehat f_a(U)-g_a(LX)\}^2
\le2\{\widehat f_a(U)-f_{0,a}(U)\}^2+2\beta^2$.
Averaging over $A\sim p(\cdot\mid X)$ and $X$ gives the claim.
The failure probabilities of the count events and of the regression
events add to at most $\delta$.
\end{proof}

\begin{remark}[Why the factor is $K$ rather than $K^{2/3}$]
Under Assumption~\ref{ass:oracle} the design constant does not depend on
$q_a$.
The weighted sum is then $n^{-2/3}\sum_aq_a^{1/3}\le K^{2/3}n^{-2/3}$, as in
Proposition~\ref{prop:em_oracle}.
Without it, each frequent arm contributes the same amount $n^{-2/3}$,
whatever its selection probability.
This costs a factor $K^{1/3}$ in the joint error and $K^{1/6}$ in regret.
It does not change the power of $n$.
\end{remark}

\paragraph{The algorithm and its regret.}
We run Algorithm~\ref{alg:em_igw} with two changes.
In step~2, the chart is estimated by the median-of-means selection of
Lemma~\ref{lem:mom_subspace} with $\delta=T^{-2}$, using the same subspace
estimator as \texttt{EM-MIB}.
The error envelope is replaced by
\begin{equation}
\label{eq:Xi_free}
 \Xi_{\rm free}(n)=\min\left\{4B_0^2,\
 C_*\left[K\,n^{-2/3}\{\log(CeKT^3)\}^{q_r}
                 +\overline\beta^{\,2}\right]\right\},
\end{equation}
and $\gamma_m=\tfrac12\sqrt{K/\Xi_{\rm free}(n_m)}$.
We call the resulting procedure \texttt{EM-MIB+}.

\begin{theorem}[Improved regret under the \texttt{EM-MIB} assumptions]
\label{thm:em_igw_free}
Suppose the assumptions of Theorem~\ref{thm:improved_regret} hold, namely
Assumptions~\ref{ass:features}, \ref{ass:lipschitz_main}, \ref{ass:noise},
\ref{ass:subspace_mse}, \ref{assum:bounded_variation},
\ref{ass:monotone_chart} with entire monotonicity, \ref{ass:density_chart},
and the stationary sampling condition of Section~\ref{app:entirely_monotone}.
Assumptions~\ref{ass:em_hp_sir} and~\ref{ass:oracle} are \emph{not} assumed.
Let
\[
 D_*=2\kappa_0^2\sqrt r\,L_gC_XD_{\rm hp},
 \qquad
 \overline\beta=D_*\sqrt{\frac{\log(2T^2)}{n_{\rm sub}}},
\]
with $D_{\rm hp}$ from Lemma~\ref{lem:mom_subspace},
$n_{\rm sub}=\lfloor T_1/2\rfloor$ and $n_{\rm box}=T_1-n_{\rm sub}$.
Choose $T_1$ large enough that
$n_{\rm sub}\ge\lceil16\log T\rceil\max\{n_{\min},2\}$,
$D_{\rm hp}\sqrt{\log(2T^2)/n_{\rm sub}}\le\tau$, and
$n_{\rm box}\ge4r\log(2rT^2)$.
For a sufficiently large constant $C_*$ in \eqref{eq:Xi_free},
\texttt{EM-MIB+} satisfies
\[
 \mathbb E[R_T]\le
 \widetilde O\left(
 G_{\max}T_1+K\,T^{2/3}
 +\sqrt K\,D_*T\,T_1^{-1/2}+G_{\max}T/T_1+1\right).
\]
For fixed positive model parameters and sufficiently large $T$,
suppose the balanced choice
$T_1\asymp(\sqrt K\,D_*T/G_{\max})^{2/3}$,
up to logarithmic factors, satisfies all the preceding
minimum sample requirements and $T_1\le T$.
Then
\[
 \mathbb E[R_T]\le
 \widetilde O\left(
 K\,T^{2/3}+G_{\max}^{1/3}K^{1/3}D_*^{2/3}T^{2/3}\right).
\]
\end{theorem}

\begin{proof}
The proof of Theorem~\ref{thm:em_igw_upper} uses the two additional
assumptions in exactly two places.
We replace each of them.

\emph{Chart.}
Lemma~\ref{lem:mom_subspace} with $\delta=T^{-2}$ gives
$\|P_{\widehat L_{\rm raw}}-P_L\|_{\op}\le
D_{\rm hp}\sqrt{\log(2T^2)/n_{\rm sub}}$, except with probability $T^{-2}$.
The condition on $T_1$ makes this at most $\tau$, so the good-chart event
$\mathcal L$ holds.
Lemma~\ref{lem:cm_perturbation} then gives
$\beta=L_gC_X\epsilon_W\le\overline\beta$.
This is the conclusion that Assumption~\ref{ass:em_hp_sir} supplied.

\emph{Regression oracle.}
On $\mathcal L$ and on the event that the box retains mass at least one
half, the retained contexts are i.i.d., and the fits are fixed during each
epoch.
Proposition~\ref{prop:em_oracle_free}, with confidence of order
$(KT^2)^{-1}$ per epoch, shows that $\Xi_{\rm free}$ is a valid error
envelope under the action kernel of the preceding epoch.
This is the conclusion that Proposition~\ref{prop:em_oracle} supplied under
Assumption~\ref{ass:oracle}.

For the uniform first epoch, take
$\widehat f_1\equiv0$ and
$\gamma_1=\sqrt K/(4B_0)$; inverse-gap weighting with zero gaps is uniform
sampling.
Since $\Xi_{\rm free}(n)\le4B_0^2$ is nonincreasing,
the subsequent learning rates are nondecreasing and
are at least $\gamma_1$.
The initial mean regret is at most
$2G_{\max}\le K/\gamma_1$.
This supplies the initialisation needed by the induction in
\cite{simchilevi2022bypassing}.

The remainder of the proof of Theorem~\ref{thm:em_igw_upper} applies
verbatim.
The only change is in the epoch sum.
With epochs of length $2^m$ on the retained sequence,
\begin{align*}
     C\sum_m 2^m\sqrt{K\,\Xi_{\rm free}(2^{m-1})}
 \le C\sqrt{K} &\sum_{m\le\log_2T+1}2^m
 \left\{\sqrt K\,2^{-(m-1)/3}\{\log(CeKT^3)\}^{q_r/2}+\overline\beta\right\} \\
 &\le\widetilde O\left(K\,T^{2/3}+\sqrt K\,\overline\beta T\right).
\end{align*}

Substituting $\overline\beta$ gives the term $\sqrt K\,D_*TT_1^{-1/2}$ up to a
logarithmic factor.
The initial stage, the discarded out-of-box rounds and the failure events
are bounded exactly as before.
Balancing $G_{\max}T_1$ with $\sqrt K\,D_*TT_1^{-1/2}$ proves the second
display.
\end{proof}

\begin{remark}[Calibration constants]
The algorithm uses known upper bounds for the constants
$C_*$ and $D_*$ in its error envelope.
Its initial sample size must also satisfy the stated
oracle and chart requirements.
For a uniform regret guarantee over a class, these bounds
must hold uniformly over that class.
We do not claim adaptation to unknown calibration constants.
If the constants are replaced by slowly growing multiples of $\log T$,
the envelope becomes valid only eventually, for fixed parameters, and the
regret bound gains additional logarithmic factors.
\end{remark}

\begin{corollary}[Minimax horizon rate for the EM class]
\label{cor:em_minimax}
Fix $K\ge2$, $r$, $d$, and compatible positive problem
parameters as in Theorem~\ref{thm:em_lower}.
\begin{enumerate}
\item[(i)] \emph{Known chart.}
If $L$ is known, no subspace estimation is needed and $\beta=0$.
Use an independent box block of $n_{\rm box}\asymp T^{1/2}$ observations.
For sufficiently large $T$, this satisfies the box requirement.
The box exploration and discarded-context costs are both
$O_{\mathrm{par}}(T^{1/2})$ and are absorbed by the stated bound.
Every policy then has worst-case regret at least
$cK^{1/3}T^{2/3}$ by Theorem~\ref{thm:em_lower}, and
\texttt{EM-MIB+} with the chart step omitted has regret
$\widetilde O(K\,T^{2/3})$.
Thus the minimax regret is $\widetilde\Theta(T^{2/3})$ in the horizon,
with explicit dependence on $K$ between $K^{1/3}$ and $K$.
\item[(ii)] \emph{Unknown chart.}
Let $\Theta$ be a class satisfying the assumptions of
Theorem~\ref{thm:em_igw_free}.
Use one fixed subspace-estimation procedure.
Assume that the model bounds, the oracle constant
$C_2dr/\lambda_r$, and the minimum sample size $n_{\min}$
have common bounds over $\Theta$.
Calibrate the algorithm using these common bounds.
Then, for sufficiently large $T$ uniformly over $\Theta$,
\[
 \sup_{\theta\in\Theta}
 \mathbb E_\theta[R_T(\texttt{EM-MIB+})]
 \le \widetilde O_{\mathrm{par}}(KT^{2/3}).
\]
If $\Theta$ contains the lower-bound family of
Theorem~\ref{thm:em_lower}, then every policy has worst-case
regret at least $cK^{1/3}T^{2/3}$.
For fixed $K\ge2$, the minimax horizon rate over this class
is therefore $\widetilde\Theta(T^{2/3})$.
\end{enumerate}
\end{corollary}

The lower-bound instances satisfy linearity and population SIR
identifiability with $\lambda_r\ge\lambda_*/2$
(Theorem~\ref{thm:em_lower}).
Whether they belong to $\Theta$ in part~(ii) depends on the chosen
estimator meeting Assumption~\ref{ass:subspace_mse} on them, with constants
common to the whole class.
Population identifiability alone does not establish this guarantee, and the
median-of-means step only amplifies an existing mean-square guarantee.
An unconditional minimax statement for the whole unknown-chart EM class is
therefore not claimed.
The dependence on $K$ is not matched: the lower bound has $K^{1/3}$ and the
upper bound has $K$.

\section{Computing the entirely monotone estimator}
\label{sec:app_computation_em}

The statistical results allow an empirical loss tolerance of order
$n^{-2/3}$. We show how to attain this tolerance over the full class
$\mathcal F_V$ of Definition~\ref{def:EMLSE_constrained}.
First, we reduce the optimisation to a finite convex problem.
We then give a Frank--Wolfe algorithm with an explicit iteration bound.
The construction applies to the retained, rescaled observations after
the chart and box have been frozen. It also applies when the chart is known.
All statements in this section are deterministic conditional on the data.

\paragraph{A finite representation.}
Consider one arm with observations $(U_i,Y_i)_{i=1}^n$, where
$n\ge1$ and $U_i\in[0,1]^r$. Recall that
$B_0=G_{\max}+V_{\max}$ bounds every function in $\mathcal F_V$.
Write $\mathcal Q_n(f)=n^{-1}\sum_{i=1}^n(Y_i-f(U_i))^2$ for the
empirical loss. For each coordinate $j$, let
$\mathcal G_j=\{0,U_{1j},\ldots,U_{nj}\}$, with duplicates removed.
Define $\mathcal A=(\mathcal G_1\times\cdots\times\mathcal G_r)
\setminus\{\mathbf0\}$ and
$h_a(u)=\mathbf1\{a_j\le u_j\text{ for all }j\}$ for $a\in\mathcal A$.
The intercept is treated separately. Excluding $\mathbf0$ ensures
that each nonconstant component vanishes at the origin.

\begin{proposition}[Finite constrained least squares]
\label{prop:nnls_constrained}
The minimum empirical loss over $\mathcal F_V$ equals the value of
the finite convex quadratic programme
\begin{equation}
\label{eq:em_finite_qp}
 \min_{\substack{|b|\le G_{\max},\ \theta_a\ge0\\
                  \sum_{a\in\mathcal A}\theta_a\le V_{\max}}}
 \frac1n\sum_{i=1}^n
 \left(Y_i-b-\sum_{a\in\mathcal A}\theta_a h_a(U_i)\right)^2.
\end{equation}
A minimiser exists. Its coefficients define a function in $\mathcal F_V$.
The dictionary has at most $(n+1)^r-1$ atoms.
\end{proposition}

\begin{proof}
By Lemma~\ref{lem:intrep}, every member of $\mathcal F_V$ has the form
$b+\int h_a\,d\nu(a)$, where $|b|\le G_{\max}$,
$\nu$ is nonnegative, $\nu(\{\mathbf0\})=0$, and
$\nu([0,1]^r)\le V_{\max}$.
If an atom vanishes at every observation, discard its mass.
For each remaining atom, leave every zero coordinate unchanged.
Round each positive coordinate $a_j$ up to the smallest observed
coordinate $U_{ij}$ that is at least $a_j$.
Such a coordinate exists because the atom is nonzero at some observation.
This operation preserves every comparison $a_j\le U_{ij}$.
It therefore preserves the atom's values on the whole sample.
The rounded atom belongs to $\mathcal A$.
Collecting its mass gives feasible coefficients in
\eqref{eq:em_finite_qp}, with the same fitted values and no larger total mass.
Conversely, every feasible coefficient vector defines a function in
$\mathcal F_V$. The feasible coefficient set is compact, so the minimum
is attained. This is a constrained version of the finite representation
used in \cite{fangetal}.
\end{proof}

The Cartesian grid is essential for this reduction.
For arbitrary multivariate designs, restricting atom locations to
$U_1,\ldots,U_n$ need not preserve the minimum.
No bound on the number of nonzero coefficients is imposed in
\eqref{eq:em_finite_qp}.

\paragraph{Approximate optimisation.}
Adjoin the zero function to the dictionary and write
$\mathcal H=\{0\}\cup\{h_a:a\in\mathcal A\}$.
Algorithm~\ref{alg:gas} implements Frank--Wolfe on the feasible set
of \eqref{eq:em_finite_qp}. Its linear optimisation step selects an
intercept and an atom separately. The zero function allows the
variation constraint to be slack.
Use a fixed ordering to break ties and set $\operatorname{sign}(0)=0$.

\begin{algorithm}[t]
\caption{Approximate variation-constrained EM least squares}
\label{alg:gas}
\begin{algorithmic}[1]
\REQUIRE Data $(U_i,Y_i)_{i=1}^n$, bounds $G_{\max},V_{\max}$,
and iteration count $k\ge1$.
\STATE Form $\mathcal G_1,\ldots,\mathcal G_r$ and $\mathcal H$ as above.
\STATE Set $f^{(0)}=0$.
\FOR{$s=1,\ldots,k$}
  \STATE $R_i\gets Y_i-f^{(s-1)}(U_i)$ for $i=1,\ldots,n$.
  \STATE $b_s\gets G_{\max}\operatorname{sign}(\sum_{i=1}^nR_i)$.
  \STATE $h_s\in\arg\max_{h\in\mathcal H}\sum_{i=1}^nR_i h(U_i)$.
  \STATE $v_s\gets b_s+V_{\max}h_s$ and $\gamma_s\gets2/(s+1)$.
  \STATE $f^{(s)}\gets(1-\gamma_s)f^{(s-1)}+\gamma_s v_s$.
\ENDFOR
\RETURN $f^{(k)}$.
\end{algorithmic}
\end{algorithm}

\begin{proposition}[Optimisation tolerance]
\label{prop:fw_guarantee}
For every sample and every $k\ge1$, Algorithm~\ref{alg:gas} returns
a function in $\mathcal F_V$ satisfying
\begin{equation}
\label{eq:em_fw_gap}
 \mathcal Q_n(f^{(k)})-\min_{f\in\mathcal F_V}\mathcal Q_n(f)
 \le \frac{16B_0^2}{k+2}.
\end{equation}
Its representation uses an intercept and at most $k$ atoms.
In particular, $k_n=\max\{1,\lceil16B_0^2n^{2/3}\rceil\}$
iterations give tolerance at most $n^{-2/3}$.
\end{proposition}

\begin{proof}
Each $v_s$ is feasible, so all iterates are feasible by convexity.
The selected $v_s$ minimises the linearised loss at $f^{(s-1)}$.
Indeed, the intercept maximises $b\sum_iR_i$ over its interval.
The nonnegative coefficients maximise a linear function over a simplex,
so all available mass can be placed on a best atom, or no mass is used.

Let $e_s=\mathcal Q_n(f^{(s)})-\min_{f\in\mathcal F_V}\mathcal Q_n(f)$.
Expanding the squared loss, using the linear minimisation property,
and then convexity gives
\[
 e_s\le(1-\gamma_s)e_{s-1}+4B_0^2\gamma_s^2.
\]
The last term follows from
$|v_s(U_i)-f^{(s-1)}(U_i)|\le2B_0$.
Since $\gamma_1=1$, we have $e_1\le4B_0^2$.
Induction with $\gamma_s=2/(s+1)$ yields
$e_s\le16B_0^2/(s+2)$.
Each iteration adds at most one atom.
This is the standard Frank--Wolfe argument specialised to our loss
and intercept constraint \cite{jaggi2013}.
\end{proof}

\paragraph{Arithmetic cost.}
\label{par:em_runtime}
Let $q=\prod_{j=1}^r|\mathcal G_j|\le(n+1)^r$.
The atom search can be performed without storing an $n\times q$ matrix.
Sort the coordinate grids and store each observation's coordinate ranks.
At each iteration, place the residuals in an array indexed by the grid,
adding residuals when observations coincide.
Successive suffix sums along the $r$ axes give
$\sum_{i:a\le U_i}R_i$ at every grid point $a$.
Exclude the origin and compare the largest score with the score zero
of the zero function. This computes the required maximiser exactly,
even when residuals have both signs.

Sorting costs $O(rn\log(n+1))$ operations.
Each iteration costs $O(r(q+n))$ operations, including the update
of the fitted values. Thus $k$ iterations cost
\[
 O\bigl(rn\log(n+1)+kr(q+n)\bigr).
\]
The required storage is $O(q+rn+rk)$.
For example, the final sparse representation can be assembled from
the selected atoms after the iterations, without repeatedly updating
all stored coefficients.
For fixed $r$ and fixed model bounds, choosing $k=k_n$ gives
$O_r(n\log(n+1)+n^{r+2/3})$ operations per fit.
Evaluation at a new point costs $O(1+rk_n)$ operations.
These are arithmetic operation bounds, not bit complexity bounds.
They establish polynomial computation for fixed $r$.
They do not establish a runtime that is polynomial jointly in $n$ and $r$.

\paragraph{Use in the bandit algorithms.}
Run Algorithm~\ref{alg:gas} with $k=k_{n_a}$ for each arm having
$n_a\ge1$ retained observations. Use the zero function when $n_a=0$.
In the epoch algorithm, apply this rule separately to each fit using
only the preceding epoch's retained observations.
Fixing all tie rules makes the construction measurable.
Proposition~\ref{prop:fw_guarantee} supplies the required tolerance
for every realised sample, so no additional failure event is needed.

Lemma~\ref{lem:misspecified_lse} already includes the additive
optimisation tolerance. Its contribution is $O(n_a^{-2/3})$ to squared
prediction error. Consequently, this implementation preserves the
rates in Theorems~\ref{thm:improved_rate},
\ref{thm:improved_regret}, and~\ref{thm:em_igw_free}, under their
respective assumptions. The same observation applies to the joint
regression guarantee in Proposition~\ref{prop:em_oracle_free}.
No separate sparse approximation theorem is required.
The chart estimation and sample-box rules are unchanged.
In particular, contexts outside the frozen box are discarded rather
than clipped. The computational bounds above concern the regression
step. The cost of the chosen subspace estimator must be added separately.

%% file: iclr2027/experiments_appendix_updated.tex
\section{Detailed Experiments}\label{appen:exp}

\subsection{Experimental protocol and interpretation}

The experiments are designed to answer separate structural questions rather than to produce a single aggregate ranking.  The coordinatewise-monotone experiments test the dependence on the effective dimension $r$, the benefit of exploiting monotonicity relative to unstructured baselines, and the effect of estimating an unknown chart.  The entirely-monotone experiments compare the two algorithms obtained from the stronger shape restriction, including the explore--then--commit algorithm \EMMIB{} and the epoch-based algorithm \EMMIBP{}.  We also deliberately evaluate the EM procedures on functions that are coordinatewise monotone but not entirely monotone in order to make the distinction between the two shape classes visible empirically.

Unless stated otherwise, rewards are corrupted by independent Gaussian noise with standard deviation $0.05$.  Every curve reports mean cumulative regret across the indicated independent seeds, with shaded bands showing a $95\%$ normal confidence interval for the mean.
{
{
Figures~\ref{fig:scalar-contextual} and
\ref{fig:em-contextual-tight} use error bars of one
standard error.
}
}  The rate annotations are always computed from cumulative regret itself.  In particular, if $\bar R_T$ denotes the mean regret at horizon $T$, the displayed log--log exponent is the least-squares slope in
   $ \log \bar R_T = a + \widehat\alpha \log T.$
When a figure says \emph{tail log--log slope}, the same regression is applied only to the three largest tested horizons.  We do not fit slopes to regret-per-round or to a normalized regret quantity.

For the synthetic comparisons we use paired context/noise streams across algorithms whenever the implementation permits it.  The practical constant used by \EMMIBP{} in the $K=10$ and real-context experiments is fixed at $c=5\times 10^{-4}$ from a disjoint synthetic development sweep; the final seeds reported below are untouched test seeds.  No further tuning is performed on the final test runs or on the real-context data.

\subsection{CM-MIB: horizon scaling and baseline comparison}

\begin{figure}[!htbp]
    \centering
    \includegraphics[width=\textwidth]{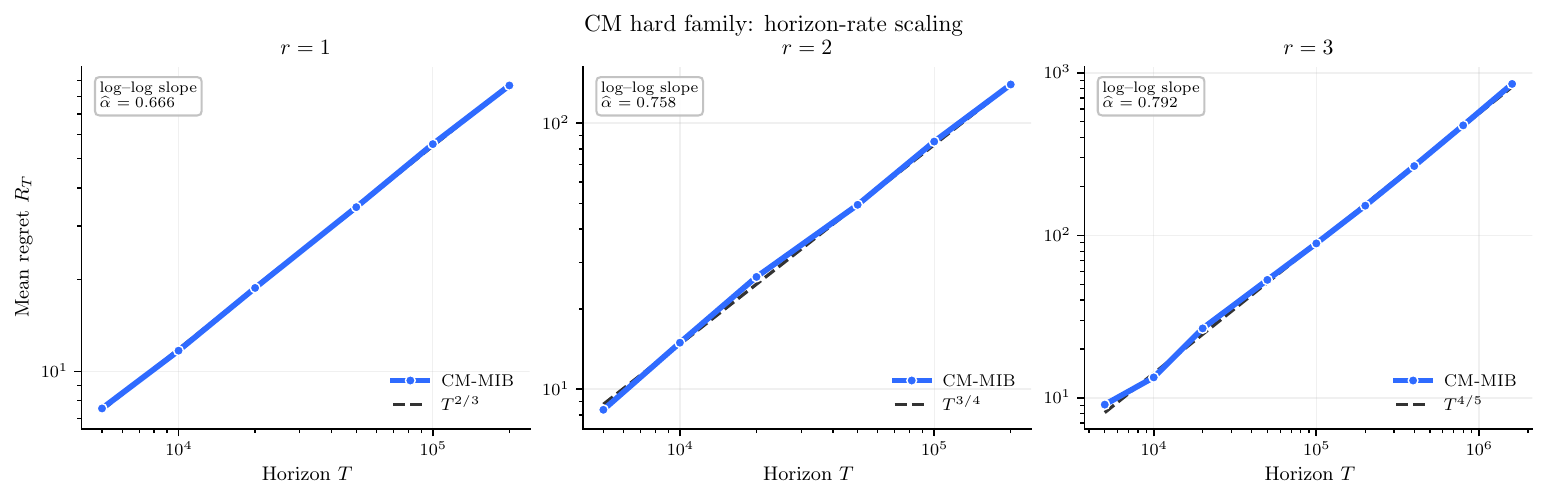}
    \caption{\textbf{CM hard-family scaling.}  Each panel plots mean regret against the horizon on log--log axes.  The dashed line is the theoretical reference power $T^{(r+1)/(r+2)}$.  The fitted exponents closely track the predicted horizon dependence.}
    \label{fig:cm-hard}
\end{figure}

\paragraph{Hard-family scaling.}
The first experiment isolates the dependence on the intrinsic dimension $r$.  We use the lower-bound-inspired hard family with $K=3$ and $20$ seeds.  For $r=1,2$, horizons range from $5\times 10^3$ to $2\times10^5$; for $r=3$ we extend the experiment to $1.6\times10^6$.  Figure~\ref{fig:cm-hard} overlays the observed \CMMIB{} curve with the corresponding theoretical power law.  The empirical slopes are $0.666$, $0.758$, and $0.792$ for $r=1,2,3$, respectively, compared with $2/3$, $3/4$, and $4/5$.

\paragraph{Comparison with unstructured baselines.}
We next use fixed synthetic CM instances and retain two unstructured baselines, Global-UCB and Uniform.

In all three dimensions, \CMMIB{} has substantially lower regret at the largest horizon: $497$ versus $5563$ and $11104$ for $r=1$, $1179$ versus $16195$ and $17827$ for $r=2$, and $2391$ versus $10761$ and $17775$ for $r=3$.  The baseline log--log slopes are essentially one, whereas the observed \CMMIB{} slopes are $0.496$, $0.600$, and $0.701$ on these fixed instances.  These fixed-instance exponents are not expected to equal the worst-case exponents of the hard family; their role is to show the practical benefit of the structural elimination rule on benign instances.

\begin{figure}[t]
    \centering
    \includegraphics[width=\textwidth]{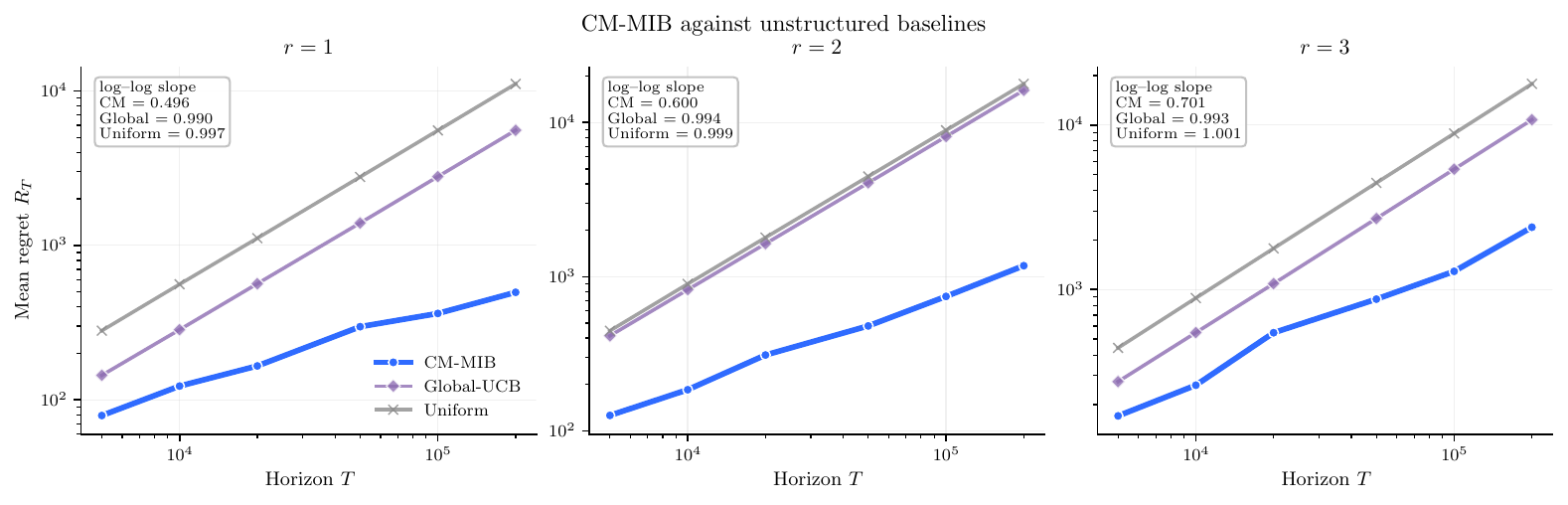}
    \caption{\textbf{CM-MIB versus retained unstructured baselines.}  Mean regret on fixed synthetic instances for $r=1,2,3$.  \CMMIB{} grows markedly more slowly than Global-UCB and Uniform on these instances.}
    \label{fig:cm-baselines}
\end{figure}

\begin{table}[t]
    \centering
    \caption{Predicted and empirical horizon exponents.  The CM fits use all displayed hard-family horizons.  For the $K=10$ EM experiment we report the last-three-horizon slope {
as a description of scaling on that fixed instance.
}}
    \label{tab:rates}
    \input{tables/rate_summary.tex}
\end{table}

{
\paragraph{Context-aware comparison on a scalar instance.}
We compare all three proposed methods with our scalar implementation of the batched policy of \citet{ma2025nonparametric}. Here $r=d=1$, $K=3$, the context $u$ is uniform on $[0,1]$, and
\[
g_1(u)=0.05+0.60u,\qquad
g_2(u)=\frac{13}{60}+0.35u,\qquad
g_3(u)=0.30+0.10u.
\]
These rewards are entirely monotone. The optimal arm is $3$ for $u<1/3$, $2$ for $1/3<u<2/3$, and $1$ for $u>2/3$, with ties at the boundaries. Thus always selecting the same arm is suboptimal. Since the input is already scalar, the Ma--Cai comparison evaluates reward estimation and arm selection without an unknown projection.

Both EM methods use the same scalar least-squares implementation. For an arm with $n$ observations, bounded isotonic regression computes the minimum empirical loss under the intercept and variation constraints. A monotone affine fit is used only if its excess empirical loss is at most $\eta_n=0.1n^{-2/3}$; otherwise the full isotonic fit is returned. The fitted function therefore satisfies the approximate least-squares requirement without assuming that the true rewards are affine.

The practical \EMMIBP{} exploration constant is $10^{-5}$, selected from $\{3\times10^{-6},10^{-5},3\times10^{-5},10^{-4}\}$ on six development seeds and then fixed across the three horizons. The Ma--Cai batch multiplier is $2\times10^{-4}$, selected from $\{2\times10^{-4},2\times10^{-3},2\times10^{-2}\}$ on three development seeds at $T=20{,}000$. All four methods are evaluated on the same ten fresh context/noise streams; each observes only its selected arm's reward.

Figure~\ref{fig:scalar-contextual} shows that both EM methods have lower mean regret than Ma--Cai at every tested horizon. At $T=200{,}000$, the mean regrets are $113.16$, $199.95$, $494.72$, and $616.45$ for \EMMIBP{}, \EMMIB{}, \CMMIB{}, and Ma--Cai, respectively. At the shortest horizon, \EMMIB{} has lower regret than \EMMIBP{}.

\begin{figure}[t]
    \centering
    \includegraphics[width=0.82\textwidth]{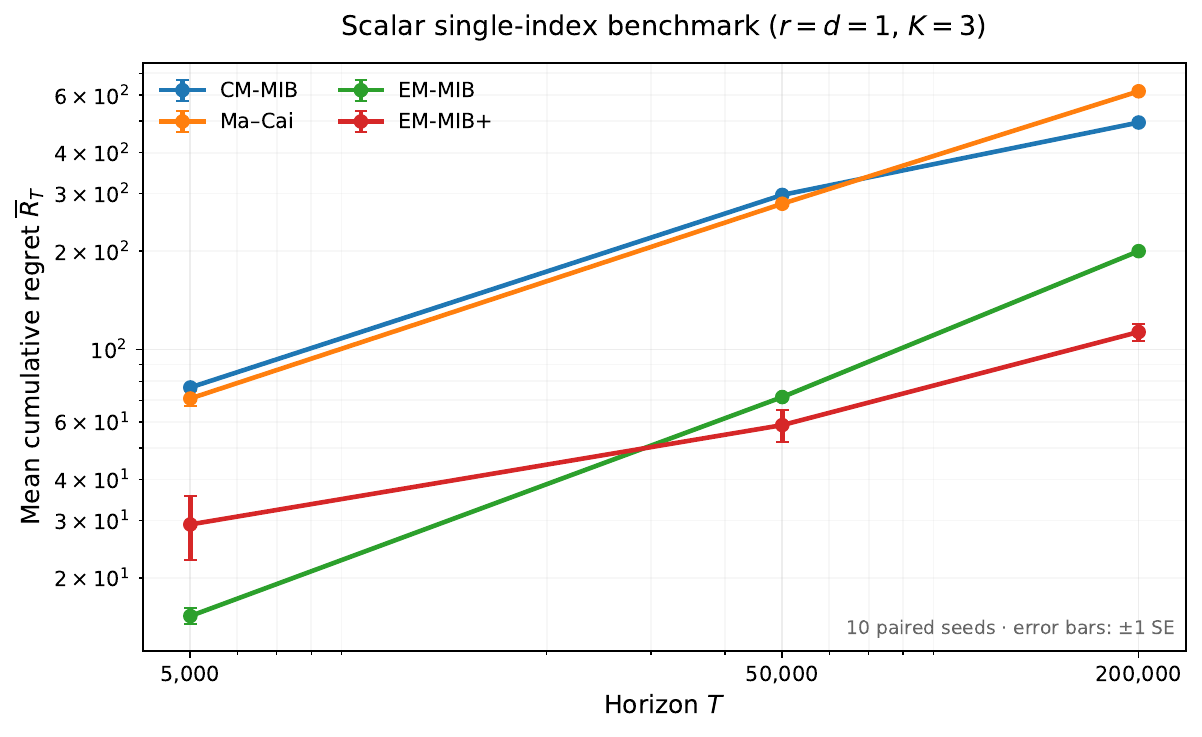}
    \caption{\textbf{Context-aware scalar comparison.} Mean cumulative regret over ten runs with common context/noise streams across methods. The optimal arm changes at $u=1/3$ and $u=2/3$. Error bars show one standard error.}
    \label{fig:scalar-contextual}
\end{figure}
}

\subsection{Synthetic function classes and cross-class behavior}

\begin{figure}[t]
    \centering
    \includegraphics[width=0.92\textwidth]{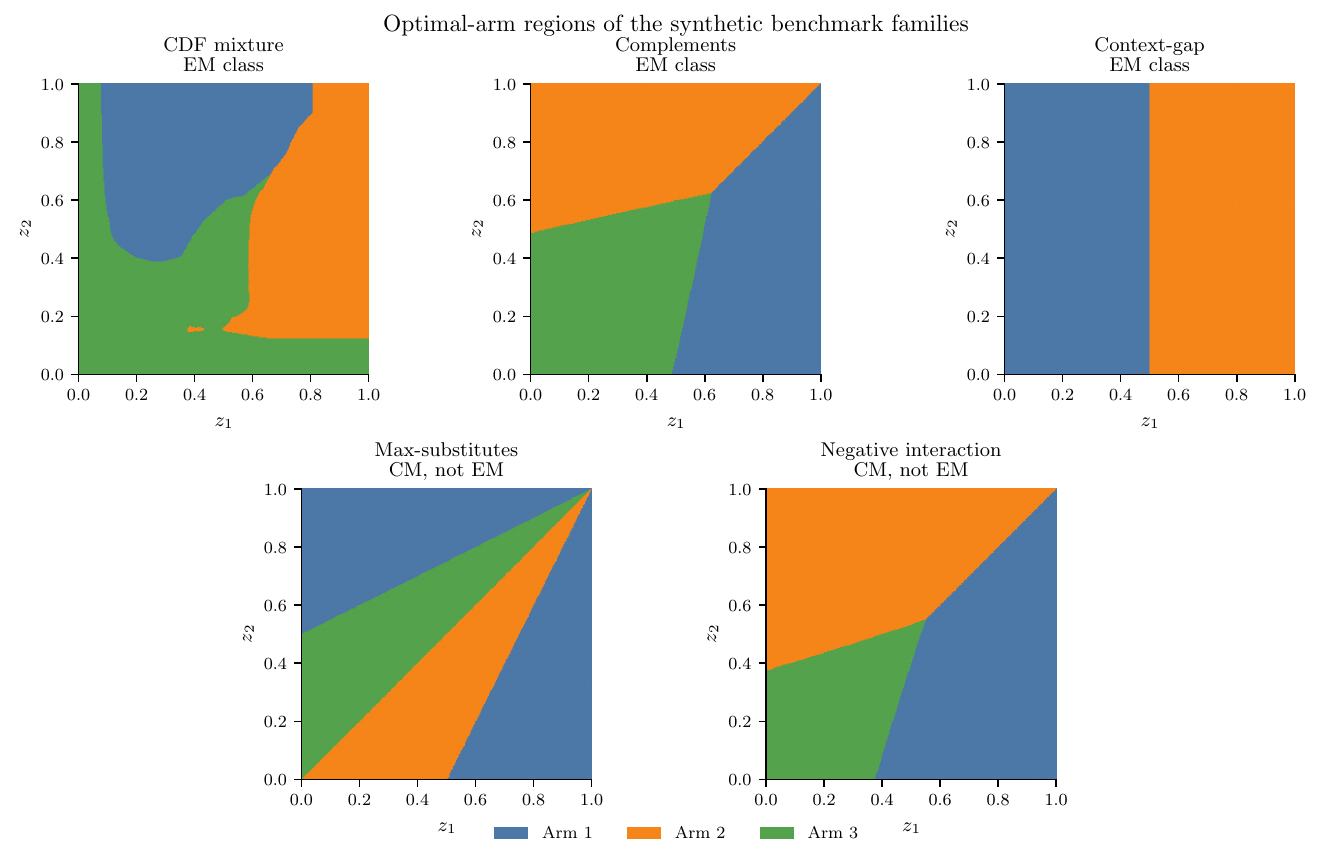}
    \caption{\textbf{Synthetic benchmark geometry.}  Colors indicate the optimal arm on $[0,1]^2$.  The upper row contains entirely monotone examples; the lower row contains coordinatewise-monotone examples that violate entire monotonicity.}
    \label{fig:function-geometry}
\end{figure}

A central purpose of the experiments is to make the difference between coordinatewise monotonicity and entire monotonicity visible.  Figure~\ref{fig:function-geometry} shows the optimal-arm regions for five fixed $r=2$, $K=3$ synthetic families.  The first three belong to the EM class.  The CDF benchmark is a fixed nonnegative mixture of $12$ product-ramp CDF components per arm.  The complements family uses
\[
\begin{aligned}
 g_1(x,y)&=0.08+0.55x+0.08y+0.18xy,\\
 g_2(x,y)&=0.08+0.08x+0.55y+0.18xy,\\
 g_3(x,y)&=0.26+0.18x+0.18y+0.15xy,
\end{aligned}
\]
so all mixed interactions are nonnegative.  The context-gap family is monotone and additive apart from a monotone step in the first coordinate, so its mixed differences are zero.

The final two families are coordinatewise monotone but not EM.  In the max-substitutes family the first arm is $0.05+0.75\max\{x,y\}$, whose mixed finite difference over the unit square is $-0.75$.  In the negative-interaction family the first two arms contain the term $-0.05xy$, providing a direct negative mixed interaction while preserving coordinatewise monotonicity.

\begin{figure}[t]
    \centering
    \includegraphics[width=\textwidth]{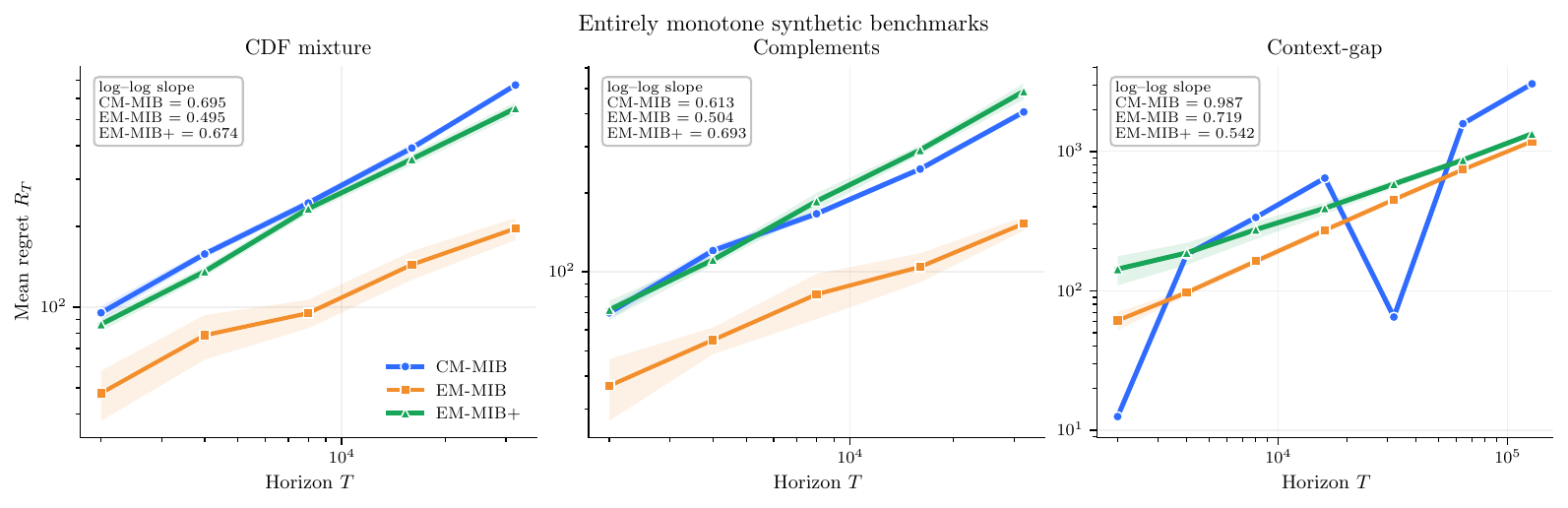}
    \caption{\textbf{Three entirely monotone synthetic classes.}  Mean regret on log--log axes.  \EMMIB{} is the best finite-horizon method on these three fixed instances.}
    \label{fig:em-classes}
\end{figure}

\paragraph{Entirely monotone classes.}
Figure~\ref{fig:em-classes} compares \CMMIB{}, \EMMIB{}, and \EMMIBP{} on the three EM families.  At the largest tested horizon, \EMMIB{} has the smallest regret on all three: $196$ on the CDF mixture, $153$ on complements, and $1178$ on context-gap.  Thus the epoch-based refinement of \EMMIBP{} should not be interpreted as a pointwise finite-horizon dominance statement.  
The context-gap CM curve is non-monotone because the CM grid changes discretely with the horizon; we report the raw data rather than smoothing this transition.

\begin{figure}[t]
    \centering
    \includegraphics[width=0.78\textwidth]{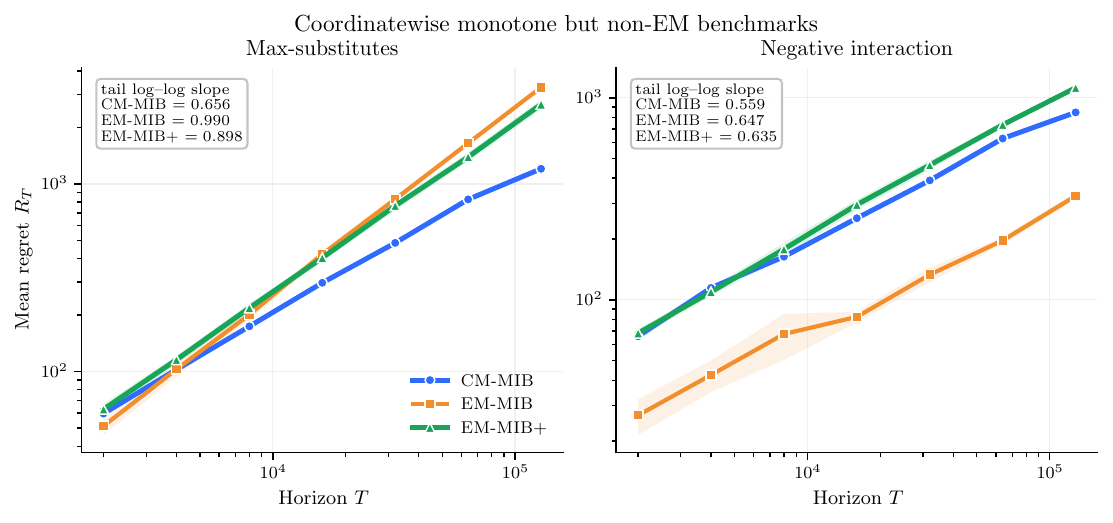}
    \caption{\textbf{CM-but-not-EM benchmarks.}  Max-substitutes exposes the cost of EM misspecification, while the negative-interaction family shows that mild misspecification need not make \EMMIB{} empirically poor.}
    \label{fig:cm-not-em}
\end{figure}

\paragraph{Coordinatewise monotone but non-EM classes.}
The misspecification experiment in Figure~\ref{fig:cm-not-em} gives two qualitatively different outcomes.  On max-substitutes, \CMMIB{} is clearly best: at $T=128{,}000$ its mean regret is $1205$, compared with $3273$ for \EMMIB{} and $2657$ for \EMMIBP{}; the tail slopes are $0.656$, $0.990$, and $0.898$.  This is a clean example where the stronger EM assumption is materially wrong and the CM-specific method is preferable.  On the milder negative-interaction family, however, \EMMIB{} has the smallest finite-horizon regret ($326$ versus $846$ for \CMMIB{} and $1120$ for \EMMIBP{} at $T=128{,}000$), despite being used outside its assumed class.  Class membership determines the validity of the guarantee, but it does not force a pointwise ordering on every finite instance.

\begin{table}[t]
    \centering
    \caption{Mean regret at the largest tested horizon for five representative synthetic families.  Green marks the lowest regret in each row and yellow the second-lowest.}
    \label{tab:synthetic}
    \input{tables/synthetic_regret_table.tex}
\end{table}

\begin{figure}[t]
    \centering
    \includegraphics[width=0.52\textwidth]{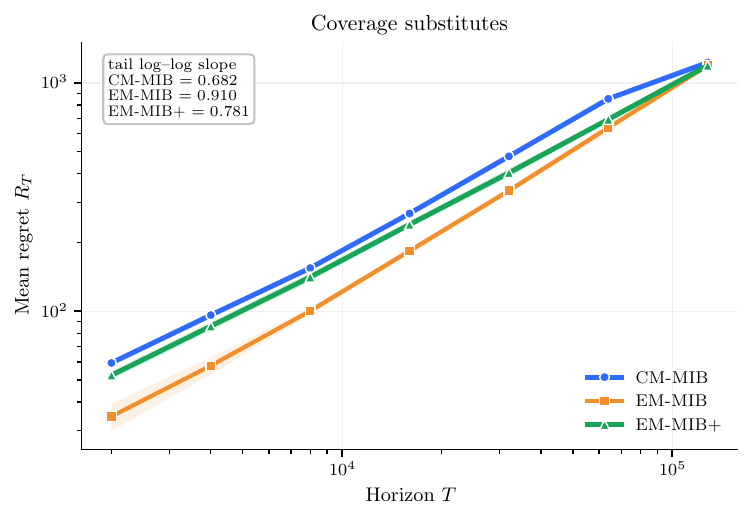}
    \caption{Coverage-substitutes robustness experiment.}
    \label{fig:coverage}
\end{figure}

As an additional robustness check, the coverage-substitutes family has mixed interaction $-0.64$ in its first arm.  At $T=128{,}000$ all three methods are close ($1228$, $1192$, and $1193$ for \CMMIB{}, \EMMIB{}, and \EMMIBP{}), while the respective tail slopes are $0.682$, $0.910$, and $0.781$.  We include the full curve in Figure~\ref{fig:coverage} rather than selecting only the CM-favorable substitute example.

\subsection{When does EM-MIB+ improve on EM-MIB?}

The preceding fixed instances show that \EMMIBP{} need not have smaller finite-horizon regret.  We therefore use a separate $K=10$, $r=3$ entirely monotone fixed-margin family {
to compare their regret when one arm is uniformly optimal.
}  The common component is
\[
 0.08+0.06(z_1+z_2+z_3)+0.04z_1z_2z_3,
\]
and the arms add distinct nonnegative multiples of $(z_1+2z_2+3z_3)/6$ together with fixed offsets.  Arm $1$ is uniformly optimal with minimum gap $0.20$.  The practical \EMMIBP{} exploration constant is chosen on disjoint development seeds and then frozen at $5\times10^{-4}$; the results below use $20$ untouched test seeds.

\begin{figure}[t]
    \centering
    \includegraphics[width=0.62\textwidth]{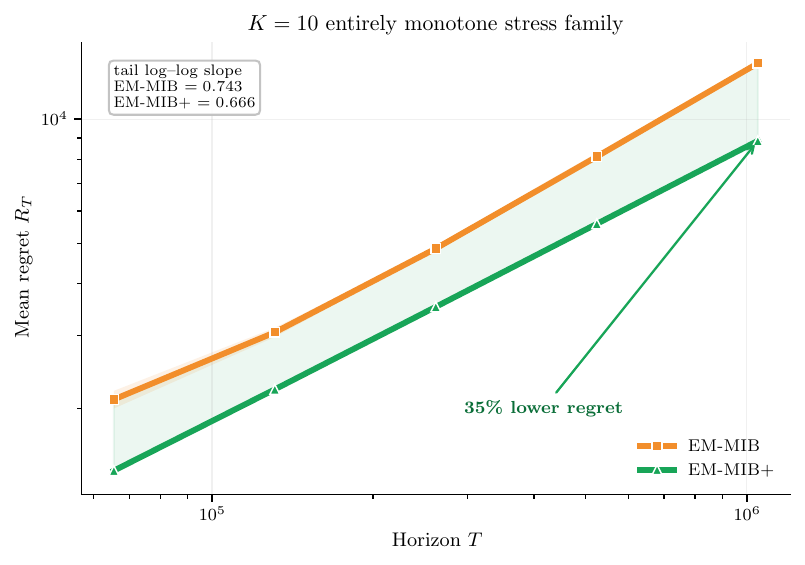}
    \caption{\textbf{A clean finite-horizon EM-MIB+ win.}  The highlighted region is the regret gap between \EMMIB{} and \EMMIBP{}.  The annotated exponents are slopes of $\log \bar R_T$ against $\log T$ over the last three horizons.}
    \label{fig:k10}
\end{figure}

Figure~\ref{fig:k10} gives the clean separation.  \EMMIBP{} has lower regret at every tested horizon.  At $T=1{,}048{,}576$, its mean regret is $8862$ compared with $13643$ for \EMMIB{}, a reduction of approximately $35\%$.  {
The last-three-horizon slopes are $0.743$ for \EMMIB{} and $0.666$ for \EMMIBP{}. Table~\ref{tab:em-fixed-phases} separates initialization and subsequent regret. At the largest horizon, almost all of \EMMIB{}'s regret occurs during uniform exploration; after fitting the rewards, it almost always selects the uniformly optimal arm. \EMMIBP{} starts with two uniform rounds, then continues randomized arm selection and updates its reward estimates between epochs. Its subsequent regret therefore includes continued exploration as well as errors in selecting arms. The observed slopes describe this fixed instance and can reflect these exploration schedules.
}

{
\begin{table}[t]
    \centering
    \caption{Initialization and subsequent regret on the uniformly optimal-arm experiment ($K=10$, $r=3$). Entries are means over twenty runs. Subsequent regret for \EMMIBP{} includes continued randomized exploration. Green marks the smaller total regret and yellow the other total at each horizon.}
    \label{tab:em-fixed-phases}
    \input{tables/em_fixed_margin_phases.tex}
\end{table}
}

{
\paragraph{Context-dependent optimal arms in three dimensions.}
We also use $K=10$, $r=3$, uniform contexts $u\in[0,1]^3$, and
\[
g_a(u)=0.45+\frac{0.4}{3}\sum_{j=1}^3\bigl(2v_{a,j}h(u_j)-v_{a,j}^2\bigr),
\qquad h(s)=\frac{s+s^2}{2}.
\]
The ten vectors $v_a$ are the rows of $V$, specified by
\[
20V^\top=
\begin{pmatrix}
11&1&19&7&17&13&5&3&9&15\\
11&19&15&3&1&9&5&17&13&7\\
11&1&3&17&9&19&13&15&5&7
\end{pmatrix}.
\]
Each reward is an increasing sum of one-dimensional functions and is therefore entirely monotone. The optimal arm is the one whose $v_a$ is closest to $(h(u_1),h(u_2),h(u_3))$, so it changes with the context.

{
Both EM methods use the same quantile-grid regression
solver. For an arm with $n$ observations, the optimization
stopping tolerance is $\eta_n=0.01n^{-2/3}$.
This tolerance and the practical \EMMIBP{} exploration
constant $c=5\times10^{-4}$ were selected on three
development seeds from
$\{0.01,0.1,1\}\times
\{5\times10^{-4},5\times10^{-3},5\times10^{-2}\}$
and frozen before evaluation.
All methods are evaluated on the same ten fresh
context/noise streams, and each learner observes only
its selected arm's reward.
\CMMIB{} retains its grid and confidence scales
of $0.5$ and $0.05$.

We compare against always selecting the single arm
with the largest total mean reward on the observed
contexts. Its regret is
$\sum_t\max_a g_a(u_t)-\max_a\sum_t g_a(u_t)$.

Figure~\ref{fig:em-contextual-tight} and
Table~\ref{tab:em-contextual-phases} report the results.
Both EM methods have lower mean regret than the best
fixed arm at the two largest horizons.
At $T=65{,}536$, their mean regrets are $602.55$ for
\EMMIB{} and $1025.18$ for \EMMIBP{}, compared with
$1794.91$ for the best fixed arm.
These are reductions of $66.4\%$ and $42.9\%$,
respectively, providing empirical evidence that both
methods benefit from choosing arms according to the
context.
\EMMIB{} has lower mean regret than \EMMIBP{} over
the tested horizon range. 

\CMMIB{} learns a separate average reward for each
arm within each cell. Under the confidence setting
used here, elimination is slow: a separate diagnostic
over three development runs at $T=65{,}536$ leaves
approximately $8.8$ of the ten arms active per cell
at the end of the run.
Since the algorithm balances sampling among active
arms, it continues allocating observations to many
inferior arms. This explains the substantial
exploration cost observed over these horizons.

\begin{figure}[t]
    \centering
    \includegraphics[width=0.82\textwidth]
        {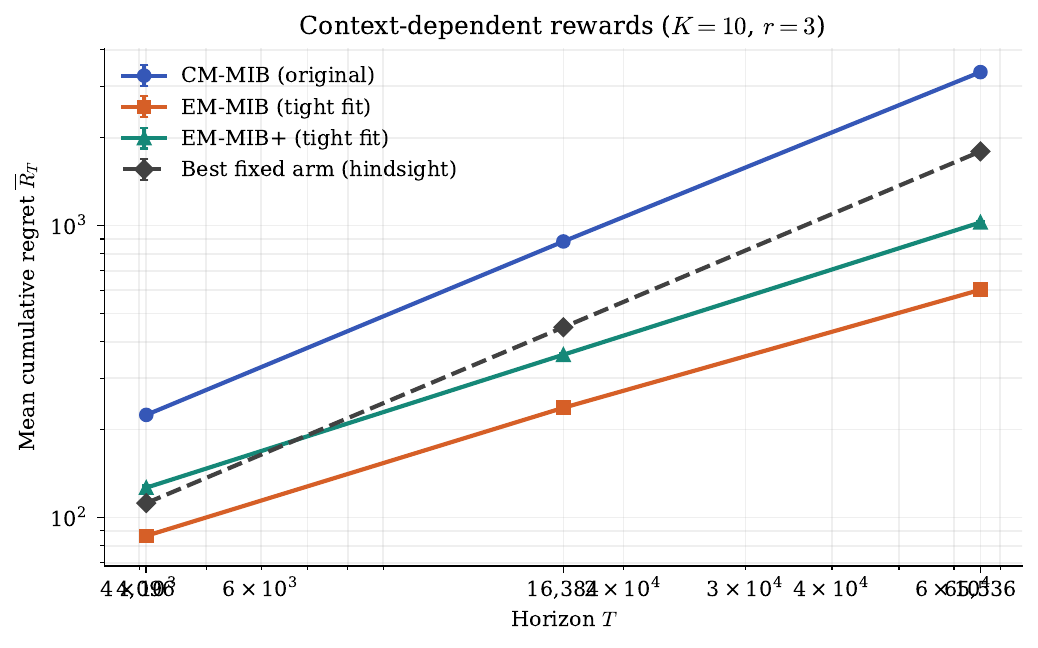}
    \caption{\textbf{Context-dependent optimal arms.}
    Mean cumulative regret for $K=10$ and $r=3$
    over ten runs with common context/noise streams
    across methods.
    Both EM methods use optimization tolerance
    $\eta_n=0.01n^{-2/3}$.
    The dashed curve corresponds to always selecting
    the best fixed arm in hindsight.
    Error bars show one standard error.}
    \label{fig:em-contextual-tight}
\end{figure}

\begin{table}[t]
    \centering
    \caption{Mean cumulative regret on the
    context-dependent $K=10$, $r=3$ instance.
    Entries show mean $\pm$ one standard error
    over ten runs.
    Green marks the smallest mean in each row
    and yellow the second-smallest.}
    \label{tab:em-contextual-phases}
    \input{tables/em_contextual_phases.tex}
\end{table}
}
}

\subsection{Sensitivity to the number of arms}

\begin{figure}[t]
    \centering
    \includegraphics[width=0.57\textwidth]{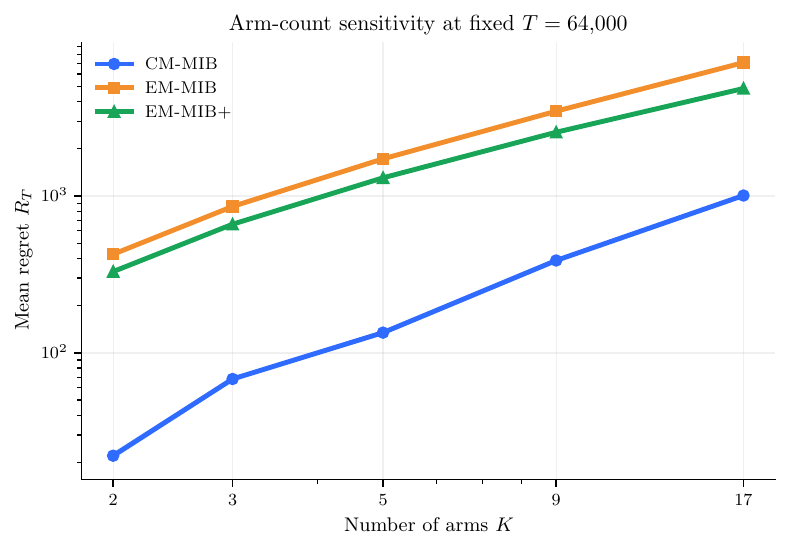}
    \caption{Arm-count sensitivity at fixed horizon.}
    \label{fig:ksens}
\end{figure}

We next vary $K\in\{2,3,5,9,17\}$ at fixed $T=64{,}000$ on a nested $r=2$ family, using $10$ seeds.  Figure~\ref{fig:ksens} and Table~\ref{tab:ksens} show that regret increases with $K$ for every method, while \CMMIB{} is lowest on this particular family for every tested arm count.  This experiment is a robustness check with respect to the number of arms; because $T$ is fixed and the nested instance changes with $K$, we do \emph{not} interpret the fitted dependence on $K$ as an empirical verification of the exact theorem-level $K$ exponent.

\begin{table}[t]
    \centering
    \caption{Mean regret at $T=64{,}000$ as the number of arms varies.  Green marks the lowest regret and yellow the second-lowest in each row.}
    \label{tab:ksens}
    \input{tables/k_sensitivity_table.tex}
\end{table}

\subsection{Unknown-chart robustness for CM-MIB}

\begin{figure}[t]
    \centering
    \includegraphics[width=0.82\textwidth]{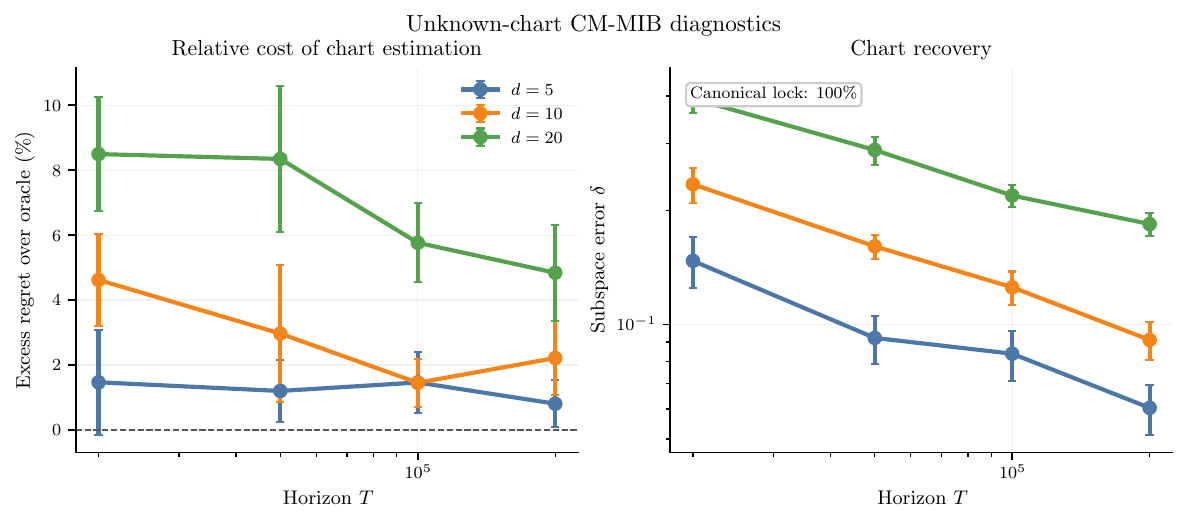}
    \caption{\textbf{Unknown-chart diagnostics.}  Left: relative regret overhead of using the estimated chart instead of the oracle chart.  Right: subspace recovery error.}
    \label{fig:unknown}
\end{figure}

To isolate the cost of learning the low-dimensional chart, we use $r=2$ with ambient dimensions $d\in\{5,10,20\}$, $20$ seeds, and horizons $20{,}000$ through $200{,}000$.  The implementation uses an independent subspace-estimation block, canonical locking, and a separate box-estimation block.  Figure~\ref{fig:unknown} reports the relative regret overhead of the estimated chart compared with the oracle chart and the subspace error $\delta$.  The canonical lock succeeds in every recorded run.  At $T=200{,}000$, the estimated-chart overhead is about $0.8\%$, $2.2\%$, and $4.8\%$ for $d=5,10,20$, while the mean subspace errors are $0.060$, $0.091$, and $0.184$.  The experiment therefore shows a moderate dimension-dependent constant cost rather than a qualitative failure of the CM procedure.

\subsection{Real-context semi-synthetic evaluation}

Finally, we replace the uniform synthetic context distribution by real feature distributions derived from KDD99 and CoverType.  The cached features are projected and scaled to two dimensions exactly as in the CM real-data pipeline.  Rewards remain synthetic so that the structural class and the optimal arm are known; these experiments should therefore be read as \emph{real-context semi-synthetic} evaluations, not as claims about naturally observed rewards.  We use $20$ seeds and horizons from $5{,}000$ to $200{,}000$.

\begin{figure}[t]
    \centering
    \includegraphics[width=0.82\textwidth]{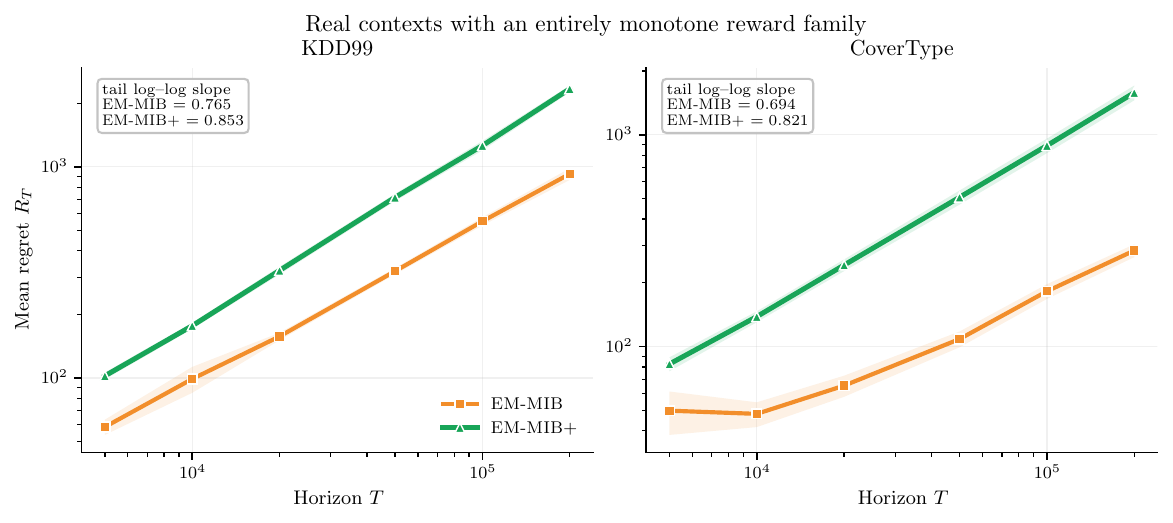}
    \caption{Real-context evaluation with an entirely monotone reward family.}
    \label{fig:real-em}
\end{figure}

\paragraph{Entirely monotone rewards on real contexts.}
For the in-class EM experiment we use the complements reward family.  Figure~\ref{fig:real-em} shows that \EMMIB{} has lower finite-horizon regret than \EMMIBP{} on both real context pools.  At $T=200{,}000$, the mean regrets are $925$ versus $2338$ on KDD99 and $284$ versus $1582$ on CoverType.  The corresponding tail slopes are $0.765$ versus $0.853$ on KDD99 and $0.694$ versus $0.821$ on CoverType.  Together with the $K=10$ experiment, this reinforces that the improved worst-case exponent of \EMMIBP{} is not a universal finite-horizon dominance statement.

\paragraph{CM-but-not-EM rewards on the same real contexts.}
We then use the same negative-interaction reward family as the existing CM real-context experiment, which allows a direct three-method comparison with matched context/noise streams.  On KDD99, \CMMIB{} is best by a wide margin at $T=200{,}000$: $246$ versus $769$ for \EMMIB{} and $1566$ for \EMMIBP{}.  On CoverType, however, \EMMIB{} is best in raw regret ($296$ versus $1057$ and $1255$), despite the reward being outside the EM class.  The CM tail slope on CoverType is smaller ($0.550$ versus $0.710$ and $0.778$), but the observed horizon range does not justify claiming a crossover.

\begin{figure}[t]
    \centering
    \includegraphics[width=0.82\textwidth]{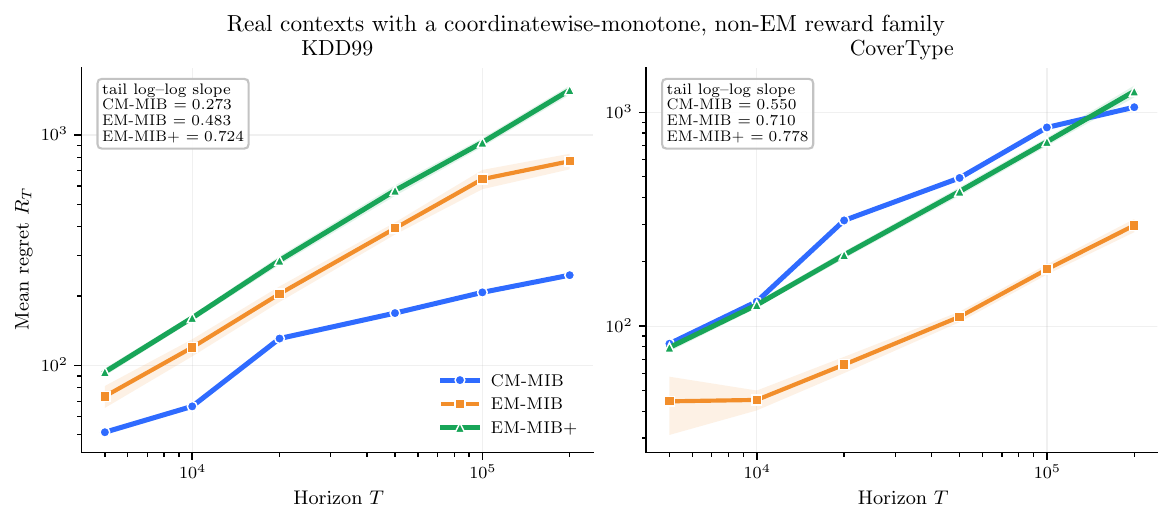}
    \caption{Real-context evaluation with a coordinatewise-monotone reward family that is not entirely monotone.}
    \label{fig:real-cm}
\end{figure}

\begin{table}[!htbp]
    \centering
    \caption{Real-context mean regret at $T=200{,}000$.  Green denotes the lowest regret among the methods evaluated on that row; yellow denotes the second-lowest.}
    \label{tab:real}
    \input{tables/realdata_table.tex}
\end{table}

{
\subsection{Computational cost}

Table~\ref{tab:em-runtime} reports wall-clock time on the context-dependent reward family in Table~\ref{tab:em-contextual-phases}, extended to $r=5$, with $K=10$. The last two coordinates of $20v_a$ are, in arm order, $(17,1,5,11,15,7,9,13,3,19)$ and $(9,1,15,11,5,19,17,13,3,7)$; the reward formula uses $0.4/r$ in place of $0.4/3$. Each setting averages the same three seeds across methods and dimensions. Timings exclude context generation and parameter calibration. For this timing comparison, both EM methods use
optimization stopping tolerance $\eta_n=n^{-2/3}$.
The tighter fits in Figure~\ref{fig:em-contextual-tight}
use $\eta_n=0.01n^{-2/3}$ and are not timed in this table. The EM fits use a Cartesian grid of empirical coordinate quantiles and a nonnegative least-squares sieve; these are practical finite-grid fits rather than a timing of the full sample dictionary in Appendix~D.

Repeated reward fitting is the main measured cost of \EMMIBP{}: at $r=5$ and $T=16{,}384$, it takes $1.98$ seconds in total, of which $1.92$ seconds are spent fitting. The corresponding total at $r=3$ is $0.12$ seconds. \EMMIB{} fits only after its initial exploration and takes $0.14$ seconds at $r=5$. Thus the dimension-independent horizon exponent does not imply dimension-independent computation; the EM grid size and the number of fits remain practical limitations.

\begin{table}[t]
    \centering
    \caption{Mean runtime in seconds over three matched runs. For the EM methods, parentheses give the time spent fitting rewards, which is included in the total. All methods use the same context and noise streams at each dimension and horizon.}
    \label{tab:em-runtime}
    \input{tables/em_runtime_scaling.tex}
\end{table}
}

\subsection{Parameter sensitivity}

\begin{figure}[!htbp]
    \centering
    \includegraphics[width=0.76\textwidth]{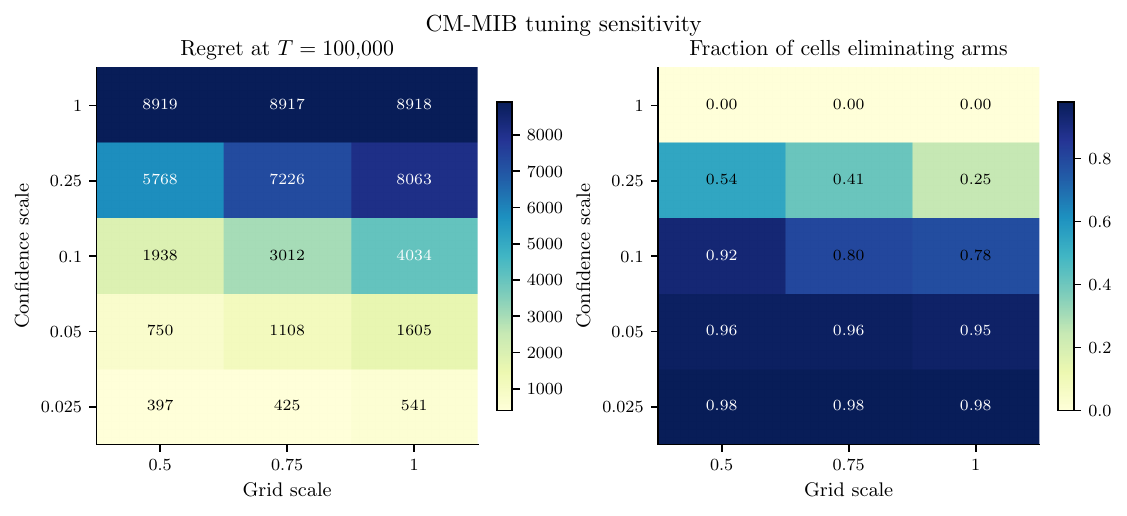}
    \caption{CM-MIB parameter sensitivity at $T=100{,}000$.  Only CM-MIB is shown; no additional baseline is used in this diagnostic.}
    \label{fig:sensitivity}
\end{figure}

For completeness, Figure~\ref{fig:sensitivity} varies the two numerical CM constants on the $r=2$ fixed synthetic instance.  The confidence scale has the larger effect: smaller values trigger elimination in a larger fraction of cells and reduce regret on this benchmark.  The grid scale changes the constant more mildly over the tested range.  This diagnostic is kept separate from the final comparisons; the final experiment constants are frozen before evaluating the reported test curves.

\subsection{What the experiments support}

The experiments provide four complementary pieces of evidence.  First, the CM hard-family exponents track the predicted $T^{(r+1)/(r+2)}$ dependence very closely.  Second, on ordinary fixed CM instances, structural elimination yields much lower regret than the retained unstructured baselines.  Third, the cross-class experiments show that the distinction between CM and EM is operational: a strongly substitutable CM-only instance can make the EM procedures perform poorly, while mild misspecification can still leave \EMMIB{} competitive.  {
Fourth, \EMMIBP{} has lower regret on the $K=10$ fixed-margin experiment, while the phase decomposition identifies the contribution of exploration. The scalar and three-dimensional experiments also evaluate learning when the optimal arm changes with the context. The scalar comparison includes Ma--Cai, and the timing measurements show the cost of repeated EM fitting as the dimension increases.
}

These plots are empirical checks, not proofs of the minimax statements.  In particular, the fixed-instance slopes can be better or worse than the worst-case upper-bound exponents, and the fixed-$T$ arm-count experiment does not identify the theorem-level dependence on $K$.

%% file: tables/rate_summary.tex
\begin{tabular}{lccc}
\toprule
\rowcolor{headercell} Method / setting & Theory & Empirical & Fit window \\
\midrule
CM-MIB, $r=1$ & $0.667$ & \cellcolor{bestcell}\textbf{0.666} & all horizons \\
CM-MIB, $r=2$ & $0.750$ & \cellcolor{bestcell}\textbf{0.758} & all horizons \\
CM-MIB, $r=3$ & $0.800$ & \cellcolor{bestcell}\textbf{0.792} & all horizons \\
EM-MIB, $K=10$ & $0.750$ & \cellcolor{bestcell}\textbf{0.743} & last three \\
EM-MIB+, $K=10$ & $0.667$ & \cellcolor{bestcell}\textbf{0.666} & last three \\
\bottomrule
\end{tabular}

%% file: tables/synthetic_regret_table.tex
\begin{tabular}{lrrrr}
\toprule
\rowcolor{headercell} Family & $T_{\max}$ & \textsc{CM-MIB} & \textsc{EM-MIB} & \textsc{EM-MIB+} \\
\midrule
CDF mixture & 32,000 & 672.6 & \cellcolor{bestcell}\textbf{196.3} & \cellcolor{secondcell}551.0 \\
Complements & 32,000 & \cellcolor{secondcell}407.4 & \cellcolor{bestcell}\textbf{152.8} & 488.3 \\
Context-gap & 128,000 & 3050.1 & \cellcolor{bestcell}\textbf{1178.4} & \cellcolor{secondcell}1336.6 \\
Max-substitutes & 128,000 & \cellcolor{bestcell}\textbf{1204.6} & 3273.3 & \cellcolor{secondcell}2656.8 \\
Negative interaction & 128,000 & \cellcolor{secondcell}845.7 & \cellcolor{bestcell}\textbf{326.3} & 1119.7 \\
\bottomrule
\end{tabular}

%% file: tables/em_fixed_margin_phases.tex
{
\providecolor{bestcell}{RGB}{221,243,221}
\providecolor{secondcell}{RGB}{255,240,191}
\small
\setlength{\tabcolsep}{4pt}
\begin{tabular}{rlrrrr}
\toprule
$T$ & Method & \shortstack{Initial\\rounds} & \shortstack{Initial\\regret} & \shortstack{Subsequent\\regret} & \shortstack{Total\\regret} \\
\midrule
65,536 & \EMMIB{} & 5,120 & 1,705.88 & 394.96 & \cellcolor{secondcell}2,100.84 \\
65,536 & \EMMIBP{} & 2 & 0.52 & 1,413.06 & \cellcolor{bestcell}\textbf{1,413.58} \\
\addlinespace
131,072 & \EMMIB{} & 8,611 & 2,868.74 & 183.98 & \cellcolor{secondcell}3,052.72 \\
131,072 & \EMMIBP{} & 2 & 0.52 & 2,222.10 & \cellcolor{bestcell}\textbf{2,222.63} \\
\addlinespace
262,144 & \EMMIB{} & 14,482 & 4,826.40 & 40.88 & \cellcolor{secondcell}4,867.29 \\
262,144 & \EMMIBP{} & 2 & 0.52 & 3,517.63 & \cellcolor{bestcell}\textbf{3,518.15} \\
\addlinespace
524,288 & \EMMIB{} & 24,355 & 8,114.99 & 2.42 & \cellcolor{secondcell}8,117.41 \\
524,288 & \EMMIBP{} & 2 & 0.52 & 5,582.78 & \cellcolor{bestcell}\textbf{5,583.30} \\
\addlinespace
1,048,576 & \EMMIB{} & 40,960 & 13,642.77 & 0.04 & \cellcolor{secondcell}13,642.81 \\
1,048,576 & \EMMIBP{} & 2 & 0.52 & 8,861.81 & \cellcolor{bestcell}\textbf{8,862.33} \\
\bottomrule
\end{tabular}
}

%% file: tables/em_contextual_phases.tex
{
\providecolor{bestcell}{RGB}{221,243,221}
\providecolor{secondcell}{RGB}{255,240,191}

\small
\setlength{\tabcolsep}{4pt}
\begin{tabular}{rrrrr}
\toprule
$T$ &
\CMMIB{} &
\EMMIB{} &
\EMMIBP{} &
\shortstack{Best fixed\\arm} \\
\midrule
4,096 &
$224.59\pm0.47$ &
\cellcolor{bestcell}$\mathbf{86.50}\pm2.16$ &
$126.49\pm1.13$ &
\cellcolor{secondcell}$112.00\pm0.26$ \\
\addlinespace
16,384 &
$882.20\pm0.58$ &
\cellcolor{bestcell}$\mathbf{237.56}\pm5.99$ &
\cellcolor{secondcell}$361.05\pm2.96$ &
$448.36\pm0.58$ \\
\addlinespace
65,536 &
$3355.08\pm3.46$ &
\cellcolor{bestcell}$\mathbf{602.55}\pm11.29$ &
\cellcolor{secondcell}$1025.18\pm3.62$ &
$1794.91\pm0.88$ \\
\bottomrule
\end{tabular}
}

%% file: tables/k_sensitivity_table.tex
\begin{tabular}{rrrr}
\toprule
\rowcolor{headercell} $K$ & \textsc{CM-MIB} & \textsc{EM-MIB} & \textsc{EM-MIB+} \\
\midrule
2 & \cellcolor{bestcell}\textbf{22.1} & 425.5 & \cellcolor{secondcell}329.9 \\
3 & \cellcolor{bestcell}\textbf{68.2} & 858.1 & \cellcolor{secondcell}661.1 \\
5 & \cellcolor{bestcell}\textbf{134.6} & 1726.8 & \cellcolor{secondcell}1307.0 \\
9 & \cellcolor{bestcell}\textbf{388.3} & 3475.9 & \cellcolor{secondcell}2551.2 \\
17 & \cellcolor{bestcell}\textbf{1007.7} & 7091.2 & \cellcolor{secondcell}4849.5 \\
\bottomrule
\end{tabular}

%% file: tables/realdata_table.tex
\begin{tabular}{llrrr}
\toprule
\rowcolor{headercell} Dataset & Reward class & \textsc{CM-MIB} & \textsc{EM-MIB} & \textsc{EM-MIB+} \\
\midrule
KDD99 & EM class & -- & \cellcolor{bestcell}\textbf{924.8} & \cellcolor{secondcell}2337.9 \\
CoverType & EM class & -- & \cellcolor{bestcell}\textbf{284.0} & \cellcolor{secondcell}1581.5 \\
KDD99 & CM, not EM & \cellcolor{bestcell}\textbf{246.4} & \cellcolor{secondcell}769.1 & 1565.6 \\
CoverType & CM, not EM & \cellcolor{secondcell}1057.2 & \cellcolor{bestcell}\textbf{296.0} & 1255.2 \\
\bottomrule
\end{tabular}

%% file: tables/em_runtime_scaling.tex
{
\providecolor{bestcell}{RGB}{221,243,221}
\providecolor{secondcell}{RGB}{255,240,191}
\small
\setlength{\tabcolsep}{4pt}
\begin{tabular}{rrrrr}
\toprule
$r$ & $T$ & \CMMIB{} & \EMMIB{} & \EMMIBP{} \\
\midrule
3 & 4,096 & 0.0521 & 0.0093 (0.0056) & 0.0380 (0.0283) \\
3 & 16,384 & 0.2086 & 0.0450 (0.0079) & 0.1210 (0.0696) \\
5 & 4,096 & 0.0525 & 0.0496 (0.0458) & 0.3388 (0.3280) \\
5 & 16,384 & 0.2078 & 0.1438 (0.1052) & 1.9811 (1.9161) \\
\bottomrule
\end{tabular}
}